\documentclass[letterpaper]{article}
\usepackage[T1]{fontenc}
\usepackage[utf8]{inputenc}
\IfFileExists{latexml.sty}{\usepackage{latexml}}{\newif\iflatexml}
\iflatexml
  \usepackage{natbib}
\else
  \usepackage{iclr2027_conference,times}
  \AddToHook{env/abstract/begin}{\setlength{\leftmargini}{16pt}}
  \iclrfinalcopy
\fi
\usepackage{amsmath,amsfonts}
\usepackage{graphicx,booktabs,multirow}
\usepackage{enumitem}
\usepackage{microtype}
\usepackage{xcolor}
\usepackage[font=small,labelfont=bf,labelsep=period,skip=6pt]{caption}
\definecolor{linkink}{RGB}{31,73,116}
\usepackage{hyperref}
\newcommand{\conference}{ICLR 2027}
\hypersetup{
  colorlinks=true,allcolors=linkink,bookmarksnumbered=true,
  pdftitle={Inter-Trajectory Dependence Limits Answer Coverage in Local dLLM Repair},
  pdfauthor={Lingshuai Lin, Xinye Li, Yuhui Yao, Hongcheng Guo, Na Zou},
  pdfsubject={Accepted at \conference},
  pdfkeywords={Diffusion Language Models, Test-Time Compute Scaling, Local Repair}
}

\newcommand{\authorEmail}[1]{\href{mailto:#1}{\texttt{#1}}}
\newcommand{\linEmail}{\authorEmail{26113050282@m.fudan.edu.cn}}
\newcommand{\liEmail}{\authorEmail{xyli@se.cuhk.edu.hk}}
\iflatexml
  \newcommand{\labEmail}[1]{\authorEmail{#1@pjlab.org.cn}}
\else
  \newcommand{\labEmail}[1]{\href{mailto:#1@pjlab.org.cn}{#1}}
\fi
\newcommand{\yaoEmail}{\labEmail{yaoyuhui}}
\newcommand{\guoEmail}{\authorEmail{guohc@fudan.edu.cn}}
\newcommand{\zouEmail}{\labEmail{zouna}}

\iflatexml
  \usepackage{authblk}
  \title{Inter-Trajectory Dependence Limits Answer Coverage in Local dLLM Repair}
  \author[1,2]{Lingshuai Lin\thanks{\linEmail}}
  \author[3]{Xinye Li\thanks{\liEmail}}
  \author[2,4]{Yuhui Yao\thanks{\yaoEmail}}
  \author[1]{Hongcheng Guo\textsuperscript{\textdagger}\thanks{Corresponding author. \guoEmail}}
  \author[2]{Na Zou\textsuperscript{\textdagger}\thanks{Corresponding author. \zouEmail}}
  \affil[1]{Fudan University}
  \affil[2]{Shanghai Artificial Intelligence Laboratory}
  \affil[3]{The Chinese University of Hong Kong}
  \affil[4]{University of Science and Technology of China}
\else
  \title{Inter-Trajectory Dependence Limits\\Answer Coverage in Local dLLM Repair}
  \author{Lingshuai Lin\textsuperscript{1,2}\quad Xinye Li\textsuperscript{3}\quad
    Yuhui Yao\textsuperscript{2,4}\quad Hongcheng Guo\textsuperscript{1\textdagger}\quad
    Na Zou\textsuperscript{2\textdagger}\\
    \normalfont\textsuperscript{1}Fudan University\qquad
    \textsuperscript{2}Shanghai Artificial Intelligence Laboratory\\
    \normalfont\textsuperscript{3}The Chinese University of Hong Kong\qquad
    \textsuperscript{4}University of Science and Technology of China\\
    \normalfont\ttfamily\linEmail\quad\liEmail\\
    \normalfont\ttfamily\{\yaoEmail,\zouEmail\}@pjlab.org.cn\quad\guoEmail}
\fi
\date{}

\begin{document}
\iflatexml\else\hypersetup{urlcolor=black}\fi
\maketitle
\iflatexml\else
  \hypersetup{urlcolor=linkink}
  \vspace{-10pt} % Reserve space for the shared author footnote.
  \fancyhead[L]{\normalfont Accepted as a conference paper at \conference}
  % One shared title footnote for the two dagger marks. Keep body numbering intact.
  \begingroup
    \renewcommand{\thefootnote}{\fnsymbol{footnote}}
    \footnotetext[2]{\,Corresponding authors.}
  \endgroup
\fi

\begin{abstract}
Test-time compute scaling improves large language model performance by
allocating more computation during inference. For
diffusion large language models (dLLMs), sequential repair offers a natural
instantiation: it iteratively remasks low-confidence tokens and regenerates them
while retaining the surrounding completion. However, additional repair rounds
often yield limited performance gains. While recent work has studied inference
dynamics within individual trajectories, our focus is inter-trajectory
dependence: whether successive repair candidates explore distinct answer
states. We introduce a diagnostic framework that combines answer-level metrics,
hyperparameter sweeps, and remasking interventions to characterize this
dependence. We assess pairwise answer agreement, unique-answer counts, oracle
pass@$k$, and correction/regression rates across four dLLMs and three verifiable
tasks. We find that sequential local repair produces highly correlated
candidates with substantially lower answer coverage than independent sampling.
The gap persists when repair uses the independent sampler's blockwise
kernel and denoising budget, and is not detected when states are pooled across
independently initialized chains, which locates it in the dependence between
successive states of one chain; our conclusions concern such post-completion
repair chains used as candidate pools, not remasking during decoding.
The evaluated local-remasking variants do not reliably close this gap. These
findings suggest prioritizing trajectory-level diversification when allocating
test-time compute for answer coverage, with local repair used for refinement.
Our study adds an inter-trajectory perspective to the analysis of dLLM inference
dynamics and provides practical guidance for allocating inference compute.
\end{abstract}

\section{Introduction}
Test-time compute scaling is a central approach for improving large language model performance~\citep{wang2022selfconsistency,cobbe2021verifiers,lightman2023verify,snell2024scaling,muennighoff2025s1}. In diffusion large language models (dLLMs)~\citep{austin2021structured,nie2025llada}, extra inference can be spent on trajectory-level resampling or sequential repair. Resampling starts each candidate from a fresh masked sequence; repair remasks and regenerates part of an existing completion. Prior work has developed several remasking-based refinement strategies~\citep{wang2025remdm,zhai2026core,yao2026remask,hong2025wino}, while answer-level coverage across successive local repairs remains less characterized. We study this coverage by comparing candidates from retained-state repair with independent restart trajectories under the same model, using budget and generation-schedule controls to interpret the observed differences.

Recent studies describe commitment and uncertainty within individual dLLM trajectories, including proximity effects, anchor tokens, confusion zones, and irreversible block decisions~\citep{kim2026early,guo2026lost,chen2025reasoning,wang2026reversible}. These phenomena motivate a complementary question at the candidate-set level: when a completion is repeatedly repaired, how much does the resulting chain expand the set of answer hypotheses? We refer to this quantity as inter-trajectory answer coverage across the candidate set.

\begin{figure}[!t]
    \centering
    \includegraphics[width=.965\textwidth]{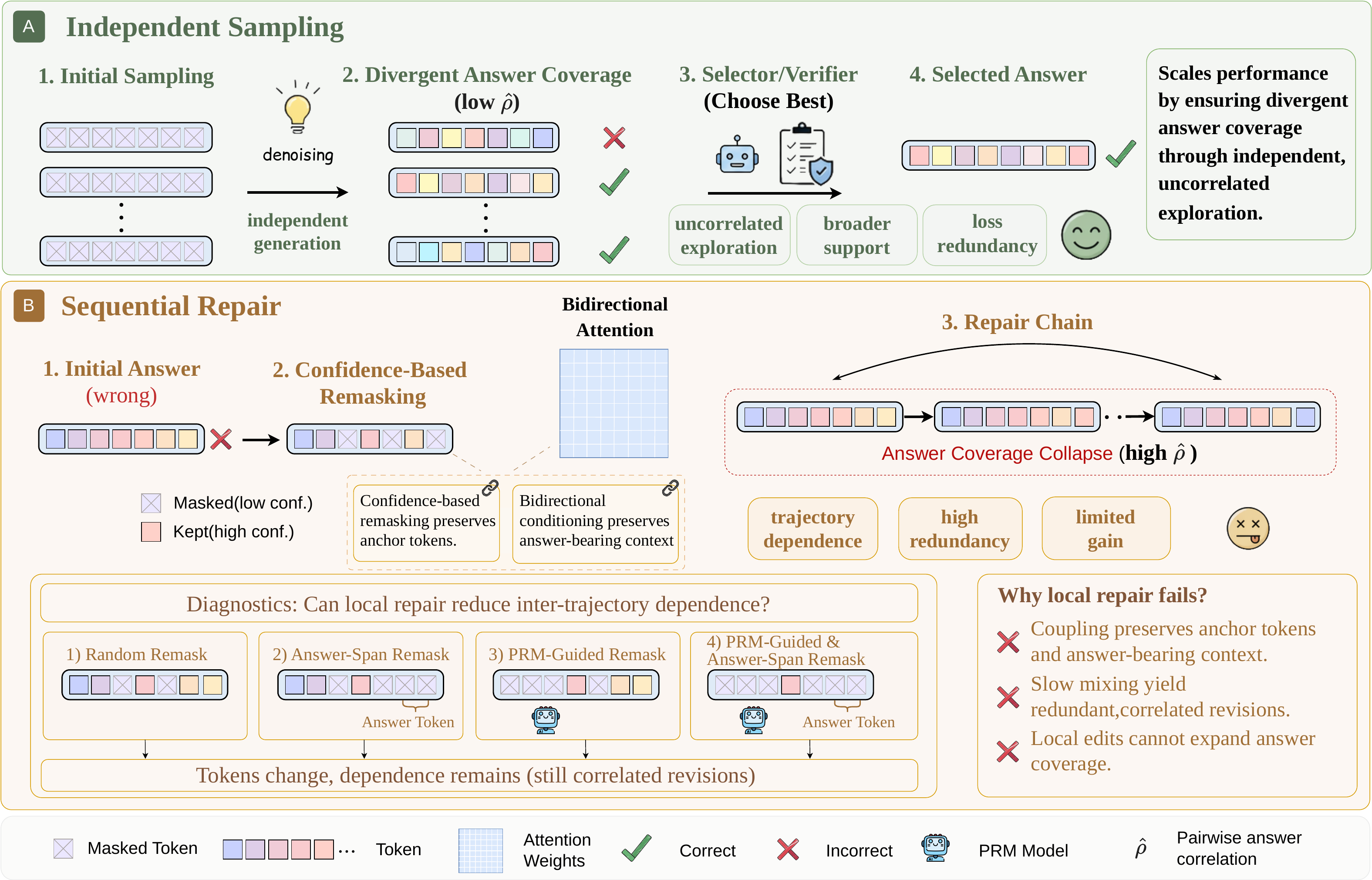}
    \caption{Inter-trajectory answer coverage collapse under dLLM repair. Independent sampling allocates test-time compute to separate denoising trajectories and expands the set of candidate answers. Sequential repair conditions each new candidate on the retained completion; in the evaluated settings, its candidates exhibit high answer agreement and limited answer-level coverage.}
    \label{fig:budget_scaling}
\end{figure}

Figure~\ref{fig:budget_scaling} contrasts the two regimes. Repeated repair reuses a partially denoised sequence, so regenerated tokens condition on the context that survives remasking. Confidence-based remasking preserves many high-confidence answer-bearing tokens, and bidirectional attention propagates this context to newly generated tokens. The resulting chain can vary in wording while remaining concentrated around a small set of answer states.

We characterize this coverage with four complementary quantities: pairwise answer agreement $\hat{\rho}$, unique-answer count, oracle pass@$k$, and wrong-to-correct/correct-to-wrong transitions. Across four models and three tasks, independent restart trajectories expand answer coverage, whereas sequential repair remains concentrated around a few answer states. Semantic canonicalization preserves the coverage gap. Parameter sweeps and random, answer-span, and process-guided remasking variants show that local changes do not reliably produce broader coverage. An attention-blocking intervention lowers agreement, supporting retained-context conditioning as one contributor. Finally, a full-remask restart that uses the independent sampler's blockwise kernel recovers coverage close to independent sampling, showing that the generation schedule accounts for the full-remask deficit. Under partial remasking, the same kernel with a nearly equal forward budget leaves a large coverage gap, while pools drawn across independently initialized chains show no detectable gap; the deficit is therefore tied to dependence between successive states of one post-completion repair chain, which is the scope of our conclusions.

The main contributions of this work are summarized as follows:
{\setlength{\leftmargini}{1.5em}%
\begin{enumerate}[itemsep=0pt, topsep=1pt, parsep=0pt, partopsep=0pt]
      \item We characterize high answer agreement and limited candidate-set coverage under retained-state dLLM repair across models and tasks.
      \item We introduce a diagnostic methodology that combines answer-level metrics, budget comparisons, parameter sweeps, semantic canonicalization, and controlled remasking interventions.
      \item We identify a practical compute-allocation principle: generate independent answer hypotheses before extending a single repair chain when coverage is the objective.
\end{enumerate}
}

\section{Related Work}

\paragraph{AR test-time scaling and self-correction.}
Inference-time scaling in autoregressive models typically improves reasoning by drawing near-independent samples, applying self-consistency, or selecting with verifiers~\citep{wang2022selfconsistency,cobbe2021verifiers,lightman2023verify,snell2024scaling,yao2023tree,muennighoff2025s1}, with pass@$k$ capturing the resulting oracle upper bound~\citep{chen2021evaluating}.
Iterative self-correction in AR models~\citep{madaan2023selfrefine,shinn2023reflexion,chen2023selfdebug} feeds the previous answer back as text the model may overwrite, and its reported obstacle is self-evaluation~\citep{huang2023cannotselfcorrect}.
dLLM repair instead operates on a retained decoding state: confidence-based remasking leaves high-confidence answer tokens unmasked and bidirectional attention conditions regeneration on what was kept, so the candidate set is constrained before any selection is applied.
Our diagnostics (Sections~\ref{sec:controlled},~\ref{sec:stochastic}) evaluate PRM-guided local edits and oracle selection over repair chains, finding substantially broader coverage under independent restarts.

\paragraph{dLLM test-time compute methods.}
Recent dLLM inference methods spend compute through remasking-based refinement~\citep{wang2025remdm,zhai2026core,yao2026remask,hong2025wino,dong2025saber,xiang2026cover,huang2025remedi}, diversity or reward-guided generation~\citep{lamont2026freelunch,lee2025hex,chen2025rfg,miles2026stitching}, search-based exploration~\citep{bilal2026s3,bai2026prism,zhang2025classicalsearch,huang2025medal}, or adaptive unmasking and early stopping~\citep{benhamu2025ebsampler,li2025prophet,jazbec2025unmasking}.
These methods improve candidate quality, diversify trajectories, or reduce unnecessary steps.
Our work complements these decoders by diagnosing when repeated local repair fails to convert extra compute into answer coverage, with metrics that track whether a strategy diversifies answer hypotheses.

\paragraph{Inference dynamics in dLLMs.}
\citet{frkovic2026reevaluating} compare the accuracy--compute frontiers of WINO~\citep{hong2025wino}, Saber~\citep{dong2025saber} and COVER~\citep{xiang2026cover} against confidence-based unmasking alone and find that remasking helps mainly at long block lengths, with the dLLM itself as the bottleneck. We ask a different question at the level of the candidate pool: whether the successive states of one retained repair chain form a useful set of answer hypotheses. Controls with a matched blockwise kernel and with pools drawn within versus across chains locate the deficit in repeated re-editing of a retained chain rather than in remasking as such.

A growing line of work analyzes commitment phenomena within individual dLLM trajectories.
Early unmasking choices can shape the entire trajectory through proximity bias~\citep{kim2026early}; attention analyses show dynamic sinks or floating anchors across denoising steps~\citep{rulli2025attention,dai2026attentionfloating}; step-level uncertainty concentrates in dynamic confusion zones~\citep{chen2025reasoning}; and irreversible commitments can cause stagnation that motivates backtracking~\citep{wang2026reversible}.
Hallucination and factuality studies further connect early commitments to context intrusion, commitment uncertainty, and self-consistent but incorrect outputs~\citep{guo2026lost,shah2026oscar}.

\paragraph{Positioning.}
Prior work characterizes intra-trajectory dynamics in dLLMs or uses trajectory-level signals to improve decoding~\citep{kim2026early,guo2026lost,chen2025reasoning,wang2026reversible,shah2026oscar}.
We study a complementary scale: how answer states remain dependent across candidates produced by repeated repair.
At this inter-trajectory scale, the limitation appears as answer coverage collapse; we quantify it with unique-answer count and pairwise agreement, and validate trajectory-level resampling as a lightweight intervention.

\section{Preliminaries}
\label{sec:prelim}

\paragraph{Masked diffusion language models.}
A masked diffusion language model \citep{austin2021structured,nie2025llada} corrupts a token sequence by replacing positions with \texttt{[MASK]} tokens and trains $p_\theta$ to predict masked tokens using bidirectional attention over the partially observed sequence.
At inference, generation runs for $T$ denoising steps: the model scores each masked position by $p_\theta(x_i\mid\mathbf{x}_t)$ and unmasks the highest-confidence fraction.
Unlike autoregressive models, every non-masked token can attend to every other non-masked position.
For confidence-based BoN selection, we use the mean predicted probability over response tokens of the fully denoised output.

\paragraph{Test-time inference strategies.}
Fix a total denoising budget $B$ measured in forward passes.
We compare three strategies parameterised by a shared temperature $t$ and a total candidate budget.

\emph{Greedy.}
Greedy runs a single deterministic trajectory ($t{=}0$), costing $T$ forward passes.

\emph{Independent sampling / Best-of-$N$ (BoN).}
BoN draws $N$ independent trajectories at temperature $t$, followed by task-specific selection. Total cost: $NT$ forward passes.

\emph{Repair.}
We use repair to denote the natural sequential-remasking baseline: start from a single candidate $\hat{\mathbf{x}}^{(0)}$ drawn at temperature $t$ and apply $R$ revision rounds.
Let $\mathbf{c}^{(r)}_i = p_\theta\!\bigl(\hat{x}^{(r)}_i\mid\hat{\mathbf{x}}^{(r)}\bigr)$ denote the per-token confidence after round $r$, and let $\mathcal{M}_\alpha(\hat{\mathbf{x}},\mathbf{c})$ remask the $\alpha$-fraction of positions with lowest confidence.
Each round executes
\begin{equation}
  \tilde{\mathbf{x}}^{(r)} = \mathcal{M}_\alpha\!\bigl(\hat{\mathbf{x}}^{(r-1)},\mathbf{c}^{(r-1)}\bigr),
  \qquad
  \hat{\mathbf{x}}^{(r)} \sim p_\theta\!\bigl(\mathbf{x}\mid\tilde{\mathbf{x}}^{(r)};\,T'\bigr),
\end{equation}
with $T'$ denoising steps per round, capped at $T/2$ by default. A round cannot take more denoising steps than it has masked positions, so $T'{=}\min\!\bigl(T/2,\lfloor\alpha L\rfloor\bigr)$ for response length $L$. Recomputing $\mathbf{c}^{(r)}$ costs one additional forward pass, giving per-round cost $C_{\mathrm{rep}}{=}T'{+}1$. At the default $\alpha{=}0.2$, the mask count binds ($\lfloor\alpha L\rfloor{=}25$ for $L{=}128$ and $51$ for $L{=}256$), giving $C_{\mathrm{rep}}{\approx}0.81\,(T/2)$.
Total cost: $T{+}RC_{\mathrm{rep}}$ forward passes. All budget multipliers reported here are measured, not nominal.

\paragraph{Resampling-then-repair.}
As a lightweight intervention, we draw multiple independent trajectories and then apply limited local repair to each, decoupling answer-space exploration from refinement.

\paragraph{ODD (Orthogonal Diverse Diffusion).}
ODD \citep{lamont2026freelunch} generates $N$ candidates jointly and adds a diversity-repulsion term $\alpha_{\mathrm{ODD}}$ against tokens favored by other candidates. Its cost is $NT$ forward passes, matching BoN, and it serves as a trajectory-level diversity baseline in Section~\ref{sec:controlled}.

\paragraph{Evaluation quantities.}
For $k$ candidates $\{\hat{\mathbf{x}}^{(j)}\}_{j=1}^{k}$, we use four complementary quantities.

\emph{Coverage.}
pass@$k$ $=\Pr[\exists\,j\le k:\hat{\mathbf{x}}^{(j)}\text{ is correct}]$ is the oracle accuracy achievable with a perfect selector; it upper-bounds the accuracy of any selector over the same candidate pool.

\emph{Dependence.}
Pairwise answer agreement
\begin{equation}
  \hat{\rho}
  \;=\;
  \binom{k}{2}^{-1}\!\!\sum_{1\le i<j\le k}
  \mathbf{1}\!\left[\mathrm{ans}(\hat{\mathbf{x}}^{(i)})=\mathrm{ans}(\hat{\mathbf{x}}^{(j)})\right],
\end{equation}
where $\mathrm{ans}(\cdot)$ extracts the final answer. This statistic describes answer concentration and serves as a dependence proxy; independent draws from a concentrated distribution can also agree. When $\hat{\rho}{=}1$, all candidates share the same extracted answer. Lower agreement indicates more distinct answers, with potential for pass@$k$ gains at comparable candidate quality.

\emph{Answer diversity.}
Unique answer count
\begin{equation}
  u_k
  =
  \mathbb{E}\!\left[
    \left|\left\{\mathrm{ans}(\hat{\mathbf{x}}^{(j)})\right\}_{j=1}^{k}\right|
  \right]
\end{equation}
counts distinct extracted answers, with parse failures pooled in one bucket.
Low $u_k$ indicates limited answer diversity even when outputs differ in surface form.

\emph{Correction and regression.}
For consecutive rounds $r{-}1,r$ of a repair chain, let $y^{(r)}_i\in\{0,1\}$ mark whether problem $i$ is answered correctly at round $r$.
The wrong-to-correct and correct-to-wrong rates are
\begin{equation}
  \mathrm{W{\to}C}_r = \tfrac{1}{n}\textstyle\sum_{i=1}^{n}\mathbf{1}[y^{(r-1)}_i{=}0 \wedge y^{(r)}_i{=}1],
  \quad
  \mathrm{C{\to}W}_r = \tfrac{1}{n}\textstyle\sum_{i=1}^{n}\mathbf{1}[y^{(r-1)}_i{=}1 \wedge y^{(r)}_i{=}0],
\end{equation}
with per-round drift $\mathrm{Net}_r=\mathrm{W{\to}C}_r-\mathrm{C{\to}W}_r$.
A chain can change answers frequently ($\mathrm{W{\to}C}_r+\mathrm{C{\to}W}_r>0$) while $\mathrm{Net}_r\approx0$, the signature of undirected local editing rather than directional improvement in answer accuracy across repair rounds.

\section{Experiments}
\label{sec:experiments}

The main experiments concentrate on three representative tasks: \textbf{Countdown}~\citep{katz2025countdown}, which evaluates constrained symbolic reasoning; \textbf{MATH500}~\citep{hendrycks2021math}, which evaluates mathematical reasoning; and \textbf{HumanEval}~\citep{chen2021evaluating}, which evaluates code generation. Appendix~\ref{sec:app_additional_benchmarks} further extends the evaluation to additional benchmarks for code generation, arithmetic reasoning, and multiple-choice question answering, including MBPP~\citep{austin2021mbpp}, GSM8K~\citep{cobbe2021verifiers}, ARC-Challenge~\citep{clark2018arc}, OpenBookQA~\citep{mihaylov2018openbookqa}, and CommonsenseQA~\citep{talmor2019commonsenseqa}. The main experiments ask whether additional compute improves answer coverage when spent on independent trajectories or sequential repair. The primary model in this study is LLaDA-8B-Instruct~\citep{nie2025llada}. In addition, we evaluate LLaDA-1.5~\citep{zhu2025llada15}, LLaDA-MoE-7B-A1B~\citep{inclusionai2025lladamoe}, and Dream-Instruct-7B~\citep{ye2025dream}. Full details of the experimental setup are provided in Appendix~\ref{sec:app_expsetup}.

\begin{table}[!hbp]
\centering\small
\caption{Approximately matched-budget accuracy (\%) across four dLLM models and three benchmarks. Repair uses $t{=}0.4$, $\alpha{=}0.2$. Both strategies use the task-specific selection rules of Appendix~\ref{sec:app_expsetup}---symbolic verification (Countdown), unit-test execution (HumanEval), answer self-consistency (MATH500)---applied to BoN's $N$ independent candidates and to the $r{+}1$ states of the repair chain; code-task selection uses the evaluation tests. Appendix~\ref{sec:app_repair_selector} describes repair fallback and the unselected variant. Red underlined repair entries fall below greedy; teal bold marks the best accuracy result for each corresponding model--task pair.}
\label{tab:main_results}
\setlength{\tabcolsep}{5pt}
\renewcommand{\arraystretch}{1.08}
\definecolor{GreedyBudgetGray}{RGB}{92,92,92}
\definecolor{RepairBudgetBlue}{RGB}{46,89,132}
\definecolor{BoNBudgetTeal}{RGB}{42,116,103}
\definecolor{RepairBelowRed}{RGB}{150,72,62}
\newcommand{\greedybudget}[1]{\textcolor{GreedyBudgetGray}{\scriptsize #1}}
\newcommand{\repairbudget}[1]{\textcolor{RepairBudgetBlue}{\scriptsize #1}}
\newcommand{\bonbudget}[1]{\textcolor{BoNBudgetTeal}{\scriptsize #1}}
\newcommand{\belowgreedy}[1]{\textcolor{RepairBelowRed}{\underline{#1}}}
\newcommand{\bestbon}[1]{\textcolor{BoNBudgetTeal}{\textbf{#1}}}
\begin{tabular}{llccccccc}
\toprule
\multirow{3}{*}{Model} & \multirow{3}{*}{Dataset}
  & \multirow{3}{*}{Greedy} & \multicolumn{3}{c}{Repair}
  & \multicolumn{3}{c}{BoN} \\
\cmidrule(lr){4-6}\cmidrule(lr){7-9}
 & & \greedybudget{(1$\times$)}
  & \shortstack{$r{=}8$\\\repairbudget{(4.3$\times$)}}
  & \shortstack{$r{=}18$\\\repairbudget{(8.3$\times$)}}
  & \shortstack{$r{=}38$\\\repairbudget{(16.4$\times$)}}
  & \shortstack{$N{=}4$\\\bonbudget{(4$\times$)}}
  & \shortstack{$N{=}8$\\\bonbudget{(8$\times$)}}
  & \shortstack{$N{=}16$\\\bonbudget{(16$\times$)}} \\
\midrule
\multirow{3}{*}{LLaDA-8B}  & Countdown & 25.4 & 27.2 & 27.7 & 27.7 & 57.9 & 72.5 & \bestbon{83.2} \\
          & MATH500   & 33.4 & \belowgreedy{33.3} & \belowgreedy{33.3} & 33.5 & 36.9 & 39.5 & \bestbon{40.1} \\
          & HumanEval & 26.8 & 33.5 & 33.7 & 34.2 & 36.0 & 42.1 & \bestbon{46.7} \\
\midrule
\multirow{3}{*}{LLaDA-1.5} & Countdown & 19.1 & 24.1 & 24.3 & 24.3 & 55.2 & 74.5 & \bestbon{83.5} \\
          & MATH500   & 33.2 & 34.9 & 34.9 & 34.9 & 37.1 & 40.0 & \bestbon{41.1} \\
          & HumanEval & 27.4 & 32.3 & 32.5 & 32.5 & 36.8 & 42.3 & \bestbon{48.6} \\
\midrule
\multirow{3}{*}{LLaDA-MoE} & Countdown & 43.4 & \belowgreedy{40.6} & \belowgreedy{40.9} & \belowgreedy{41.3} & 69.5 & 82.0 & \bestbon{87.8} \\
          & MATH500   & 35.4 & \belowgreedy{34.8} & \belowgreedy{34.7} & \belowgreedy{34.8} & 40.5 & 43.8 & \bestbon{45.3} \\
          & HumanEval & 42.1 & 46.1 & 46.1 & 46.1 & 51.2 & 57.7 & \bestbon{60.8} \\
\midrule
\multirow{3}{*}{Dream-7B}  & Countdown & 19.5 & 44.4 & 47.0 & 50.0 & 45.8 & 61.7 & \bestbon{73.7} \\
          & MATH500   & 20.0 & \belowgreedy{18.2} & \belowgreedy{18.3} & \belowgreedy{18.3} & 18.9 & 23.3 & \bestbon{26.8} \\
          & HumanEval & 34.8 & \belowgreedy{22.0} & \belowgreedy{22.4} & \belowgreedy{23.0} & 37.4 & 48.6 & \bestbon{55.9} \\
\bottomrule
\end{tabular}
\end{table}

\paragraph{Independent trajectories convert compute into coverage.}
Independent sampling provides the strongest accuracy gains across the evaluated model--task pairs, as summarized in Table~\ref{tab:main_results}. Repair is reported at $r{=}8$, $18$, and $38$ rounds, with measured budgets of $4.3\times$, $8.3\times$, and $16.4\times$ greedy decoding, within $10\%$ of the corresponding BoN-$4/8/16$ budgets (Appendix~\ref{sec:app_expsetup}). The repair selector can inspect $r{+}1\in\{9,19,39\}$ states, compared with $N\in\{4,8,16\}$ BoN candidates, so this comparison gives repair a larger candidate pool. Even with that advantage, the best repair setting reaches BoN-4 in only one of twelve model--task pairs: Dream on Countdown ($50.0$ at $16.4\times$ versus $45.8$ at $4\times$). It remains $23.7$ points below BoN-16. Repair accuracy is nearly flat in $r$, while independent trajectories continue to broaden coverage.

\paragraph{Compute and latency.} Every forward processes the full prompt and response without caching, so forward counts track dense FLOPs. Repair-16 uses $44\%$ of the forwards of independent-16, yet seven independent samples (about the same budget) already exceed it in every task$\times$seed condition. Serial wall-clock favours repair at this budget, but at matched FLOPs against batched independent sampling it is $1.3$--$1.7\times$ slower (Appendix~\ref{sec:app_compute_latency}).

\paragraph{Sequential repair fails to expand answer coverage.}
Repair gains on LLaDA are concentrated on HumanEval. Paired bootstrap intervals for repair minus greedy exclude zero for LLaDA-8B and LLaDA-1.5 at $r{=}38$ on HumanEval, while the MoE HumanEval gain and all Countdown/MATH500 intervals include zero. The significant HumanEval gains remain expensive: LLaDA-8B reaches $34.2$ at $16.4\times$ greedy compute versus $36.0$ for BoN-4 at $4\times$; LLaDA-1.5 reaches $32.5$ versus $36.8$. On Countdown, BoN-16 gains at least 40 points, while the largest LLaDA repair gain is $+5.2$ and is not significant. The chain selector can recover only answers visited during repair, so its ceiling is set by the chain's answer coverage (Appendix~\ref{sec:app_selector}).
This pattern motivates the answer-level diagnostics in Section~\ref{sec:stochastic}: repair can retain high-confidence answer tokens while revising their surrounding rationale, and successive candidates may revisit similar conclusions with limited expansion of the answer pool across successive repair rounds.

\paragraph{Dream: Task-dependent repair gains.}
Dream exhibits local repair gains on the Countdown task, where accuracy more than doubles over greedy by $r{=}38$; this is the only repair-minus-greedy effect among all four models that is both large and statistically significant (paired bootstrap $[+24.6, +36.3]$), and the only cell where repair overtakes BoN-4---at four times its compute. However, these gains plateau well below BoN-16 and fail to generalize: on MATH500 and HumanEval repair instead \emph{degrades} performance relative to greedy decoding, significantly so on HumanEval ($[-18.3, -5.3]$). Against independent samples under a matched kernel, Dream shows the same coverage deficit as LLaDA on all three tasks (Appendix Table~\ref{tab:dream_matched}). Dream therefore provides a task-dependent case of positive local drift. Section~\ref{sec:stochastic} examines answer-token exposure alongside correction and regression rates; the benefit of changing an answer varies across the evaluated tasks.

\section{Diagnosing Inter-Trajectory Dependence}

\paragraph{Diagnostic framing.}
Section~\ref{sec:experiments} shows that additional repair rounds produce limited accuracy and motivates a more direct analysis of candidate-set coverage. We (i) fix the candidate count and use \textit{oracle pass@$k$} to separate coverage from selector quality, (ii) test whether resampling before repair preserves coverage, and (iii) examine the dependence under masking interventions and parameter sweeps. Matched-compute comparisons provide the corresponding efficiency view.
\subsection{Characterizing Inter-Trajectory Dependence}
\label{sec:controlled}

\definecolor{CoverageTeal}{RGB}{42,116,103}
\definecolor{DependenceRed}{RGB}{150,72,62}
\newcommand{\coveragegood}[1]{\textcolor{CoverageTeal}{\textbf{#1}}}
\newcommand{\dependencebad}[1]{\textcolor{DependenceRed}{\textbf{#1}}}

Table~\ref{tab:main_results} compares BoN and repair under a common task-specific selector. The two strategies still differ in trajectory dependence and per-candidate denoising budget, so we use the following candidate-count-matched experiment to probe coverage directly.
To characterize answer dependence, we fix LLaDA-8B and temperature $t{=}0.4$, generate $N{=}16$ candidates under each strategy, and evaluate coverage using oracle pass@$k$ rather than learned or heuristic selection.
We compare three regimes for generating candidates: \textbf{Independent sampling}, where each candidate starts from a fully masked sequence; \textbf{ODD}, where all candidates are generated in one batched run with diversity repulsion strength $\alpha_{\mathrm{ODD}}{=}5$; and \textbf{sequential repair}, where one initial candidate is followed by 15 repair rounds. The initial repair candidate is a stochastic $t{=}0.4$ sample drawn with the same generation procedure as one independent candidate, so the two arms start from the same distribution and the observed dependence cannot be attributed to a deterministic starting point.
Oracle evaluation measures candidate coverage independently of selector quality.
This design controls candidate count, temperature, and evaluation while leaving total forward-pass counts unequal: sequential repair at $\alpha{=}0.2$ uses approximately $454$ forward passes on Countdown, compared with $1{,}024$ for independent sampling. We use this experiment to measure dependence structure; Appendix~\ref{sec:app_controlled_compute_matched} provides the corresponding comparison under approximately matched generation budgets.

\begin{table}[t]
\centering\small
\caption{Candidate-count comparison at fixed temperature. Independent sampling and repair average three decoding seeds; ODD is a single-seed reference. pass@1 scores the first candidate for independent sampling and repair, and a uniformly drawn candidate for ODD. Teal and red highlight the best and worst values, respectively, within each task and metric column.}
\label{tab:controlled}
\setlength{\tabcolsep}{7pt}
\renewcommand{\arraystretch}{1.08}
\begin{tabular}{llcccc}
\toprule
Dataset & Strategy & pass@1 & pass@16 & Unique/16 & $\hat{\rho}$ \\
\midrule
\multirow{3}{*}{Countdown} & Independent sampling & \coveragegood{25.2\%} & \coveragegood{82.8\%} & \coveragegood{11.5} & \coveragegood{0.08} \\
          & ODD                 & \dependencebad{\phantom{0}6.5\%} & 47.0\% &  5.3 & 0.48 \\
          & Sequential repair   & 24.5\% & \dependencebad{29.0\%} & \dependencebad{1.3} & \dependencebad{0.93} \\
\cmidrule(lr){1-6}
\multirow{3}{*}{MATH500}   & Independent sampling & 34.0\% & \coveragegood{63.8\%} & \coveragegood{6.8} & \coveragegood{0.35} \\
          & ODD                 & \dependencebad{19.4\%} & 49.0\% &  5.7 & 0.38 \\
          & Sequential repair   & \coveragegood{35.0\%} & \dependencebad{37.0\%} & \dependencebad{1.3} & \dependencebad{0.94} \\
\cmidrule(lr){1-6}
\multirow{3}{*}{HumanEval} & Independent sampling & \coveragegood{28.7\%} & \coveragegood{53.0\%} & \coveragegood{8.8} & \coveragegood{0.30} \\
          & ODD                 & \dependencebad{22.3\%} & 43.3\% &  7.7 & 0.43 \\
          & Sequential repair   & 27.2\% & \dependencebad{35.6\%} & \dependencebad{2.3} & \dependencebad{0.80} \\
\bottomrule
\end{tabular}

\end{table}

\begin{figure}[t]
\centering
\includegraphics[width=\textwidth]{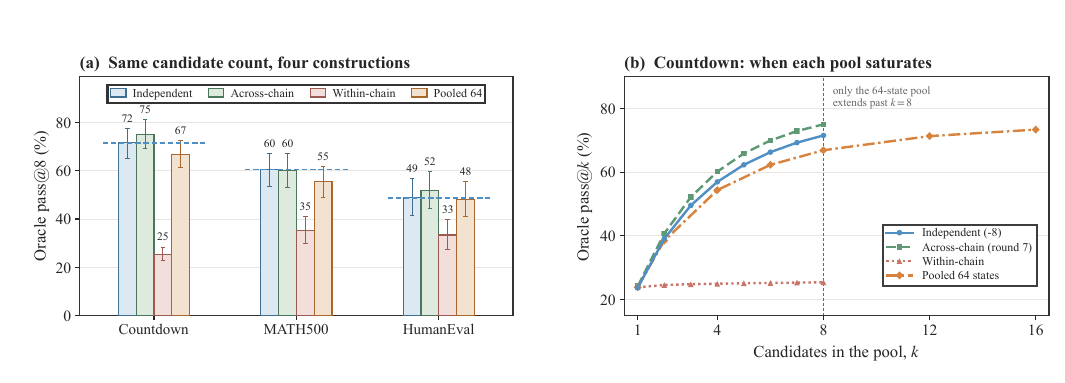}
\caption{Candidate-pool construction (LLaDA-8B, one decoding seed). (a) Oracle pass@8 for four pool types. Across-chain pools (round-7 state of eight independently initialised chains) show no detectable difference from independent sampling; within-chain pools (eight states of one chain) fall $18$--$50$~pp below across-chain pools. (b) On Countdown, the within-chain curve saturates at once; even 64 pooled states never exceed independent-8. Intervals: 95\% paired bootstrap (Appendix~\ref{sec:app_chain_matched}).}
\label{fig:pool_construction}
\end{figure}

Table~\ref{tab:controlled} shows a consistent relationship between answer agreement and pass@16. Table~\ref{tab:odd_sweep} reports a sweep over $\alpha_{\mathrm{ODD}}$. Repair and independent sampling begin with similar pass@1, but repair has much higher agreement and lower pass@16. ODD exhibits intermediate agreement and coverage, with lower single-candidate accuracy. Figure~\ref{fig:pool_construction} locates the loss: at a common candidate count, pools built from one repair chain lose coverage, whereas pools drawn from independently initialised chains show no detectable coverage difference from independent sampling.

\begin{figure}[t]
\centering
\includegraphics[width=\linewidth]{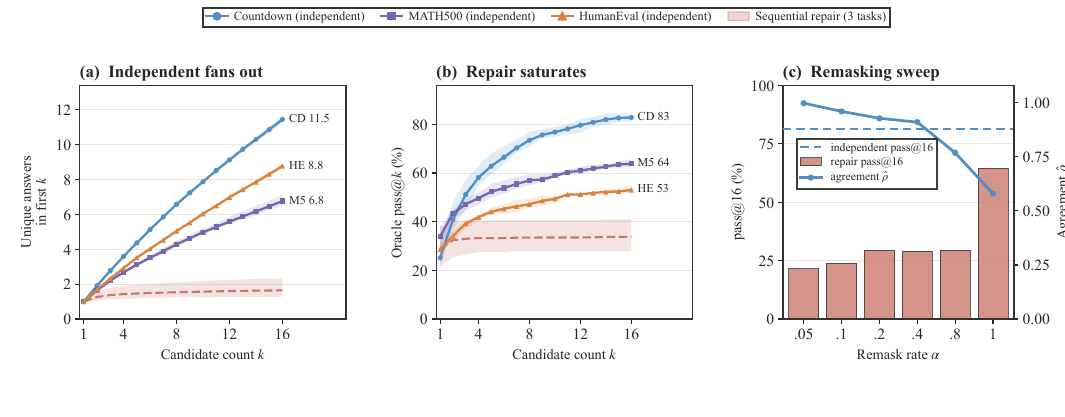}
\caption{Coverage of LLaDA-8B ($N{=}16$, $t{=}0.4$). (a,~b) Unique answers and oracle pass@$k$ among the first $k$ candidates, as means over decoding seeds (bands: seed range); the rose band summarises repair over the three tasks. (c)~Countdown remasking sweep (single seed): agreement $\hat\rho$ falls with $\alpha$, but pass@16 stays near $29\%$ until $\alpha{=}1$, where repair becomes a restart (the $\alpha{=}1$ bar is the $T/2$-step joint restart of Table~\ref{tab:alpha_sweep}; Appendix~\ref{sec:app_blockwise_restart} compares restart schedules). Other models: Appendix~\ref{sec:app_cross_model}.}
\label{fig:coverage_alpha_triptych}
\end{figure}

The divergence at pass@16 despite similar initial accuracy shows that successive repair rounds add few new answer states. Figure~\ref{fig:coverage_alpha_triptych} shows how unique-answer coverage and pass@$k$ grow with candidate count, as decoding-seed means of the same runs as Table~\ref{tab:controlled}, and how the remasking sweep changes agreement; corresponding curves for the other evaluated models appear in Appendix~\ref{sec:app_cross_model}.

\begin{table}[t]
\centering\small
\caption{Resampling-then-repair on Countdown with LLaDA-8B ($k{=}8$). The first two rows are baselines; +1/+3 apply one or three repair rounds after resampling. W$\to$C, C$\to$W, and Net compare correctness before and after repair. Teal/red mark best/worst values for pass@8, Unique/8, and $\hat{\rho}$.}
\label{tab:hybrid_main}
\setlength{\tabcolsep}{5pt}
\renewcommand{\arraystretch}{1.06}
\begin{tabular}{lcccccc}
\toprule
Setting & pass@8 & Unique/8 & $\hat{\rho}$ & W$\to$C & C$\to$W & Net \\
\midrule
\textit{Resampling only}   & 72.3 & \coveragegood{6.67} & \coveragegood{0.067} & -- & -- & -- \\
\textit{Sequential repair} & \dependencebad{23.8} & \dependencebad{1.27} & \dependencebad{0.914} & 2.73 & 0.39 & +2.34 \\
+ 1 repair round  & 74.2 & 6.52 & 0.075 & 1.95 & 0.29 & +1.66 \\
+ 3 repair rounds & \coveragegood{75.0} & 6.50 & 0.077 & 3.08 & 0.54 & +2.54 \\
\bottomrule
\end{tabular}
\end{table}

\paragraph{Resampling-then-repair validation.}
As a lightweight actionable check of the diagnosis, we resample $k{=}8$ independent Countdown trajectories with LLaDA-8B, then apply one or three local repair rounds per candidate.
Table~\ref{tab:hybrid_main} shows that the hybrid preserves the coverage of resampling: it preserves the low-dependence regime established by independent initialization, while standard sequential repair remains concentrated around roughly one answer per problem.
Its W$\to$C and C$\to$W rates show a small positive net drift, but increasing from one to three rounds changes pass@8 by less than one percentage point.
These results suggest that test-time compute is better spent on generating independent answer hypotheses first, with local repair used only for refinement.

\subsection{Probing Inter-Trajectory Dependence}
\label{sec:stochastic}

In masked diffusion repair, the current answer and its surrounding rationale become part of the conditioning context for the next denoising step.
Confidence-based remasking retains many high-confidence answer tokens, and bidirectional attention lets regenerated tokens condition on the preserved answer-bearing context. The resulting chain can change surface text while remaining concentrated around the same answer states.

Semantic canonicalization preserves most of the coverage gap: grouping answers by rational value (Countdown), mathematical equivalence (MATH500), or test-input behaviour (HumanEval) retains $81.6\%$, $94.4\%$, and $67.5\%$ of the exact-match gap (Appendix~\ref{sec:app_semantic}). Attention blocking provides a complementary intervention. On LLaDA-8B, blocking the retained answer span lowers $\hat{\rho}$ from $0.826$ to $0.779$, while blocking an equal number of randomly chosen retained positions lowers it to $0.691$; unique answers rise from $1.80$ to $1.99$ and $2.55$, respectively. The same direction appears on LLaDA-1.5 and LLaDA-MoE, although all conditions remain far from independent sampling ($\hat{\rho}{=}0.073$, unique answers $=11.56$). These results associate access to retained context with answer concentration; the small coverage changes and limited replication support a descriptive interpretation (Appendix~\ref{sec:app_mechanism_blocking}). Pairwise agreement remains high across rounds, and the right panel of Figure~\ref{fig:local_remask_failures} (Appendix~\ref{sec:app_remask_ablation}) shows small later-round accuracy changes. Deterministic and stochastic chains exhibit the same persistent dependence (Appendix~\ref{sec:app_det}), while lag-$d$ agreement shows persistent answer similarity across rounds (Appendix~\ref{sec:app_lagd}).
LLaDA-MoE provides a clear qualitative example. Output text often changes substantially after repair, while correctness transitions vanish: rationales are rewritten around persistent conclusions. On Countdown, LLaDA-8B places answer-span tokens in the remasked set at only $0.557\times$ the uniform rate (Table~\ref{tab:conf_model_comparison}). For LLaDA-MoE under deterministic denoising, $88.7\%$ of output texts change at $r{=}1$, yet W$\to$C and C$\to$W rates are $0\%$ for every round $r{=}1,\dots,7$, showing how surface variation can coexist with stable answer states.

Answer exposure and repair benefit vary separately. Across four models and two tasks, the answer-exposure ratio correlates with repair agreement ($\rho_s{=}-0.881$), but has weak correlations with the coverage gap ($+0.071$) and repair gain ($-0.095$; exact permutation $p\geq0.75$). These are descriptive associations across eight model--task cells (Appendix~\ref{sec:app_dream}). Dream exposes answer tokens frequently on both Countdown and MATH500, yet only Countdown shows positive net correction. Exposure characterizes opportunities for answer change; the correctness of those changes requires a separate evaluation.
\paragraph{Remasking strategy ablation.}
We evaluate four alternatives to confidence-based remasking: random remasking, forced answer-span remasking, PRM-guided suffix remasking, and their combination. For PRM-guided variants, Qwen2.5-Math-PRM-7B selects the first low-scoring segment in textual order. Table~\ref{tab:remask_ablation} (Appendix~\ref{sec:app_remask_ablation}) reports accuracy at $r{=}3$ and $r{=}7$. All variants remain in a high-dependence, low-coverage regime, with pass@16 close to standard repair and below independent sampling. Forced answer-span remasking exposes the answer directly, while PRM guidance targets a plausible local error; neither substantially broadens the answer distribution. Appendix~\ref{sec:app_guided_cross} extends these diagnostics to additional tasks and LLaDA-family models.

Uniform random remasking selects answer tokens at approximately rate $\alpha$ and also gives limited gains (Appendix~\ref{sec:app_random_remask}). A task-verifier-guided Countdown variant reaches $30.5\%$ pass@16 versus $81.5\%$ for independent sampling (Appendix~\ref{sec:app_verifier_repair}), extending the comparison to task-defined correctness feedback with heuristic error targeting.

\paragraph{Parameter sweeps do not restore coverage.}
The observed pattern remains consistent across remask ratios and temperatures. Increasing $\alpha$ lowers $\hat{\rho}$, but unique-answer counts remain low and pass@16 gains plateau well below independent sampling for $\alpha \leq 0.8$ (left panel of Figure~\ref{fig:local_remask_failures}). The chain becomes less correlated by pairwise agreement yet still fails to produce answer coverage comparable to independent sampling across the evaluated problems.

At $\alpha{=}1.0$, the previous completion is fully removed and the operator becomes a restart. Coverage then depends on the regeneration schedule: the original joint-update variant remains concentrated, while a restart using the independent sampler's blockwise kernel reaches $80.0$ pass@16 versus $83.0$ for independent sampling on Countdown, with matched unique-answer counts (Appendix~\ref{sec:app_blockwise_restart}). This control identifies a schedule effect at full remasking. For partial remasking, the next paragraph matches the kernel and denoising allocation; retained state and chain construction remain coupled in the evaluated procedures (Appendix~\ref{sec:app_robust}).

\paragraph{Partial remasking with a matched kernel.} We repeat the comparison with repair that uses the independent sampler's 32-token block schedule and the same denoising steps per round, so forward budgets are nearly equal (Appendix~\ref{sec:app_kernel_matched}). When $20$--$50\%$ of the answer is remasked, repair still trails independent sampling in pass@16 on all three tasks; when everything is remasked the gap vanishes. The generation schedule therefore matters when nothing is retained, but barely when most of the chain is kept. Dream-7B shows the same pattern (Appendix Table~\ref{tab:dream_matched}). Pools drawn across independently initialised chains recover independent-level coverage, whereas pools within a chain do not (Appendix~\ref{sec:app_chain_matched}); the same concentration appears for other selectors but not for released independent decoders or Prism (Appendices~\ref{sec:app_native}, \ref{sec:app_prism}). These comparisons are observational and do not separate retained context, bidirectional attention and generation schedule.

Taken together, these diagnostics show that sequential refinement can change surface phrasing and occasionally correct an answer while retaining strong dependence between successive answer states. Independent restart trajectories convert the same model's stochasticity into broader answer coverage.

\section{Discussion}

The restart controls show why the generation schedule matters alongside forward-pass budgets. With no retained response state, joint-update restarts reach $46.8\%$ pass@16 on Countdown, while blockwise restarts reach $80.0\%$ and independent sampling reaches $83.0\%$ (Appendix~\ref{sec:app_blockwise_restart}). The large full-remask deficit therefore reflects a schedule mismatch. Under partial remasking the same schedule swap changes Countdown coverage by only $+0.5$~pp, and blockwise partial repair with a matched denoising budget remains $17$--$54$~pp below independent sampling (Appendix~\ref{sec:app_kernel_matched}). The partial-repair deficit is therefore tied to retained state and chain construction; these controls do not separate their contributions from each other or from bidirectional attention.

Task structure modulates the magnitude of the effect. Coverage and selection are separate quantities: oracle selection can use a diverse candidate set, while a concentrated set offers few alternatives even to a perfect selector operating over the same candidate pool.

Trajectory-level guidance and search are natural complements to local token-level repair. Methods such as RFG~\citep{chen2025rfg}, Prism~\citep{bai2026prism}, S$^3$~\citep{bilal2026s3}, and diffusion search frameworks~\citep{zhang2025classicalsearch} can be evaluated with the same coverage and agreement diagnostics to determine whether they broaden the answer distribution.

\paragraph{Implications for future dLLM test-time scaling.}
Three practical lessons follow. (1)~\emph{Report answer coverage directly.} Unique answers per problem measures candidate-set growth, while $\hat{\rho}$ measures answer agreement; together they show whether extra samples explore new hypotheses. (2)~\emph{Report coverage alongside selection.} Oracle pass@$k$ measures the available answer pool, while verifier-guided selection~\citep{lightman2023verify,snell2024scaling} measures how effectively a system uses that pool. (3)~\emph{Allocate compute to cross-trajectory exploration when coverage is the objective.} In the tested settings, independent initialization preserves coverage more reliably than extending one repair chain, motivating parallel sampling, diversity objectives, and latent-space exploration.

\paragraph{Beyond verifiable answers.}
Our diagnosis is sharpest on tasks with a well-defined extracted answer. Appendix~\ref{sec:app_openended} reports instruction-following (IFEval) and creative-writing (Arena-Hard) results: repair is locally competitive with a fresh sample on some Arena-Hard comparisons, scoring $58.5\%$ $[53.0, 64.0]$ against an independent sample for LLaDA-8B and $46.6\%$ for Dream, while IFEval strict-prompt accuracy changes by at most $1.9$ points. These results show that repair can alter open-ended responses, while the answer-level coverage diagnostic is most informative on verifiable tasks. Our quantitative coverage claims are therefore limited to tasks with extractable answers.

The controlled comparison separates candidate quality from coverage. On Countdown, repair retains a similar pass@1 to independent sampling but reaches only $29.0\%$ oracle pass@16 with $1.3$ unique answers, compared with $82.8\%$ and $11.5$ for independent sampling. The same ordering on MATH500 and HumanEval shows how the candidate pool can limit selection despite comparable accuracy for the initial candidates produced before any additional repair rounds.

The interventions separate changes in the candidate pool from improvements in correctness. Blocking retained positions or increasing the remask ratio can lower agreement and increase unique answers while leaving a large oracle-coverage gap. Answer-span exposure produces both W$\to$C and C$\to$W transitions, so the direction of the resulting accuracy change depends on their balance. The cross-model exposure audit and task-verifier intervention make this distinction explicit: access to new answer states can be measured separately from the ability to reach correct ones. Reporting both quantities helps assess which part of candidate generation improves with additional inference compute.

For practical inference, independent trajectories should provide the outer search budget, with repair, verification, or reranking reserved for candidates that need refinement. Repair is useful in that role: repair states are on average more accurate than independent samples (Appendix~\ref{sec:app_native}), repairing an independent pool preserves its coverage (Table~\ref{tab:hybrid_main}), and Dream gains over greedy decoding on Countdown. Evaluation should report pass@1, unique-answer count, agreement, oracle pass@$k$, and forward-pass cost at matched candidate counts. This separates gains from better candidates, broader pools, and more effective selection, while clarifying cross-task comparisons because denoising-step counts do not directly measure answer-space exploration. Combining broad candidate generation with targeted refinement therefore offers a direct way to spend test-time compute where it improves coverage and final selection.

\section{Conclusion}

Additional test-time compute is most useful when it produces new answer hypotheses. Across the evaluated dLLMs and verifiable tasks, sequential repair changes local text while retaining strong answer-level dependence, whereas independent restart trajectories broaden candidate coverage. Sweeps, budget comparisons, and remasking interventions characterize this dependence across repair settings, and full-remask controls show that matching the blockwise generation schedule restores independent-sampling coverage, whereas under partial remasking the gap persists with the same kernel and budget. These conclusions concern successive post-completion repair states used as a candidate pool; released decoders that remask within independent trajectories, and Prism-style search, keep pools close to independent sampling. These results motivate coverage-aware allocation of inference compute; the scope and limitations of these findings are discussed in Appendix~\ref{sec:app_limitations}.

\subsection*{Reproducibility statement}
All models and benchmarks are public, and no model is retrained. Appendix~\ref{sec:app_expsetup}
specifies the decoding configurations, prompts, selection rules, seed protocol,
and measured forward-pass accounting. Section~\ref{sec:prelim} defines the
answer-level diagnostics. Appendices~\ref{sec:app_robust} and~\ref{sec:app_extra}
describe the intervention and budget comparisons, and
Appendix~\ref{sec:app_openended} specifies the open-ended evaluation protocol.

\clearpage
\subsection*{AI use statement}
Generative AI tools assisted manuscript editing, literature and reference checks,
figure preparation, implementation and debugging of evaluation code, and feedback
on methodology and interpretation. The evaluated dLLMs generate the experimental
responses, and Qwen2.5-Math-PRM-7B supplies guidance for the remasking variants
(Section~\ref{sec:stochastic}). GPT-5.5 is used as an external judge for the PRM
localization audit and Arena-Hard comparisons
(Appendices~\ref{sec:app_intervention} and~\ref{sec:app_openended}); these scores
are model-based judgments. Reported measurements are computed from the recorded
experimental outputs. The authors take responsibility for the final text,
claims, code, and artifacts, including all AI-assisted contributions to manuscript preparation and experimental analysis.

\pdfbookmark[1]{References}{references}
\begingroup
\small
\setlength{\bibsep}{3.5pt plus 1pt minus .5pt}

\endgroup

\clearpage
\appendix
\pdfbookmark[1]{Appendix Contents}{appendix.contents}
\section*{Appendix Contents}
\begingroup
\fontsize{12}{15.8}\selectfont
\setlength{\parskip}{0pt}
\newcommand{\appentry}[2]{%
  \par\addvspace{8pt}\noindent
  \hyperref[#1]{\makebox[2.6em][l]{\bfseries\ref*{#1}}\textbf{#2}}%
  \nobreak\hspace{.7em}\dotfill\hspace{.6em}\pageref{#1}\par}
\newcommand{\subentry}[2]{%
  \noindent\hspace*{2.6em}%
  \hyperref[#1]{\makebox[2.8em][l]{\ref*{#1}}#2}%
  \nobreak\hspace{.7em}\dotfill\hspace{.6em}\pageref{#1}\par}
\appentry{sec:app_expsetup}{Experimental Setup}
\appentry{sec:app_mech}{Additional Evidence for Commitment Dynamics}
\subentry{sec:app_det}{Deterministic and Stochastic Repair Accuracy}
\subentry{sec:app_lagd}{\texorpdfstring{Lag-$d$ Agreement}{Lag-d Agreement}}
\subentry{sec:app_dream}{Dream Repair: Cross-Task Mechanism Analysis}
\appentry{sec:app_robust}{Robustness and Alternative Repair Operators}
\subentry{sec:app_remask_ablation}{Remasking Strategy Ablation}
\subentry{sec:app_intervention}{Answer-Span and Guided-Repair Interventions}
\subentry{sec:app_random_remask}{Random Remasking}
\subentry{sec:app_alpha_sweep}{Alpha Sweep}
\subentry{sec:temp_sweep}{Temperature Sensitivity}
\subentry{sec:app_blockwise_restart}{Blockwise Restart at Full Remasking}
\subentry{sec:app_semantic}{Semantic Canonicalization of Answers}
\subentry{sec:app_mechanism_blocking}{Attention-Blocking Intervention}
\subentry{sec:app_repair_selector}{Repair Under the Main-Table Selector}
\subentry{sec:app_selector}{Selection Rules versus Coverage}
\appentry{sec:app_extra}{Extended Strategy and Model Comparisons}
\subentry{sec:app_strategy_space}{Strategy Space of Controlled Runs}
\subentry{sec:app_cross_model}{Cross-Model Replication of Trajectory Dependence}
\subentry{sec:app_controlled_compute_matched}{Compute-Matched Comparison}
\subentry{sec:app_odd_sweep}{ODD Diversity-Repulsion Sweep}
\subentry{sec:app_additional_benchmarks}{Additional Benchmark Snapshot}
\appentry{sec:app_openended}{Open-Ended Evaluation}
\appentry{sec:app_case_studies}{Case Studies}
\appentry{sec:app_controls}{Additional Controls}
\subentry{sec:app_kernel_matched}{Blockwise Partial Repair with a Matched Kernel (LLaDA-8B)}
\subentry{sec:app_chain_matched}{Within-Chain versus Across-Chain Pools (LLaDA-8B)}
\subentry{sec:app_compute_latency}{Compute and Latency}
\subentry{sec:app_native}{Other Selectors and Released Decoders}
\subentry{sec:app_prism}{Search with Local Edits (Prism)}
\subentry{sec:app_oracle_localization}{Verified Error Localization}
\appentry{sec:app_limitations}{Limitations}
\appentry{sec:app_broader_impacts}{Broader Impacts}
\endgroup
\clearpage

\section{Experimental Setup}
\label{sec:app_expsetup}

\paragraph{Models.}
Our primary model is LLaDA-8B-Instruct~\citep{nie2025llada}.
We additionally evaluate LLaDA-1.5~\citep{zhu2025llada15}, LLaDA-MoE-7B-A1B-Instruct~\citep{inclusionai2025lladamoe}, and Dream-Instruct-7B~\citep{ye2025dream}, covering two dLLM families at varied scales.
Qwen3-8B-Instruct~\citep{yang2025qwen3} is included as an autoregressive reference.
All models are publicly released pretrained or instruction-tuned checkpoints; no models are retrained in this work.

\paragraph{Decoding configuration.}
Table~\ref{tab:decoding_config} lists the generation configuration used for every benchmark.
All four dLLMs use the task-specific full-trajectory response length $L$, denoising step count $T$, and block length listed below. Repair retains the same response length and regenerates the selected positions using the local operator in Section~\ref{sec:prelim}.
A greedy trajectory costs $T$ forward passes and defines the $1\times$ budget unit used throughout; the per-round repair cost $C_{\mathrm{rep}}$ follows the expression in Section~\ref{sec:prelim}.
These budgets are smaller than the configurations used in the LLaDA release (which evaluates HumanEval at $L{=}512$), so our greedy numbers are below the published single-trajectory results for these checkpoints.
Because every strategy is run under the identical configuration, the repair-versus-BoN comparison remains internally matched, but absolute accuracies should not be read as reproductions of the model cards.

\begin{table}[!htbp]
\centering\small
\setlength{\tabcolsep}{5pt}
\caption{Decoding configuration per benchmark, shared by all models and all strategies. $L$ is the response length and $T$ the number of denoising steps of a single full trajectory, which defines the $1\times$ forward-pass unit. Full trajectories use blockwise decoding with block length $32$ and low-confidence remasking; local repair regenerates the remasked positions jointly.}
\label{tab:decoding_config}
\begin{tabular}{lcc}
\toprule
Benchmark & $L$ & $T$ \\
\midrule
Countdown & $128$ & $64$ \\
MATH500, GSM8K & $256$ & $128$ \\
HumanEval, MBPP & $256$ & $128$ \\
ARC-C, OpenBookQA, CommonsenseQA & $512$ & $256$ \\
\bottomrule
\end{tabular}
\end{table}

\paragraph{Seeds.}
Each arm of Table~\ref{tab:main_results} follows a fixed protocol.
Greedy decoding is deterministic ($t{=}0$) and is run once per model--task pair.
Every BoN cell is the mean of three independent runs with different decoding seeds, without exception across all $36$ cells.
The repair columns are likewise the mean of three independent chains with different decoding seeds; within each seed, $r{=}8$, $18$, and $38$ are three budgets read off the same chain, which is what the chain-level diagnostics ($\hat{\rho}$, unique-answer count, lag-$d$ agreement) are defined on.
Uncertainty is reported as a paired bootstrap over per-problem correctness (Section~\ref{sec:experiments}), resampling problem indices jointly for greedy and repair after averaging each problem's correctness across the three seeds.
The headline greedy and BoN values are checked against stored run summaries, and the repair values against saved per-problem selector outputs.
Not every diagnostic block was run with all three seeds.
Independent-sampling references use the seed set of their experimental block and can differ slightly between tables: Countdown oracle pass@$16$ appears as $82.8$ or $83.0$ against a per-seed range of $81.5$--$84.5$, with the corresponding unique-answer counts $11.46$ and $11.56$ and agreements $0.076$ and $0.073$.
These differences reflect seed and subset variation; the single-seed ODD reference is identified separately in Table~\ref{tab:controlled}.

\paragraph{Tasks.}
\textbf{Countdown} ($n{=}256$): a constrained symbolic arithmetic task in which the model must combine the given numbers using basic operations to reach a target value; correctness is verified by exact symbolic evaluation.
\textbf{MATH500} ($n{=}500$): a diverse mathematical reasoning benchmark; correctness is determined by benchmark-standard answer extraction and equivalence checking.
\textbf{HumanEval} ($n{=}164$): a Python code-generation benchmark evaluated by execution-based unit tests.
Appendix~\ref{sec:app_additional_benchmarks} extends the evaluation to further code-generation, arithmetic-reasoning, and multiple-choice benchmarks, including MBPP, GSM8K, ARC-Challenge, OpenBookQA, and CommonsenseQA, as detailed in that appendix.

\paragraph{Evaluation subsets.}
The headline accuracy tables (Table~\ref{tab:main_results} and Table~\ref{tab:additional_benchmarks}) use the full test sets listed above.
The diagnostic analyses, which require storing $16$ or $18$ candidates per problem, instead use a fixed $200$-problem subsample of Countdown and of MATH500; HumanEval is small enough that all $164$ problems are used.
This is the ``reduced evaluation subset'' referred to in the controlled, sweep, and guided-repair sections, and it applies to Tables~\ref{tab:controlled}, \ref{tab:hybrid_main}, \ref{tab:remask_ablation}, \ref{tab:guided_cross_model}, \ref{tab:alpha_sweep}, \ref{tab:temperature_sweep}, \ref{tab:blockwise_restart}, \ref{tab:semantic_canon}, \ref{tab:blocking_intervention}, \ref{tab:selector_compare}, \ref{tab:cross_model}, and \ref{tab:controlled_compute_matched}.
The subsample is drawn without replacement using the run seed, so the three seeds evaluate three different $200$-problem subsets.
Cross-seed spread in the diagnostic tables therefore reflects both decoding randomness and subset composition and should not be read as a pure decoding-variance estimate.
Diagnostic comparisons use the candidate count and seed set specified for each experiment; the single-seed panels---Figure~\ref{fig:coverage_alpha_triptych}(c) and Figure~\ref{fig:local_remask_failures}---can therefore differ from multi-seed table averages, whereas panels (a,~b) of Figure~\ref{fig:coverage_alpha_triptych} average the same three-seed runs as Table~\ref{tab:controlled}.
Within each independent-sampling/repair run, both strategies use the identical subset. The ODD rows of Table~\ref{tab:controlled} are single-seed references, as noted in its caption.

\paragraph{Candidate selection protocol.}
BoN always generates $N$ independent full trajectories; the selector depends on what feedback the task makes available.
Countdown uses exact symbolic verification: the first candidate whose expression uses the provided numbers exactly once and evaluates to the target is selected, with confidence fallback only when no candidate verifies.
HumanEval and MBPP use execution-based unit-test selection: the first candidate passing the supplied tests is selected.
MATH500 and GSM8K use self-consistency over parsed final answers, grouping mathematically equivalent answers when possible, and fall back to model confidence when no answer has majority support.
Multiple-choice benchmarks use the analogous parsed-choice self-consistency with confidence fallback.
In the repair chains, missing per-round confidence scores require a final-round fallback when self-consistency has no winner (Appendix~\ref{sec:app_repair_selector}). On HumanEval and MBPP, selection uses the evaluation tests themselves, so these numbers describe test-oracle selection. The selected BoN columns combine candidate coverage and task-specific selection.
The oracle pass@$k$ analyses remove this selector component and isolate coverage.

\paragraph{Matched-budget accounting.}
We organize comparisons by denoising forward-pass budget, using greedy decoding as the $1\times$ baseline.
For BoN-$N$, budget scales linearly with the number of independently denoised full candidates.
For Repair-$R$, budget includes the initial denoising trajectory and the additional passes used by remasking rounds.
Every repair budget we report is the measured forward-pass count logged per run, not the nominal $T{+}RT/2$; Section~\ref{sec:prelim} gives the per-round cost, which is smaller than $T/2$ whenever $\lfloor\alpha L\rfloor$ is.
Relative to the BoN column it accompanies in Table~\ref{tab:main_results}, repair at $r{=}8$, $18$, and $38$ costs a measured $4.25\times$, $8.31\times$, and $16.44\times$ greedy---$6.2\%$, $3.9\%$, and $2.7\%$ \emph{more} forward passes than BoN-$4/8/16$---so the repair columns are compared under a marginally larger budget than the independent-sampling columns they trail.
Within the dLLM family, this gives a unified axis for comparing exploration-heavy and revision-heavy inference. This accounting covers generation forward passes; it excludes verifier execution, PRM scoring, and external judge calls, and therefore does not equate wall-clock time or total FLOPs.

\paragraph{Compute resources.}
We used NVIDIA GPUs for inference. Our primary model, LLaDA-8B-Instruct, fits on a single GPU. Large-scale runs (e.g., Repair-$R{=}38$ on MATH500 with $n{=}500$) took roughly 4--8 hours per configuration. Additional sweeps and replications, including alpha sweeps, temperature sweeps, and multi-seed replication, took 1--4 hours each. The total compute across all reported experiments is estimated at approximately 300--400 GPU-hours. Additional preliminary runs not reported in the paper consumed a comparable amount of compute during exploratory evaluation.

\paragraph{Autoregressive reference.}
\label{sec:app_ar_reference}
Table~\ref{tab:ar_reference} reports Qwen3-8B-Instruct as an external autoregressive reference.
It is included only to contextualize the absolute capability gap; its decode-step counts are not compute-equivalent to dLLM denoising passes and are not a matched-budget comparison.

\begin{table}[!htbp]
\centering
\caption{Qwen3-8B-Instruct autoregressive reference results. BoN uses independent autoregressive samples at $t{=}0.4$; greedy uses deterministic decoding. The remasking-based repair operator is not applicable to causal autoregressive models.}
\label{tab:ar_reference}
\setlength{\tabcolsep}{7pt}
\begin{tabular}{lccc}
\toprule
Dataset & Greedy & BoN-$4$ & BoN-$8$ \\
\midrule
Countdown & 89.1 & 98.4 & 98.4 \\
MATH500   & 62.4 & 66.8 & 68.8 \\
HumanEval & 84.1 & 90.2 & 93.3 \\
\bottomrule
\end{tabular}
\end{table}

\paragraph{Temperature protocol.}
Greedy decoding is deterministic.
In the main comparison, both repair and BoN use stochastic decoding at $t{=}0.4$, ensuring that exploration and revision are evaluated under the same temperature regime.
Repair at $t{=}0.0$ and the deterministic fixed-point analysis are discussed separately in Appendix~\ref{sec:app_det}.
Temperature sensitivity across $t\in\{0.4,0.7,1.0\}$ for the two stochastic generation strategies is reported in Appendix~\ref{sec:temp_sweep}.

\paragraph{Statistical reporting.}
We quantify binomial-proportion uncertainty using Wilson $95\%$ confidence intervals.
Near $p{=}0.4$, the corresponding half-widths are approximately $\pm6.0$~pp on Countdown, $\pm4.3$~pp on MATH500, and $\pm7.5$~pp on HumanEval.
These Wilson intervals describe single-run proportions. The headline table reports three-seed means; the paired bootstrap averages each problem's correctness across those seeds before resampling problems. Its intervals are conditional on the evaluated seed set and do not separately estimate variation across new decoding seeds. Small differences without a reported paired interval are descriptive.
Paired comparisons, such as repair vs.\ greedy, use paired bootstrap over per-problem correctness.
A difference is labeled not statistically significant when the $95\%$ CI for the paired difference includes zero.

\begin{figure}[!htbp]
\centering
\includegraphics[width=\linewidth,height=.92\textheight,keepaspectratio]{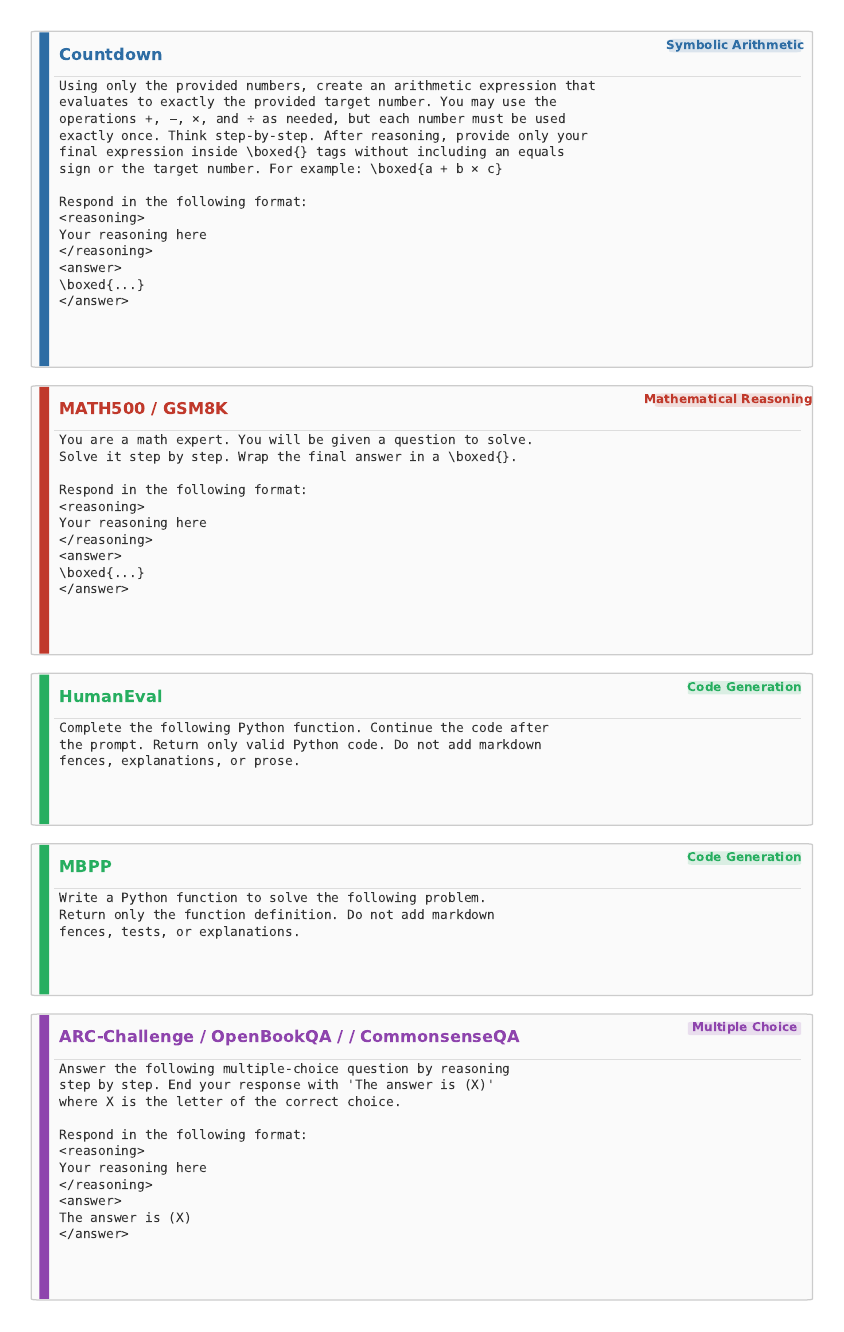}
\caption{System prompts used for all benchmarks.}
\label{fig:prompts}
\end{figure}

\paragraph{Prompt templates.}
Figure~\ref{fig:prompts} shows the exact system prompts used for all benchmarks.
MATH500 and GSM8K share the same mathematical reasoning prompt; ARC-Challenge, OpenBookQA, and CommonsenseQA share the multiple-choice prompt.

\clearpage
\section{Additional Evidence for Commitment Dynamics}
\label{sec:app_mech}

\subsection{Deterministic and Stochastic Repair Accuracy}
\label{sec:app_det}

Table~\ref{tab:det_vs_stoch} compares deterministic and stochastic repair accuracy at $r{=}7$ for LLaDA-8B. Across all three tasks, neither repair regime approaches BoN-16 accuracy, indicating that iterative repair does not recover the coverage obtained by independent candidate generation. Repair does not consistently improve over greedy decoding, with gains on some tasks but regressions or only marginal changes on others. These results show that changing the denoising temperature alone does not yield a robust accuracy improvement or close the gap to BoN-16.

\begin{table}[!htbp]
\centering
\small
\caption{Accuracy comparison at $r{=}7$ for deterministic and stochastic repair on LLaDA-8B. BoN-16 is a higher-budget reference with 16 candidates; the repair chain contains 8 states. Both repair columns report the \emph{unselected} accuracy of round $r{=}7$ itself, averaged over three seeds, whereas Table~\ref{tab:main_results} applies the chain selector over rounds $0..r$; this read-out difference is why the stochastic Countdown entry here ($22.7$) sits below the selected $r{=}8$ value ($27.2$) in Table~\ref{tab:main_results}. Table~\ref{tab:repair_selector} reports both read-outs side by side to make the effect of chain selection explicit.}
\label{tab:det_vs_stoch}
\setlength{\tabcolsep}{8pt}
\renewcommand{\arraystretch}{1.12}
\begin{tabular}{@{}lcccc@{}}
\toprule
Task & Greedy & Repair ($t{=}0.0$) & Repair ($t{=}0.4$) & BoN-16 \\
\midrule
Countdown & 25.4 & 28.9 & 22.7 & 83.2 \\
MATH500   & 33.4 & 33.0 & 34.0 & 40.1 \\
HumanEval & 26.8 & 33.5 & 29.5 & 46.7 \\
\bottomrule
\end{tabular}
\end{table}

\subsection{\texorpdfstring{Lag-$d$ Agreement}{Lag-d Agreement}}
\label{sec:app_lagd}

\begin{table}[!htbp]
\centering\small
\caption{Lag-$d$ agreement (LLaDA-8B, $N{=}16$, $t{=}0.4$).}
\label{tab:lagd}
\setlength{\tabcolsep}{4pt}
\begin{tabular}{rccc}
\toprule
$d$ & Countdown & MATH500 & HumanEval \\
\midrule
1 & 0.934 & 0.947 & 0.838 \\
2 & 0.927 & 0.945 & 0.847 \\
4 & 0.915 & 0.950 & 0.824 \\
8 & 0.896 & 0.941 & 0.799 \\
15 & 0.730 & 0.875 & 0.433 \\
\bottomrule
\end{tabular}
\end{table}

For a repair chain of length $N$, the lag-$d$ agreement $\rho_d$ is the probability that the answers at rounds $k$ and $k{+}d$ coincide, averaged over all valid pairs in the chain.
Table~\ref{tab:lagd} reports measured values for LLaDA-8B ($N{=}16$, $t{=}0.4$).
Agreement decays slowly: on Countdown it remains above $0.80$ through lag $8$ before dropping to $0.73$ at lag $15$; on MATH500 it stays above $0.87$ throughout; on HumanEval it remains near $0.80$ through lag $8$ before dropping more sharply at long lags.
The persistence of agreement over multiple lags indicates slow exploration of distinct answer states over the repair horizon covered by the evaluated sequence of candidates.

\subsection{Dream Repair: Cross-Task Mechanism Analysis}
\label{sec:app_dream}

 Table~\ref{tab:dream_transitions} shows that Dream exhibits task-dependent repair dynamics: corrective drift on Countdown, near-neutral drift on MATH500, and degradative drift on HumanEval. These rates compare repair with $t{=}0$ greedy decoding. This pattern is consistent with the interaction between task structure and local remasking: short arithmetic outputs can be corrected by small edits, whereas long
  mathematical derivations and executable code are more vulnerable to disruptions that extend beyond the locally remasked span. We have not isolated this explanation. In a sampled, kernel-matched comparison (Table~\ref{tab:dream_matched}), repair states on HumanEval are on average more accurate than independent samples, so the degradation above should be read as relative to greedy decoding.
\begin{table}[!htbp]
\centering
\caption{Dream repair correctness-transition rates (greedy $\to$ repair-$r{=}3$). The net drift, W$\to$C $-$ C$\to$W, summarizes the balance between corrections and regressions.}
\label{tab:dream_transitions}
\begin{tabular}{lrrrc}
\toprule
Task ($n$) & W$\to$C & C$\to$W & Net drift & Regime \\
\midrule
Countdown ($256$)  & $21.1\%$ & $7.0\%$  & $+14.1$~pp & Corrective \\
MATH500 ($500$)    & $3.8\%$  & $3.6\%$  & $+0.2$~pp  & Neutral walk \\
HumanEval ($164$)  & $6.7\%$  & $19.5\%$ & $-12.8$~pp & Degradative \\
\bottomrule
\end{tabular}
\end{table}

\paragraph{Dream with a matched generation kernel.}
Table~\ref{tab:dream_transitions} compares repair with greedy decoding. To compare with independent sampling under the same generation procedure, we repeat the blockwise control of the LLaDA analysis on Dream-7B: both arms use the 32-token block kernel with $N{=}16$, $t{=}0.4$, three decoding seeds, and nearly equal forwards. Gaps are repair minus independent pass@16 in percentage points, with 95\% paired problem-bootstrap intervals.

\begin{table}[!htbp]
\centering\footnotesize\setlength{\tabcolsep}{3pt}
\caption{Dream-7B, kernel-matched repair versus independent sampling ($\alpha$ is the remasked fraction). Per-state accuracy is the mean single-candidate accuracy over the 16 states or candidates; $\hat{\rho}$ is pairwise answer agreement at $\alpha{=}0.2$.}
\label{tab:dream_matched}
\resizebox{\linewidth}{!}{%
\begin{tabular}{lrrrrrrr}
\toprule
Task & Indep.\ pass@16 & Gap $\alpha{=}0.2$ & Gap $\alpha{=}0.5$ & Gap $\alpha{=}1.0$ & $\hat{\rho}$ rep./ind. & Acc.\ rep. & Acc.\ ind. \\
\midrule
Countdown & 77.3 & $-49.7$ [$-54.5,-44.7$] & $-47.3$ [$-52.2,-42.5$] & $+0.7$ [$-2.0,+3.5$] & 0.935/0.118 & 26.7 & 26.1 \\
MATH500 & 64.7 & $-29.3$ [$-34.5,-24.2$] & $-27.3$ [$-32.2,-22.5$] & $-0.8$ [$-3.8,+2.3$] & 0.899/0.357 & 33.3 & 33.1 \\
HumanEval & 61.6 & $-14.2$ [$-19.9,-8.3$] & $-6.3$ [$-12.0,-0.6$] & $+2.0$ [$-1.8,+5.9$] & 0.752/0.362 & 45.2 & 35.9 \\
\bottomrule
\end{tabular}}
\end{table}

As on LLaDA-8B, partial repair ($\alpha\le0.5$) has lower coverage than independent sampling on all three tasks, while full restart ($\alpha{=}1$) shows no detectable difference from it. The gap is smallest on HumanEval, where repair states are on average more accurate than independent samples, so the HumanEval degradation in Table~\ref{tab:dream_transitions} concerns greedy decoding, not repair states relative to sampled candidates. The cause of the task dependence is not isolated here.

\paragraph{Answer exposure across models and tasks.}
We extend the confidence comparison to four models on Countdown and MATH500. For up to 100 deterministic ($t{=}0$) responses per model--task pair, we measure mean confidence within the extracted answer span and its exposure to confidence-based remasking. Define the exposure ratio as the fraction of extracted answer tokens selected by the lowest-confidence $\lceil\alpha L\rceil$ mask, divided by $\alpha{=}0.2$; values below one indicate relative protection and values above one indicate relative exposure. This audit rounds the mask count upward, while repair uses $\lfloor\alpha L\rfloor$. The ``Any'' rate counts responses with at least one answer token in that set. Valid span counts range from 58 to 100, with only 58 valid Dream-Countdown responses, so the confidence and exposure summaries cover responses with successfully extracted answer spans.

Table~\ref{tab:conf_model_comparison} pairs these measurements with outcomes from separate stochastic diagnostic runs ($t{=}0.4$): repair agreement and the independent-minus-repair pass@16 gap at $N{=}16$, and the unselected round-7 accuracy minus greedy accuracy. These outcomes belong to the diagnostic audit and differ from the multi-seed, chain-selected headline results in Table~\ref{tab:main_results}.

\begin{table}[!htbp]
\centering\small
\setlength{\tabcolsep}{3pt}
\caption{Answer confidence, exposure, and repair outcomes across four models and two tasks. CD denotes Countdown and M5 denotes MATH500. $n$ counts valid answer spans; ``Any'' is a percentage. Gap and Gain are percentage-point differences under the diagnostic protocols specified in the text. The Dream rows were recomputed on the same generated sequences after applying Dream's one-position logit shift, which the original audit omitted (the repair operator already applied it); the unshifted values were 0.014/0.008 confidence, 4.253/3.986 exposure and 100.0/98.9 ``Any''.}
\label{tab:conf_model_comparison}
\begin{tabular}{llrrrrrrr}
\toprule
Model & Task & $n$ & Conf. & Exposure & Any (\%) & $\hat{\rho}$ & Gap & Gain \\
\midrule
LLaDA-8B & CD & 98 & 0.963 & 0.557 & 93.9 & 0.928 & 52.0 & -2.7 \\
LLaDA-8B & M5 & 97 & 0.986 & 0.376 & 52.6 & 0.943 & 22.5 & +0.6 \\
LLaDA-1.5 & CD & 97 & 0.952 & 0.502 & 91.8 & 0.951 & 57.7 & +4.1 \\
LLaDA-1.5 & M5 & 100 & 0.986 & 0.250 & 47.0 & 0.959 & 28.2 & +0.8 \\
LLaDA-MoE & CD & 94 & 0.688 & 0.390 & 80.9 & 0.973 & 49.7 & +0.5 \\
LLaDA-MoE & M5 & 90 & 0.599 & 0.871 & 76.7 & 0.869 & 35.0 & -0.7 \\
Dream-7B & CD & 58 & 0.950 & 2.651 & 98.3 & 0.656 & 26.0 & +11.9 \\
Dream-7B & M5 & 94 & 0.957 & 1.310 & 92.6 & 0.857 & 35.5 & -0.5 \\
\bottomrule
\end{tabular}
\end{table}

\begin{table}[!htbp]
\centering\small
\setlength{\tabcolsep}{5pt}
\caption{Descriptive Spearman correlations across the eight model--task cells. Task-centered correlations subtract each task's mean from both quantities. The two-sided exact permutation test exchanges four model blocks while preserving the two tasks within each block; the eight cells represent four models evaluated on two tasks each. Recomputed with the corrected Dream audit rows.}
\label{tab:exposure_correlations}
\begin{tabular}{llrrr}
\toprule
Measurement & Outcome & $\rho_s$ & Task-centered & Block $p$ \\
\midrule
Answer confidence & Agreement $\hat{\rho}$ & +0.167 & +0.048 & 0.875 \\
Answer confidence & Coverage gap & -0.286 & -0.119 & 0.375 \\
Answer confidence & Repair gain & +0.071 & +0.190 & 0.917 \\
Exposure ratio & Agreement $\hat{\rho}$ & -0.881 & -0.976 & 0.042 \\
Exposure ratio & Coverage gap & +0.071 & -0.452 & 0.750 \\
Exposure ratio & Repair gain & -0.095 & +0.429 & 0.792 \\
Any answer remasked & Agreement $\hat{\rho}$ & -0.619 & -0.667 & 0.083 \\
Any answer remasked & Coverage gap & +0.333 & +0.310 & 0.542 \\
Any answer remasked & Repair gain & 0.000 & -0.214 & 1.000 \\
\bottomrule
\end{tabular}
\end{table}

Exposure is associated with agreement ($\rho_s{=}-0.881$), while its correlations with the coverage gap ($+0.071$) and repair gain ($-0.095$) are weak (Table~\ref{tab:exposure_correlations}). The task-centered agreement correlation is $-0.976$; the uncentered correlation has exact model-block $p{=}0.042$ across the 24 permutations. These small-sample, cross-protocol comparisons are descriptive. (The earlier problem-bootstrap interval for the exposure--agreement correlation was computed with the unshifted Dream values and has not been recomputed.) Dream has above-uniform exposure on both tasks, but positive repair gain only on Countdown. Thus answer accessibility characterizes how readily answers can change, while the usefulness of those changes must be assessed through the resulting correctness and coverage of the candidate pool.

\section{Robustness and Alternative Repair Operators}
\label{sec:app_robust}

\subsection{Remasking Strategy Ablation}
\label{sec:app_remask_ablation}

\begin{figure}[!htbp]
\centering
\includegraphics[width=\linewidth]{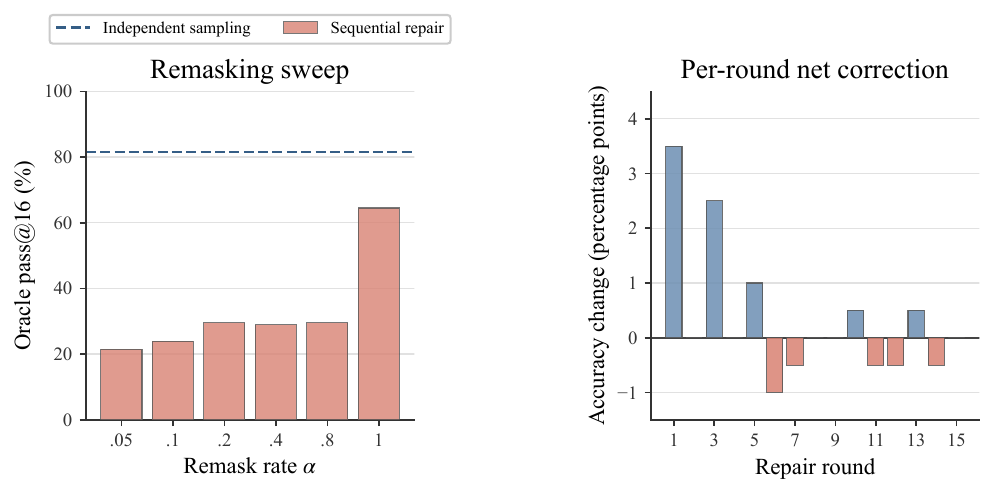}
\caption{Countdown diagnostics (LLaDA-8B, single seed, $n{=}200$, $t{=}0.4$). The left panel shows the remasking sweep; $\alpha{=}1$ uses a joint-update restart. The right panel shows per-round accuracy changes at $\alpha{=}0.2$, computed as unconditional W$\to$C minus C$\to$W rates with the common denominator $n$, following the accuracy-drift definition in Section~\ref{sec:prelim}.}
\label{fig:local_remask_failures}
\end{figure}

Table~\ref{tab:remask_ablation} reports the remasking strategy ablation discussed in the main text. All columns are means over three decoding seeds, with a 95\% $t$-interval on pass@16 (2 degrees of freedom, conditional on the observed seeds); the earlier version mixed aggregation (a three-seed mean for low-confidence, single-seed values for the other strategies). Figure~\ref{fig:local_remask_failures} shows the remasking sweep and per-round accuracy changes on Countdown: early corrections are followed by small changes across later rounds.

\begin{table}[!htbp]
\centering\setlength{\tabcolsep}{5pt}
\caption{Remasking strategy ablation on MATH500 with LLaDA-8B. Accuracy at $r{=}3$ and $r{=}7$ is the unselected accuracy of that round, matching the read-out of Table~\ref{tab:det_vs_stoch}; $\hat{\rho}$, Unique/16, and pass@16 are computed over 16 candidates from a single repair chain. Independent sampling serves as a trajectory-level reference for comparison with all five local remasking strategies. All values are means over three decoding seeds; pass@16 additionally reports a 95\% $t$-interval over seeds (2 degrees of freedom, conditional on the observed seeds).}
\label{tab:remask_ablation}
\begin{tabular}{lccccc}
\toprule
Strategy & Acc $r{=}3$ & Acc $r{=}7$ & $\hat{\rho}$ & Unique/16 & pass@16 \\
\midrule
\textit{Independent sampling} & \textit{--} & \textit{--} & \textit{0.328} & \textit{7.62} & \textit{63.8\%} \\
\midrule
Low-confidence           & 32.5\% & 32.5\% & 0.934 & 1.36 & 37.0\% [28.0, 46.0] \\
Random                   & 32.5\% & 33.5\% & 0.923 & 1.31 & 36.3\% [30.1, 42.6] \\
Answer-span (forced)     & 34.0\% & 33.5\% & 0.893 & 1.60 & 38.2\% [29.7, 46.6] \\
PRM (low-score suffix)     & 33.5\% & 33.5\% & 0.976 & 1.12 & 36.7\% [27.9, 45.5] \\
PRM + answer-span        & 35.0\% & 35.5\% & 0.912 & 1.53 & 38.2\% [29.9, 46.4] \\
\bottomrule
\end{tabular}
\end{table}

\subsection{Answer-Span and Guided-Repair Interventions}
\label{sec:app_intervention}

This section collects local remasking interventions used to test whether changing the edited token subset can reduce inter-trajectory dependence. In addition to standard low-confidence remasking, we evaluate random remasking, forced answer-span remasking, PRM-guided suffix remasking, and a combination of PRM guidance with answer-span remasking. These interventions target plausible local failure sources, but they do not restore independent answer coverage.
The main remasking ablations use the stochastic setting $t{=}0.4$. Unless otherwise specified, results in this subsection use this stochastic setting; the deterministic Answer-Span experiment below is reported separately as a mechanism-isolation diagnostic of local repair.

Confidence-based remasking selects the $\alpha$ fraction of tokens with lowest predicted confidence for remasking. For mathematical outputs containing a \verb|\boxed{}| answer token, the model often assigns high predicted probability to the answer token early in denoising, so confidence-based remasking tends to exclude it across repair rounds. When answer tokens are frozen and reasoning tokens are remasked, bidirectional attention can regenerate reasoning conditioned on both the prompt and the frozen answer: the model may rationalize the existing answer rather than re-derive it, so correctness changes are unlikely when the answer token is never remasked.

Answer-state preservation varies across model families. LLaDA-MoE provides the clearest evidence: under deterministic denoising, $88.7\%$ of output texts change at $r{=}1$, yet W$\to$C and C$\to$W transition rates are $0\%$ for all $r$ from 1 to 7, consistent with answer tokens remaining fixed. LLaDA-8B's answer tokens receive somewhat lower confidence scores, so occasional remasking occurs in early rounds, producing small but non-zero transition rates that remain approximately balanced.

\begin{figure}[!htbp]
\centering
\includegraphics[width=\linewidth]{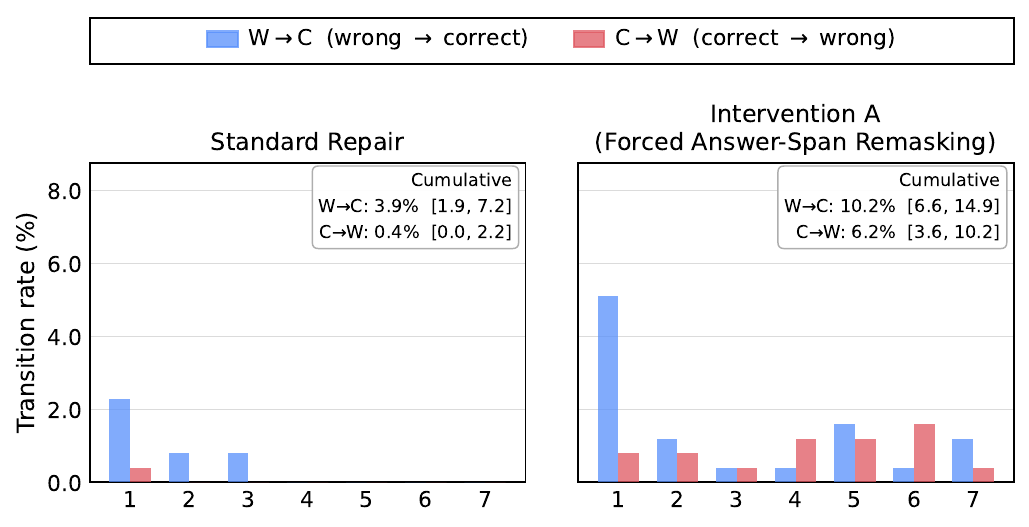}
\caption{Per-round W$\to$C and C$\to$W transition rates for matched deterministic standard repair and the deterministic Answer-Span intervention. Forcing answer-span remasking breaks the fixed point but increases both repairs and corruptions (LLaDA-8B, Countdown, $\alpha{=}0.2$, $t{=}0.0$, $n{=}256$).}
\label{fig:intervention_a}
\end{figure}

We additionally run a deterministic Answer-Span intervention as a focused test of the fixed-point mechanism. Unlike the main stochastic ablations, this diagnostic uses $t{=}0.0$: answer-span tokens are forced into the remask pool at every repair round, so the answer is always regenerated rather than protected by confidence. This setting isolates whether answer-span exposure can break deterministic answer preservation without the confound of stochastic drift. Figure~\ref{fig:intervention_a} compares the resulting per-round W$\to$C and C$\to$W rates against a matched deterministic standard-repair baseline.

\begin{figure}[!htbp]
\centering
\includegraphics[width=0.62\linewidth]{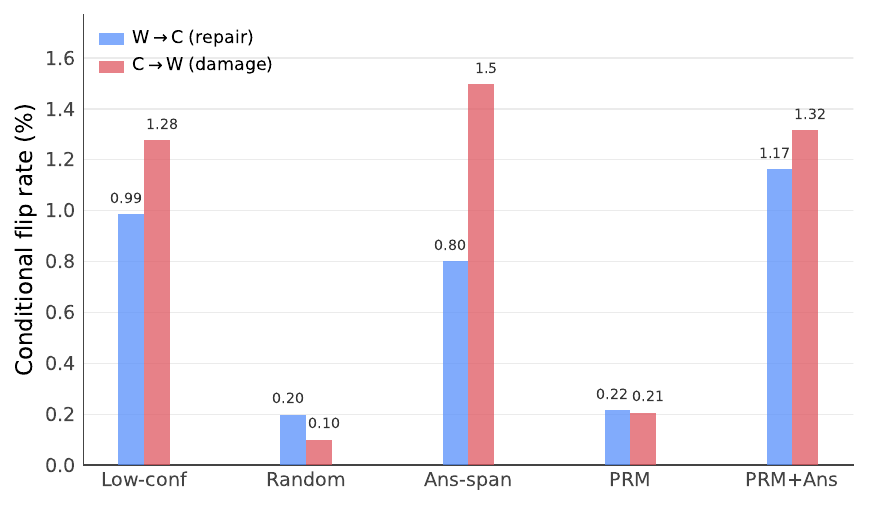}
\caption{Mean conditional flip rates (W$\to$C and C$\to$W) across repair rounds for five remasking strategies (LLaDA-8B, MATH500, $\alpha{=}0.2$, $t{=}0.4$). Each direction is normalized by the number of responses eligible for that transition.}
\label{fig:flip_rates}
\end{figure}

Figure~\ref{fig:flip_rates} summarizes conditional correction and regression rates for the five stochastic remasking strategies on MATH500. These rates use different denominators: previously incorrect responses for W$\to$C and previously correct responses for C$\to$W. Their difference therefore differs from the unconditional accuracy drift defined in Section~\ref{sec:prelim}. Together with Table~\ref{tab:remask_ablation}, they show that exposing local errors permits both corrections and regressions while coverage remains below the coverage achieved by independent candidate generation.

\paragraph{Guided-repair diagnostics.}
\label{sec:app_guided_cross}
Beyond answer-span exposure, we also test guided local edits that target plausible reasoning errors. Table~\ref{tab:guided_cross_model} reports selected guided-repair diagnostics on answer-structured tasks for LLaDA-1.5 and LLaDA-MoE. We restrict these appendix-only runs to Countdown and MATH500 because the interventions rely on identifiable answer spans or PRM step scores; HumanEval involves code-level
syntactic validity and is not directly targeted by these guidance operators. These runs use the same stochastic repair setting on the same reduced evaluation subset as the controlled analyses. Guided repair can help in some model and task pairs, but the gains are uneven and remain well below matched-budget BoN.

\begin{table}[!htbp]
\centering\small
\setlength{\tabcolsep}{4pt}
\caption{Cross-model guided repair variants. Standard repair and guided variants are evaluated on the same reduced controlled-analysis subset; guided variants are appendix-only runs.}
\label{tab:guided_cross_model}
\begin{tabular}{llccccc}
\toprule
Model & Task & Round & Standard & Answer span & PRM & PRM+ans \\
\midrule
LLaDA-1.5 & Countdown & $r{=}3$ & 21.9\% & 26.5\% & 29.5\% & 19.0\% \\
          &           & $r{=}7$ & 23.2\% & 24.0\% & 24.5\% & 26.5\% \\
\cmidrule(lr){2-7}
          & MATH500   & $r{=}3$ & 33.4\% & 37.5\% & 35.0\% & 38.5\% \\
          &           & $r{=}7$ & 34.0\% & 34.0\% & 32.0\% & 38.5\% \\
\midrule
LLaDA-MoE & MATH500   & $r{=}3$ & 34.9\% & 35.0\% & 34.5\% & 34.5\% \\
          &           & $r{=}7$ & 34.7\% & 36.0\% & 40.5\% & 36.0\% \\
\cmidrule(lr){2-7}
          & Countdown & $r{=}3$ & 41.9\% & 33.0\% & 38.5\% & 41.0\% \\
          &           & $r{=}7$ & 43.9\% & 35.5\% & 43.5\% & 44.5\% \\
\bottomrule
\end{tabular}
\end{table}

No single guided variant dominates across models, tasks, and repair rounds. Combining PRM guidance with answer-span remasking helps in selected configurations, but PRM-only or even standard repair is stronger in others. Guided variants can improve some settings, yet the gains remain uneven and do not overturn the broader compute-allocation advantage of independent exploration over repeated local refinement of the same initial candidate.

\paragraph{PRM-guided suffix selection.}
Qwen2.5-Math-PRM-7B scores a completed response after deterministic segmentation: explicit ``Step'' markers take precedence, followed by blank-line blocks and then nonempty lines. We select the first segment in textual order with score below $0.5$, then collect tokens from that segment and its successors up to the $\lfloor\alpha L\rfloor$ mask budget. If the suffix is too short, the remaining positions are filled by globally lowest-confidence tokens. If no segment falls below the threshold, segmentation fails, or PRM scoring/alignment fails, selection falls back to global low confidence. Unselected tokens, including later reasoning and answer tokens, remain visible during regeneration. The combined PRM+answer variant additionally remasks the detected answer span, so its mask count can exceed the nominal budget. ``First'' specifies textual order; the low score is a heuristic signal for choosing an edit location.

\paragraph{On the role of PRM localization.}
Qwen2.5-Math-PRM-7B provides a heuristic remasking location. We audited 100 LLaDA-8B MATH500 traces, sampling at most one repair round per problem. GPT-5.5 independently identified the first substantively invalid segment from the problem, reference answer, and segmented reasoning, with PRM scores and selections hidden. Error-presence agreement was $91.0\%$ (problem-bootstrap $95\%$ CI: $[85.0,96.0]$), while exact first-segment agreement was $76.0\%$ ($[67.0,84.0]$). Thus, detecting whether a trace contains an error is easier than locating its first erroneous segment. These estimates measure agreement with a model judge; the guided-repair results should be interpreted with this localization uncertainty.

\paragraph{Task-verifier-guided repair.}
\label{sec:app_verifier_repair}
On Countdown, we also evaluate LLaDA-8B with a deterministic arithmetic verifier and a text-based rule for selecting repair positions ($n{=}200$, single seed, $N{=}16$, $t{=}0.4$, $\alpha{=}0.2$). The verifier checks that the final expression uses the supplied numbers exactly once and evaluates to the target within a $10^{-5}$ numerical tolerance. Verified-correct responses are frozen. For an incorrect response, the rule finds the first explicitly false arithmetic equality, or falls back to the invalid final expression. Repair prioritizes the detected final-answer span, then fills the fixed mask budget from the targeted error and its textual suffix; any remaining mask positions are filled in ascending order of token confidence.

On the 200 initial responses, verifier correctness agrees with the stored evaluation labels in all 200 cases. Among the 157 incorrect responses, the rule identifies 28 false local equalities and 124 invalid final expressions; five use the parsing fallback. The resulting $152/157{=}96.8\%$ targeting rate describes the availability of a rule-selected span, and does not establish whether that span contains the first underlying reasoning error.

\begin{table}[!htbp]
\centering\small
\setlength{\tabcolsep}{6pt}
\caption{Task-verifier-guided repair on Countdown with LLaDA-8B (single seed, 200 problems). All strategies provide 16 candidate states. Agreement is recomputed from parsed answers, pooling parse failures as one symbol. Costs count generation-model forwards and exclude verifier computation; freezing correct responses reduces the repair cost.}
\label{tab:verifier_repair}
\begin{tabular}{lrrrr}
\toprule
Strategy & pass@16 (\%) & Unique/16 & $\hat{\rho}$ & Forwards \\
\midrule
Confidence repair & 29.5 & 1.33 & 0.928 & 454.0 \\
Task-verifier repair & 30.5 & 1.60 & 0.878 & 350.2 \\
Independent sampling & 81.5 & 11.60 & 0.071 & 1024.0 \\
\bottomrule
\end{tabular}
\end{table}

Task-verifier repair reaches $30.5\%$ pass@16 and $1.60$ unique answers (Table~\ref{tab:verifier_repair}), compared with $29.5\%$ and $1.33$ for confidence repair. The one-point coverage difference is descriptive in this single-seed comparison. Candidate counts are matched while compute differs; task-defined correctness feedback and heuristic error targeting leave a large gap to independent sampling under the evaluated sequential masking and regeneration procedure.

\subsection{Random Remasking}
\label{sec:app_random_remask}

Under uniform random remasking, positions are drawn uniformly at each round, so answer tokens are remasked with probability ${\approx}\alpha$ rather than being systematically protected. Table~\ref{tab:random_remask} shows that accuracy remains near greedy throughout, ruling out confidence-token avoidance as the sole source of persistent dependence between successive candidates in the repair chain.

\begin{table}[!htbp]
\centering\small\setlength{\tabcolsep}{5pt}
\caption{Per-round accuracy (\%) under uniform random remasking ($\alpha{=}0.2$, $t{=}0.4$, LLaDA-8B). BoN-16 is an independent-sampling reference at higher compute.}
\label{tab:random_remask}
\begin{tabular}{lcccccc}
\toprule
Dataset & Greedy & $r{=}1$ & $r{=}3$ & $r{=}7$ & $r{=}15$ & BoN-16 \\
\midrule
Countdown & 25.4 & 24.2 & 27.3 & 22.3 & 21.9 & \textbf{83.2} \\
MATH500   & 33.4 & 34.4 & 32.2 & 33.6 & 33.4 & \textbf{40.1} \\
HumanEval & 26.8 & 26.2 & 29.3 & 29.9 & 30.5 & \textbf{46.7} \\
\bottomrule
\end{tabular}
\end{table}

\subsection{Alpha Sweep}
\label{sec:app_alpha_sweep}

Table~\ref{tab:alpha_sweep} reports $\hat{\rho}$, unique answers per 16 draws, and oracle pass@16 accuracy as a function of remask ratio $\alpha$ for sequential repair on Countdown (LLaDA-8B, $t{=}0.4$, $N{=}16$). Independent sampling at $t{=}0.4$ is included as a reference row. Because repair budget varies with $\alpha$, the pass@16 numbers here should be read as trend diagnostics rather than matched-budget efficiency comparisons.

\begin{table}[!htbp]
\centering
\small
\caption{Alpha sweep: sequential repair on Countdown; independent sampling included as a reference. Repair budget varies with $\alpha$; independent sampling uses 1024 passes. pass@16 is oracle, included as a diagnostic trend only.}
\label{tab:alpha_sweep}
\begin{tabular}{lcccc}
\toprule
Strategy & $\alpha$ & pass@16 & $\hat{\rho}$ & Unique/16 \\
\midrule
Repair            & 0.05 & 21.5 & 0.998 & 1.01  \\
Repair            & 0.10 & 24.0 & 0.960 & 1.16  \\
Repair            & 0.20 & 29.0 & 0.930 & 1.31  \\
Repair            & 0.40 & 29.0 & 0.910 & 1.44  \\
Repair            & 0.80 & 29.5 & 0.769 & 2.21  \\
Repair            & 1.00 & 64.5 & 0.579 & 3.77  \\
Repair (fairsteps)& 1.00 & 41.5 & 0.666 & 3.14  \\
Repair (fresh-seed)& 1.00 & 46.0 & 0.652 & 3.21  \\
\midrule
Independent sampling & -- & 82.8 & 0.076 & 11.46 \\
\bottomrule
\end{tabular}
\end{table}

To isolate the effect of $\alpha$ under comparable compute, Table~\ref{tab:alpha_budget_matched_cd} reports a second sweep in which repair rounds are adjusted so that all rows use approximately the same total forward-pass budget. The $\alpha{=}0.40$ row uses full denoising steps ($T$) rather than half steps ($T/2$); this is an empirical adjustment based on pilot runs showing that half-step denoising becomes unstable when remasking $40\%$ of tokens, whereas lower $\alpha$ values remain stable under the reduced budget. For $\alpha \leq 0.8$, increasing the remask ratio lowers $\hat{\rho}$ but yields only small gains in unique answers. The apparent jump at $\alpha{=}1.0$ requires additional controls: the fairsteps variant gives each repair round a full $T$ denoising steps, matching the per-candidate denoising budget of
  independent sampling, while the fresh-seed variant resets the RNG state at each repair round to remove cross-round stochastic accumulation. Both of these controls remain below independent sampling in pass@16 and unique-answer coverage. However, both still regenerate the response by updating all positions jointly, which differs from independent sampling's blockwise procedure. Appendix~\ref{sec:app_blockwise_restart} isolates this factor and shows that once the update schedule is also matched, a genuine full-remask restart recovers independent-sampling coverage; the residual in the fairsteps/fresh-seed rows is therefore attributable to the update schedule rather than to persistent dependence after a true restart.

Because the full-remask results are scattered across three tables that use different regeneration settings, we state the mapping explicitly. All of them are joint-update restarts at $\alpha{=}1$ on Countdown with LLaDA-8B, and they differ only in per-round denoising steps, RNG handling, and how many runs are averaged:
(i) Table~\ref{tab:alpha_sweep}, $\alpha{=}1.0$ row, pass@16 $64.5$---the original joint update with $T/2$ steps per round and no RNG reset ($559$ forwards);
(ii) Table~\ref{tab:alpha_sweep}, the fairsteps ($41.5$) and fresh-seed ($46.0$) rows---the same joint update with a full $T$ steps per round ($1{,}039$ forwards), the fresh-seed row additionally resetting the RNG each round;
(iii) Table~\ref{tab:blockwise_restart}, the Joint column, pass@16 $46.8$---the fresh-seed full-$T$ joint update of (ii), averaged over two complete runs ($46.0$ and $47.5$), so the $46.0$ in (ii) is one of the two runs that compose $46.8$ rather than independent corroboration of it.
The spread from $41.5$ to $64.5$ among joint restarts is itself part of the finding: with no retained state, coverage is set by the regeneration schedule rather than by dependence, and no joint variant approaches the $80.0$ of the matched blockwise restart using the independent sampler's regeneration schedule.

\begin{table}[!htbp]
\centering
\small
\caption{Approximately matched-budget alpha sweep on Countdown (LLaDA-8B, $t{=}0.4$). Repair rounds are chosen so that all settings use roughly the same total forward-pass budget per sample.}
\label{tab:alpha_budget_matched_cd}
\begin{tabular}{ccccc}
\toprule
$\alpha$ & Rounds & Repair steps & Avg.\ passes & Accuracy \\
\midrule
0.05 & 64 & $T/2$ & 512 & 19.5 \\
0.10 & 34 & $T/2$ & 506 & 24.6 \\
0.20 & 17 & $T/2$ & 506 & 21.9 \\
0.40 & 8  & $T$   & 480 & 21.1 \\
0.80 & 6  & $T$   & 454 & 17.6 \\
1.00 & 6  & $T$   & 454 & 5.5 \\
\bottomrule
\end{tabular}
\end{table}

\subsection{Temperature Sensitivity}
\label{sec:temp_sweep}

Table~\ref{tab:temperature_sweep} extends the controlled comparison to $t$ from $0.4$ to $1.0$ for both sequential repair and independent sampling at the same temperature settings.

\begin{table}[!htbp]
\centering
\small
\caption{Temperature sweep: sequential repair and independent sampling on Countdown, MATH500, and HumanEval (LLaDA-8B, $N{=}16$). Independent sampling is a reference; repair-16 uses ${\approx}45\%$ of the compute of independent sampling-16 (454 forward passes on Countdown, 1024 for independent sampling under the same Countdown configuration).}
\label{tab:temperature_sweep}
\begin{tabular}{llccccc}
\toprule
Dataset & Strategy & $t$ & $\hat{\rho}$ & Unique/16 & pass@1 & pass@16 \\
\midrule
Countdown & Repair      & 0.4 & 0.930 & 1.31  & 24.5\% & 29.0\% \\
          &             & 0.7 & 0.916 & 1.43  & 17.0\% & 20.0\% \\
          &             & 1.0 & 0.878 & 1.65  & 19.0\% & 25.5\% \\
\cmidrule(lr){2-7}
          & Independent & 0.4 & 0.076 & 11.46 & 25.2\% & 82.8\% \\
          &             & 0.7 & 0.050 & 12.53 & 19.5\% & 81.0\% \\
          &             & 1.0 & 0.041 & 13.10 & 17.0\% & 84.0\% \\
\midrule
MATH500   & Repair      & 0.4 & 0.941 & 1.34  & 35.0\% & 37.0\% \\
          &             & 0.7 & 0.934 & 1.36  & 33.5\% & 34.5\% \\
          &             & 1.0 & 0.925 & 1.59  & 33.0\% & 35.0\% \\
\cmidrule(lr){2-7}
          & Independent & 0.4 & 0.348 & 6.77  & 34.0\% & 63.8\% \\
          &             & 0.7 & 0.333 & 7.16  & 36.5\% & 65.5\% \\
          &             & 1.0 & 0.306 & 7.51  & 32.0\% & 69.5\% \\
\midrule
HumanEval & Repair      & 0.4 & 0.800 & 2.29  & 27.2\% & 35.6\% \\
          &             & 0.7 & 0.774 & 2.48  & 26.8\% & 34.8\% \\
          &             & 1.0 & 0.645 & 3.74  & 26.8\% & 36.6\% \\
\cmidrule(lr){2-7}
          & Independent & 0.4 & 0.296 & 8.78  & 28.7\% & 53.0\% \\
          &             & 0.7 & 0.169 & 11.57 & 27.4\% & 55.5\% \\
          &             & 1.0 & 0.092 & 13.34 & 23.2\% & 57.3\% \\
\bottomrule
\end{tabular}
\end{table}

\subsection{Blockwise Restart at Full Remasking}
\label{sec:app_blockwise_restart}

At $\alpha{=}1$, repair retains no tokens from the previous completion and is therefore an independent restart. What such a restart recovers depends on how the response is regenerated. To separate the update schedule from any residual dependence, we compare two full-remask restarts against independent sampling on LLaDA-8B. Both restarts start from the prompt plus a fully masked response, use fresh randomness, and match independent sampling's nominal denoising allocation. The \emph{Joint} variant lets all masked response positions compete at every step (and adds one forward pass per round to recompute confidence, giving $1{,}039$ vs.\ $1{,}024$ measured forwards on Countdown and $2{,}063$ vs.\ $2{,}048$ on MATH500/HumanEval). The \emph{Blockwise} variant instead reuses independent sampling's exact blockwise procedure, completing one $32$-token block before opening the next and revealing the same number of tokens per denoising step as in the independent-sampling reference.

\begin{table}[!htbp]
\centering\small
\setlength{\tabcolsep}{8pt}
\caption{Full-remask restart at $\alpha{=}1$ on LLaDA-8B (pass@16, \%). Values average two complete runs. Joint updates all response positions jointly; Blockwise uses independent sampling's blockwise restart kernel. Matching the blockwise generation procedure recovers coverage close to independent sampling across each of the three evaluated tasks.}
\label{tab:blockwise_restart}
\begin{tabular}{lccc}
\toprule
Task & Independent & Joint & Blockwise \\
\midrule
Countdown & 83.0 & 46.8 & \textbf{80.0} \\
MATH500   & 63.0 & 45.5 & \textbf{64.8} \\
HumanEval & 52.1 & 43.3 & \textbf{53.4} \\
\bottomrule
\end{tabular}
\end{table}

Table~\ref{tab:blockwise_restart} shows that with no retained state, the blockwise restart is close to independent sampling (Countdown $80.0$ vs.\ $83.0$, with $11.65$ vs.\ $11.56$ unique answers and $0.071$ vs.\ $0.073$ agreement; HumanEval $8.73$ vs.\ $8.82$ unique, $0.297$ vs.\ $0.296$ agreement), whereas the joint update is far more concentrated ($3.21$ unique answers and $0.649$ agreement on Countdown, $5.93$ and $0.498$ on HumanEval). The full-remask comparison identifies the generation schedule as the source of the large restart deficit. At $\alpha{<}1$, the evaluated procedures jointly change retained state, chain construction, mask ratio, denoising allocation, and regeneration schedule. Appendix~\ref{sec:app_kernel_matched} matches the kernel and denoising allocation at $\alpha{<}1$; the gap then persists, so the schedule accounts for little of the partial-repair deficit, while retained state and chain construction remain coupled. For Countdown, MATH500, and HumanEval, Blockwise minus Joint is $33.2/19.3/10.1$ points; Joint minus the single-seed partial repair is $17.3/4.5/9.2$ points. These differences compare point estimates from distinct protocols and cannot be added as a causal decomposition. They show why generation procedure must be considered when interpreting the high agreement and limited coverage of local repair. We have not traced why joint restarts concentrate. One hypothesis, consistent with the recommendation of semi-autoregressive decoding for LLaDA-Instruct~\citep{nie2025llada}, is that confidence-ordered joint decoding fixes the length, format and answer slot early, leaving little room for sampling noise to change the answer, whereas blockwise decoding generates the reasoning before the answer. A per-step trace of when answer positions are committed would test this hypothesis.

\subsection{Semantic Canonicalization of Answers}
\label{sec:app_semantic}

Because $\hat{\rho}$ and unique-answer counts operate on extracted answers, surface-form variation could in principle inflate the diversity gap. We therefore recompute the diagnostics after conservative, task-specific semantic canonicalization on LLaDA-8B: Countdown expressions are evaluated with exact rational arithmetic and grouped by value; MATH500 answers are grouped with the same mathematical-equivalence checker used by the correctness evaluator; and HumanEval programs are grouped by their return/exception signatures for calls whose arguments can be parsed from the benchmark tests. Each parsed call is executed once. These signatures establish agreement on those calls only; they do not prove full program equivalence. Cases without a usable execution signature are grouped using exact identity of their extracted program text.

\begin{table}[!htbp]
\centering\small
\setlength{\tabcolsep}{6pt}
\caption{Semantic canonicalization on LLaDA-8B ($N{=}16$, $t{=}0.4$). ``Classes'' is the mean number of equivalence classes among $16$ candidates (Independent / Repair); ``Gap retained'' is the Independent$-$Repair difference in classes as a fraction of the corresponding difference in distinct texts; $\hat{\rho}$ is the semantic pairwise agreement (Independent / Repair).}
\label{tab:semantic_canon}
\begin{tabular}{lccc}
\toprule
Dataset & Classes (Ind./Rep.) & Gap retained & $\hat{\rho}$ (Ind./Rep.) \\
\midrule
Countdown & 9.69 / 1.31 & 81.6\% & 0.128 / 0.931 \\
MATH500   & 6.24 / 1.36 & 94.4\% & 0.381 / 0.943 \\
HumanEval & 6.11 / 1.61 & 67.5\% & 0.446 / 0.900 \\
\bottomrule
\end{tabular}
\end{table}

Table~\ref{tab:semantic_canon} shows that canonicalization lowers absolute diversity, most strongly for independent sampling, but the Independent$-$Repair unique-answer gap is largely preserved ($81.6\%$, $94.4\%$, and $67.5\%$ of the exact-match gap on Countdown, MATH500, and HumanEval). Semantic pairwise agreement remains far higher for repair than for independent sampling on every task. Oracle pass@16 is unchanged because the task evaluators already score correctness by execution or mathematical equivalence. Surface variation therefore explains part of the absolute unique-answer difference but not the answer-coverage collapse.

\subsection{Attention-Blocking Intervention}
\label{sec:app_mechanism_blocking}

We test how access to retained context changes answer concentration with a two-stage Countdown intervention ($N{=}16$, 200 problems per run) on three LLaDA-family models. Forward counts match across the three repair arms within each model; independent sampling uses its standard full-trajectory budget. Stage~1 regenerates low-confidence tokens outside the detected answer span while varying which retained positions the regeneration may attend to; Stage~2 identically remasks and regenerates the answer span in all arms. We compare no blocking, blocking the retained positions that contain the answer, and blocking an equal number of randomly chosen retained positions outside the answer span. Span detection succeeds on $96.0\%$--$98.5\%$ of cases; undetected cases remain in their arm and receive no span-specific blocking or regeneration. Stage~2 uses $T/2$ steps for LLaDA-8B and $T$ for LLaDA-1.5 and LLaDA-MoE. LLaDA-8B values average two complete runs; the other models each have one complete run. Thus cross-model effect sizes reflect different stage-2 allocations as well as model differences.

\begin{table}[!htbp]
\centering\small
\setlength{\tabcolsep}{5pt}
\caption{Attention-blocking intervention on Countdown ($N{=}16$). Blocking retained positions (answer or random) reduces agreement and increases unique answers across all three models, but neither condition approaches independent sampling.}
\label{tab:blocking_intervention}
\begin{tabular}{llccc}
\toprule
Model & Condition & pass@16 (\%) & Unique/16 & $\hat{\rho}$ \\
\midrule
\multirow{4}{*}{LLaDA-8B}
 & No blocking          & 31.0 & 1.80 & 0.826 \\
 & Block answer         & 32.0 & 1.99 & 0.779 \\
 & Block random         & 34.8 & 2.55 & 0.691 \\
 & Independent sampling & \textbf{83.0} & \textbf{11.56} & \textbf{0.073} \\
\midrule
\multirow{4}{*}{LLaDA-1.5}
 & No blocking          & 25.0 & 1.74 & 0.851 \\
 & Block answer         & 27.5 & 1.99 & 0.801 \\
 & Block random         & 31.5 & 2.65 & 0.710 \\
 & Independent sampling & \textbf{84.0} & \textbf{12.24} & \textbf{0.056} \\
\midrule
\multirow{4}{*}{LLaDA-MoE}
 & No blocking          & 42.0 & 1.53 & 0.869 \\
 & Block answer         & 44.0 & 1.67 & 0.837 \\
 & Block random         & 44.0 & 1.99 & 0.770 \\
 & Independent sampling & \textbf{89.0} & \textbf{8.80} & \textbf{0.174} \\
\bottomrule
\end{tabular}
\end{table}

Table~\ref{tab:blocking_intervention} shows that both blocking conditions reduce agreement and increase unique answers in all three models, consistent with attention to the retained completion contributing to dependence. The effects are modest and neither condition approaches independent sampling, and blocking the answer span is not systematically stronger than blocking equally many random retained positions. Random blocking gives higher unique-answer counts in all three models; its pass@16 exceeds answer blocking by $2.8$, $4.0$, and $0.0$ points, respectively. With only one run for two models, repeated-run uncertainty is unavailable for those models. We treat the small coverage differences as descriptive; the intervention shows sensitivity to retained-context access without identifying the answer span as a privileged source of the coverage gap.

\subsection{Repair Under the Main-Table Selector}
\label{sec:app_repair_selector}

Table~\ref{tab:main_results} scores repair with the same task-specific selector used for BoN, applied to the $r{+}1$ successive states of the repair chain. This removes an asymmetry that would otherwise favour BoN, which inspects $N$ candidates before committing. Table~\ref{tab:repair_selector} reports the three quantities this choice sits between: the unselected final round, which is what a deployed repair loop would actually return; the selected value from Table~\ref{tab:main_results}; and the oracle over the same chain, which upper-bounds any selector. Per-round confidences are not stored in the chains, so the selector's confidence fallback is replaced by the final round, i.e.\ when the selector has no signal the cell reverts to the unselected value. On Countdown and HumanEval the selector is the correctness criterion itself, so selected and oracle coincide; on MATH500 self-consistency leaves between $0.6$ and $3.9$ oracle points unused.

Selection over the chain moves repair by at most $1.3$ points in every LLaDA cell, leaving the gap to BoN-$4$ essentially unchanged. The one substantial shift is Dream on Countdown, where the chain visits correct expressions it does not retain: the final round gives $32.4$ while selection recovers $50.0$. Even there the oracle over $39$ repair states remains $23.7$ points below BoN-$16$. Repair's deficit is therefore a property of which answers the chain produces, not of the rule used to read one off.

\begin{table}[!htbp]
\centering\small
\setlength{\tabcolsep}{4pt}
\caption{Repair accuracy (\%) under three read-out rules. ``Final'' is the unselected last round; ``Selected'' applies the main-table selector over rounds $0..r$ and is what Table~\ref{tab:main_results} reports; ``Oracle'' is the coverage upper bound over the same $39$ states. BoN-$4$ is the cheapest independent-sampling column ($4\times$ versus $16.4\times$ greedy compute). Bold marks the larger of Selected $r{=}38$ and BoN-$4$.}
\label{tab:repair_selector}
\begin{tabular}{llccccccc}
\toprule
 & & & Final & \multicolumn{3}{c}{Selected} & Oracle & BoN-4 \\
\cmidrule(lr){5-7}
Model & Dataset & Greedy & $r{=}38$ & $r{=}8$ & $r{=}18$ & $r{=}38$ & $r{=}38$ & (4$\times$) \\
\midrule
\multirow{3}{*}{LLaDA-8B}  & Countdown & 25.4 & 26.4 & 27.2 & 27.7 & 27.7 & 27.7 & \textbf{57.9} \\
          & MATH500   & 33.4 & 33.3 & 33.3 & 33.3 & 33.5 & 34.8 & \textbf{36.9} \\
          & HumanEval & 26.8 & 33.9 & 33.5 & 33.7 & 34.2 & 34.2 & \textbf{36.0} \\
\midrule
\multirow{3}{*}{LLaDA-1.5} & Countdown & 19.1 & 23.2 & 24.1 & 24.3 & 24.3 & 24.3 & \textbf{55.2} \\
          & MATH500   & 33.2 & 34.8 & 34.9 & 34.9 & 34.9 & 35.5 & \textbf{37.1} \\
          & HumanEval & 27.4 & 31.9 & 32.3 & 32.5 & 32.5 & 32.5 & \textbf{36.8} \\
\midrule
\multirow{3}{*}{LLaDA-MoE} & Countdown & 43.4 & 40.1 & 40.6 & 40.9 & 41.3 & 41.3 & \textbf{69.5} \\
          & MATH500   & 35.4 & 34.7 & 34.8 & 34.7 & 34.8 & 35.5 & \textbf{40.5} \\
          & HumanEval & 42.1 & 45.3 & 46.1 & 46.1 & 46.1 & 46.1 & \textbf{51.2} \\
\midrule
\multirow{3}{*}{Dream-7B}  & Countdown & 19.5 & 32.4 & 44.4 & 47.0 & \textbf{50.0} & 50.0 & 45.8 \\
          & MATH500   & 20.0 & 18.1 & 18.2 & 18.3 & 18.3 & 22.2 & \textbf{18.9} \\
          & HumanEval & 34.8 & 19.5 & 22.0 & 22.4 & 23.0 & 23.0 & \textbf{37.4} \\
\bottomrule
\end{tabular}
\end{table}

\subsection{Selection Rules versus Coverage}
\label{sec:app_selector}

To separate coverage from selection, we apply three offline selection rules to the same LLaDA-8B candidate sets: exact symbolic verification for Countdown, the most frequent math-equivalence class for MATH500, and the most frequent return/exception signature for HumanEval. This is not the paper's main selected-accuracy evaluation; only Countdown shares its main selector.

\begin{table}[!htbp]
\centering\small
\setlength{\tabcolsep}{5pt}
\caption{Coverage versus selection on LLaDA-8B ($N{=}16$). ``After rule'' applies the offline selector above; oracle pass@16 is the coverage upper bound. Selection recovers all coverage on Countdown but leaves oracle points unused on MATH500 and HumanEval.}
\label{tab:selector_compare}
\begin{tabular}{llccc}
\toprule
Dataset & Strategy & First cand.\ (\%) & After rule (\%) & Oracle pass@16 (\%) \\
\midrule
\multirow{2}{*}{Countdown} & Independent & 25.2 & \textbf{82.8} & \textbf{82.8} \\
                           & Repair      & 24.5 & 29.0 & 29.0 \\
\midrule
\multirow{2}{*}{MATH500}   & Independent & 34.0 & 43.2 & \textbf{63.8} \\
                           & Repair      & 35.0 & 35.3 & 37.0 \\
\midrule
\multirow{2}{*}{HumanEval} & Independent & 28.7 & 34.2 & \textbf{53.0} \\
                           & Repair      & 27.2 & 32.2 & 35.6 \\
\bottomrule
\end{tabular}
\end{table}

Table~\ref{tab:selector_compare} confirms that coverage and selection are distinct bottlenecks: the Countdown verifier converts all available coverage into selected accuracy, whereas the MATH500 and HumanEval rules leave roughly $20$ and $19$ oracle points unused. In all cases repair trails independent sampling under both the offline rule and oracle coverage.

\section{Extended Strategy and Model Comparisons}
\label{sec:app_extra}

\subsection{Strategy Space of Controlled Runs}
\label{sec:app_strategy_space}

Figure~\ref{fig:pool_construction} asks what a candidate pool is made of. For each problem we generate eight independently initialised joint-repair chains of eight states ($\alpha{=}0.2$) plus a separately sampled independent pool, and assemble four pools from these materials. Panel~(a) compares them at a common candidate count of eight. Within-chain pools (the successive states of one chain) reach far lower oracle pass@8 on all three tasks, whereas across-chain pools (the round-7 state of eight different chains) show no detectable difference from independent sampling. The union of all 64 chain states does not exceed eight independently sampled candidates. Panel~(b) shows Countdown against pool size: the within-chain curve saturates after a couple of states, and the pooled set needs about twice as many candidates to reach independent-8. The bottleneck is therefore how the pool is constructed, namely candidates sharing a repair context, rather than the candidate count; per-candidate quality is comparable across constructions in the pass@1 sense of Table~\ref{tab:controlled}. Estimator definitions and intervals are given in Appendix~\ref{sec:app_chain_matched}.

\subsection{Cross-Model Replication of Trajectory Dependence}
\label{sec:app_cross_model}

Table~\ref{tab:cross_model} extends the controlled sampling-vs-repair comparison of Table~\ref{tab:controlled} to LLaDA-1.5 and LLaDA-MoE.
All runs use $N{=}16$, $t{=}0.4$, $\alpha{=}0.2$. Across model families, sequential repair consistently shows higher dependence and lower pass@16 than independent sampling.

\begin{table}[!htbp]
\centering\small
\setlength{\tabcolsep}{5pt}
\caption{Cross-model controlled comparison: independent sampling and sequential repair. Gap measures the coverage difference, computed as ind pass@16 $-$ rep pass@16. }
\label{tab:cross_model}
\begin{tabular}{llcccccc}
\toprule
Model & Task & ind $\hat{\rho}$ & rep $\hat{\rho}$ & ind pass@16 & rep pass@16 & Gap (pp) \\
\midrule
LLaDA-8B  & Countdown & 0.076 & 0.930 & 82.8\% & 29.0\% & 53.8 \\
          & MATH500   & 0.348 & 0.941 & 63.8\% & 37.0\% & 26.8 \\
          & HumanEval & 0.296 & 0.800 & 53.0\% & 35.6\% & 17.5 \\
\midrule
LLaDA-1.5 & Countdown & 0.057 & 0.951 & 84.3\% & 26.6\% & 57.7 \\
          & MATH500   & 0.370 & 0.959 & 63.5\% & 35.3\% & 28.2 \\
          & HumanEval & 0.280 & 0.796 & 51.2\% & 38.2\% & 13.0 \\
\midrule
LLaDA-MoE & Countdown & 0.163 & 0.973 & 89.7\% & 40.0\% & 49.7 \\
          & MATH500   & 0.337 & 0.869 & 69.5\% & 34.5\% & 35.0 \\
          & HumanEval & 0.370 & 0.795 & 53.7\% & 43.9\% &  9.8 \\
\midrule
Dream-7B  & Countdown & 0.054 & 0.656 & 76.0\% & 50.0\% & 26.0 \\
          & MATH500   & 0.164 & 0.857 & 55.5\% & 20.0\% & 35.5 \\
          & HumanEval & 0.016 & 0.558 & 56.7\% & 25.0\% & 31.7 \\
\bottomrule
\end{tabular}
\end{table}

\begin{figure}[!htbp]
\centering
\includegraphics[width=\linewidth]{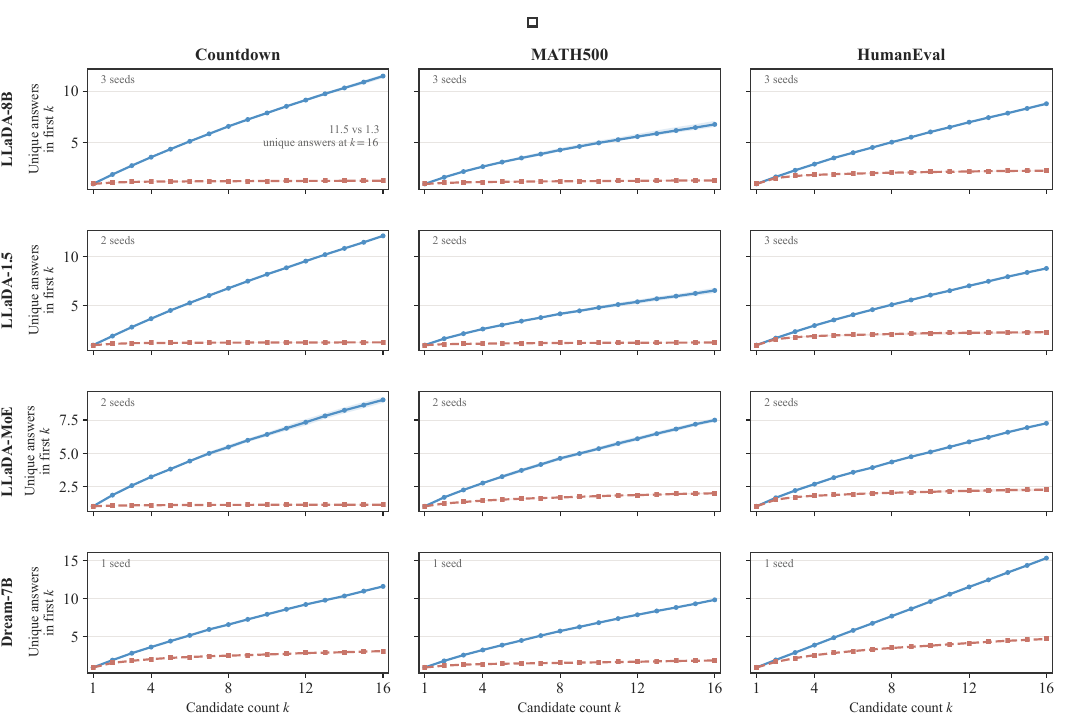}
\caption{Unique answers among the first $k$ candidates for four models (rows) and three tasks (columns), same protocol as Figure~\ref{fig:coverage_alpha_triptych}(a,~b). Bold lines average decoding seeds (counts marked per panel; Dream-7B: one seed) and shading spans the seeds. Independent sampling keeps adding distinct answers in every model--task cell, whereas sequential repair stays at $1$--$5$ unique answers at $k{=}16$ throughout; LLaDA-8B $k{=}16$ values correspond to the Unique/16 column of Table~\ref{tab:controlled}.}
\label{fig:unique_grid}
\end{figure}

\begin{figure}[!htbp]
\centering
\includegraphics[width=\linewidth]{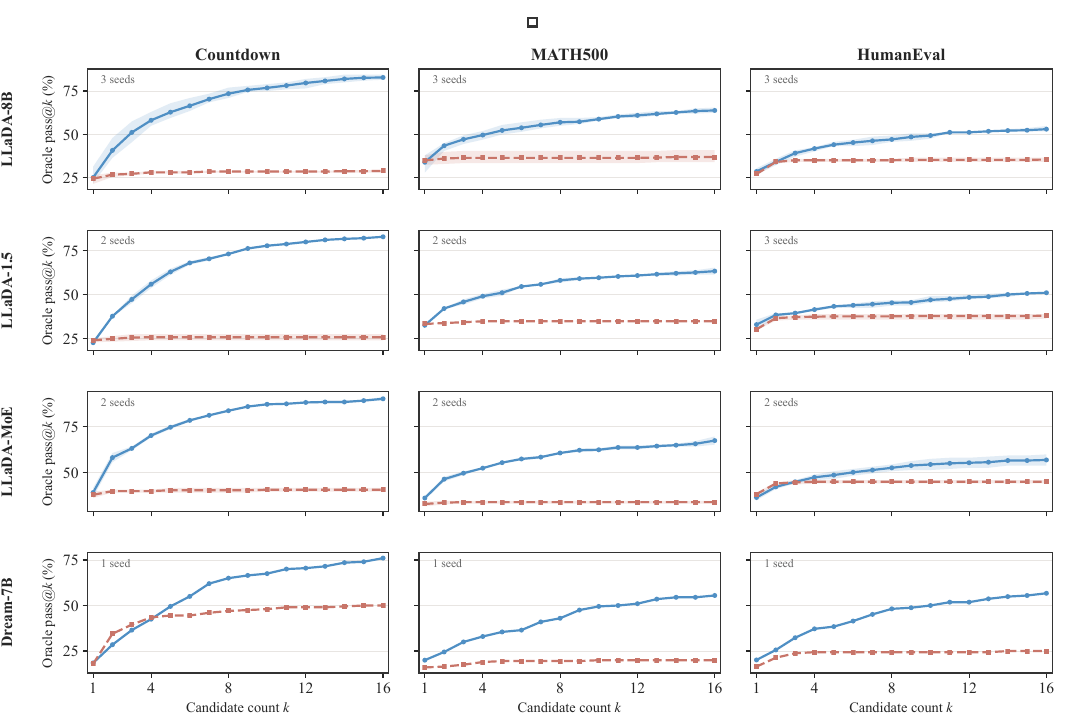}
\caption{Oracle pass@$k$ for the same runs as Figure~\ref{fig:unique_grid}: independent pools convert candidate count into oracle accuracy in every cell, while repair pools saturate within the first few candidates. pass@$16$ endpoints for LLaDA-8B match Table~\ref{tab:controlled}.}
\label{fig:pass_grid}
\end{figure}

Figures~\ref{fig:unique_grid} and~\ref{fig:pass_grid} plot the corresponding curves for all four models: unique answers among the first $k$ candidates and oracle pass@$k$ against candidate count, as decoding-seed means with bands spanning the seeds (seed counts marked per panel; LLaDA-8B uses three seeds, the same runs as Figure~\ref{fig:coverage_alpha_triptych}(a,~b) and Table~\ref{tab:controlled}; LLaDA-1.5 and LLaDA-MoE have two decoding seeds on most tasks and Dream-7B one). The pattern of Table~\ref{tab:cross_model} holds in every model--task cell: independent pools keep adding distinct answers and converting candidate count into oracle accuracy, whereas sequential repair stays within $1$--$5$ unique answers at $k{=}16$ and saturates within the first few candidates.

\subsection{Compute-Matched Comparison}
\label{sec:app_controlled_compute_matched}

Table~\ref{tab:controlled_compute_matched} is the matched-budget counterpart to the candidate-count-matched controlled comparison in Table~\ref{tab:controlled}. Rather than fixing $N{=}16$ and probing dependence structure, it approximately matches total forward-pass budget across independent sampling, ODD, and repair, and should be read as an efficiency check. Independent sampling uses $N{=}8$ candidates; ODD uses $N{=}8$ jointly generated sequences; repair uses $N{=}18$ candidates. $t{=}0.4$. ODD is defined for the LLaDA denoising loop, so this comparison covers the three LLaDA-family models.

\begin{table}[!htbp]
\centering\small
\setlength{\tabcolsep}{4pt}
\caption{Compute-matched controlled comparison. Independent sampling and ODD use $N{=}8$ candidates (${\approx}512$ passes on Countdown, ${\approx}1024$ on MATH500/HumanEval); repair uses $N{=}18$ (${\approx}506$ to $1012$ measured passes). \textbf{Bold}: best accuracy and best unique-answer count per model and task group across the three evaluated generation strategies.}
\label{tab:controlled_compute_matched}
\begin{tabular}{lllcccc}
\toprule
Model & Dataset & Strategy & Passes & Accuracy & $\hat{\rho}$ & Unique \\
\midrule
LLaDA-8B  & Countdown & Indep.\ sampling & 512  & \textbf{71.0\%} & 0.071 & \textbf{5.66} \\
          &           & ODD             & 512  & 37.5\%          & 0.427 & 3.67 \\
          &           & Repair          & 506  & 29.5\%          & 0.929 & 1.34 \\
\cmidrule(lr){2-7}
          & MATH500   & Indep.\ sampling & 1024 & \textbf{56.5\%} & 0.357 & 3.26 \\
          &           & ODD             & 1024 & 44.0\%          & 0.307 & \textbf{4.31} \\
          &           & Repair          & 1012 & 41.0\%          & 0.943 & 1.36 \\
\cmidrule(lr){2-7}
          & HumanEval & Indep.\ sampling & 1024 & \textbf{49.4\%} & 0.290 & 4.34 \\
          &           & ODD             & 1024 & 40.9\%          & 0.360 & \textbf{4.81} \\
          &           & Repair          & 1012 & 34.1\%          & 0.806 & 2.36 \\
\midrule
LLaDA-1.5 & Countdown & Indep.\ sampling & 512  & 73.4\%          & 0.058 & \textbf{5.93} \\
          &           & ODD             & 512  & \textbf{75.8\%} & 0.149 & 5.65 \\
          &           & Repair          & 506  & 27.7\%          & 0.949 & 1.26 \\
\cmidrule(lr){2-7}
          & MATH500   & Indep.\ sampling & 1024 & \textbf{59.5\%} & 0.377 & 3.05 \\
          &           & ODD             & 1024 & 45.5\%          & 0.387 & \textbf{3.79} \\
          &           & Repair          & 1012 & 35.0\%          & 0.962 & 1.29 \\
\cmidrule(lr){2-7}
          & HumanEval & Indep.\ sampling & 1024 & \textbf{47.0\%} & 0.283 & 4.31 \\
          &           & ODD             & 1024 & 46.3\%          & 0.302 & \textbf{5.25} \\
          &           & Repair          & 1012 & 39.0\%          & 0.785 & 2.43 \\
\midrule
LLaDA-MoE & Countdown & Indep.\ sampling & 512  & \textbf{83.0\%} & 0.173 & 4.25 \\
          &           & ODD             & 512  & 71.5\%          & 0.129 & \textbf{5.78} \\
          &           & Repair          & 506  & 41.5\%          & 0.974 & 1.11 \\
\cmidrule(lr){2-7}
          & MATH500   & Indep.\ sampling & 1024 & \textbf{60.5\%} & 0.328 & \textbf{4.48} \\
          &           & ODD             & 1024 & 52.5\%          & 0.288 & 4.43 \\
          &           & Repair          & 1012 & 34.5\%          & 0.869 & 2.09 \\
\cmidrule(lr){2-7}
          & HumanEval & Indep.\ sampling & 1024 & 50.6\%          & 0.370 & 3.48 \\
          &           & ODD             & 1024 & \textbf{62.2\%} & 0.315 & \textbf{4.84} \\
          &           & Repair          & 1012 & 43.9\%          & 0.795 & 2.42 \\
\bottomrule
\end{tabular}
\end{table}

\subsection{ODD Diversity-Repulsion Sweep}
\label{sec:app_odd_sweep}

Table~\ref{tab:odd_sweep} further characterises ODD's behavior with a sweep over repulsion strength $\alpha_{\mathrm{ODD}}$. 
 Increasing ODD repulsion lowers agreement and increases unique-answer coverage in this sweep. Per-candidate accuracy remains around $6\%$, below independent sampling; even at $\alpha_{\mathrm{ODD}}{=}5$, both quality and unique-answer coverage remain lower.

\begin{table}[!htbp]
\centering\small\setlength{\tabcolsep}{5pt}
\caption{ODD $\alpha$-sweep on Countdown (LLaDA-8B, $N{=}16$, $t{=}0.4$). Rand.\ draw: mean per-candidate accuracy. pass@$16$: oracle coverage over the $16$ candidates, which on Countdown coincides with the symbolic-verifier selection used in Table~\ref{tab:main_results}; it is the same quantity reported in the pass@$16$ column of Table~\ref{tab:controlled}, and the Restart row is that table's independent-sampling reference.}
\label{tab:odd_sweep}
\begin{tabular}{ccccc}
\toprule
$\alpha_{\mathrm{ODD}}$ & Rand.\ draw & pass@$16$ & $\hat{\rho}$ & Unique \\
\midrule
1 & \phantom{0}6.0\% & 36.3\% & 0.717 & 3.0 \\
2 & \phantom{0}6.0\% & 43.0\% & 0.697 & 3.4 \\
3 & \phantom{0}5.9\% & 44.1\% & 0.684 & 3.6 \\
5 & \phantom{0}6.5\% & 47.0\% & 0.480 & 5.3 \\
\cmidrule(lr){1-5}
Restart & 25.2\% & \textbf{82.8\%} & 0.08 & 11.5 \\
\bottomrule
\end{tabular}
\end{table}

\subsection{Additional Benchmark Snapshot}
\label{sec:app_additional_benchmarks}

Table~\ref{tab:additional_benchmarks} reports results on additional benchmarks.

\begin{table}[!htbp]
\centering\small
\setlength{\tabcolsep}{5pt}
\caption{Additional benchmark results for LLaDA-8B. Repair uses $t{=}0.4$, $\alpha{=}0.2$; BoN-$N$ uses the task-specific selection protocol described in Appendix~\ref{sec:app_expsetup}. Unlike Table~\ref{tab:main_results}, the repair columns here report the unselected final round, because per-round chains were not retained for these benchmarks; Table~\ref{tab:repair_selector} shows that chain-level selection moves repair by at most $1.3$ points on the three main benchmarks evaluated with the same LLaDA-8B checkpoint.}
\label{tab:additional_benchmarks}
\begin{tabular}{lccccccc}
\toprule
Dataset
  & Greedy
  & \multicolumn{3}{c}{Repair}
  & \multicolumn{3}{c}{BoN} \\
\cmidrule(lr){3-5}\cmidrule(lr){6-8}
 & (1$\times$)
  & $r{=}8$ & $r{=}18$ & $r{=}38$
  & $N{=}4$ & $N{=}8$ & $N{=}16$ \\
\midrule
MBPP  & 32.3 & 37.4 & 38.1 & 37.0 & 40.5 & 42.0 & 45.5 \\
GSM8K & 74.1 & 75.3 & 76.7 & 75.7 & 82.0 & 82.6 & 83.4 \\
ARC-Challenge & 72.8 & 50.9 & 50.2 & 51.2 & 82.7 & 84.0 & 85.1 \\
OpenBookQA & 68.4 & 41.2 & 41.2 & 44.2 & 84.8 & 87.2 & 87.6 \\
CommonsenseQA & 64.9 & 43.7 & 45.8 & 45.0 & 75.1 & 78.8 & 79.5 \\
\bottomrule
\end{tabular}
\end{table}

The three multiple-choice benchmarks show a much larger repair deficit than MBPP or GSM8K, and this deficit is an answer-formatting effect rather than a coverage effect. On these tasks the scorer requires an explicit option label, and repair frequently destroys it: the responses degenerate into end-of-text padding or into a declarative sentence that never names a choice. Table~\ref{tab:mc_extraction} separates the two components. The fraction of responses from which no option can be extracted roughly triples under repair, while accuracy computed over the responses that \emph{are} parseable is essentially unchanged from greedy. Independent sampling is affected in the opposite direction, because selecting among $16$ candidates almost always finds one that is well formed ($1$--$3\%$ unparseable at $N{=}16$). These three rows therefore measure format stability, not answer coverage, and we exclude them from the diagnostic analysis in the main text.

\begin{table}[!htbp]
\centering\small
\setlength{\tabcolsep}{5pt}
\caption{Decomposition of the multiple-choice repair deficit (LLaDA-8B). ``Unparseable'' is the fraction of responses containing no extractable option label; ``Acc.\ if parsed'' is accuracy restricted to the remainder. The accuracy drop in Table~\ref{tab:additional_benchmarks} is accounted for almost entirely by the first column pair.}
\label{tab:mc_extraction}
\begin{tabular}{lcccccc}
\toprule
 & \multicolumn{3}{c}{Unparseable (\%)} & \multicolumn{3}{c}{Acc.\ if parsed (\%)} \\
\cmidrule(lr){2-4}\cmidrule(lr){5-7}
Dataset & Greedy & $r{=}8$ & $r{=}38$ & Greedy & $r{=}8$ & $r{=}38$ \\
\midrule
ARC-Challenge & 12.9 & 36.5 & 38.1 & 83.5 & 80.1 & 82.8 \\
OpenBookQA    & 16.0 & 49.0 & 46.2 & 81.4 & 80.8 & 82.2 \\
CommonsenseQA & 13.8 & 37.8 & 38.2 & 75.3 & 70.4 & 72.7 \\
\bottomrule
\end{tabular}
\end{table}

\section{Open-Ended Evaluation}
\label{sec:app_openended}

The diagnostics in the main text rely on a well-defined extracted answer. To probe whether the same conclusions hold on open-ended generation, we evaluate two additional settings: all $541$ prompts of \textbf{IFEval}~\citep{zhou2023ifeval} with the official deterministic instruction-following verifiers, and the $250$ creative-writing prompts of \textbf{Arena-Hard v2.0}~\citep{li2024arenahard} judged pairwise by an external LLM judge. In both, ``Initial'' is the original response, ``Repair'' applies two confidence-based $20\%$ remasking rounds to it, and ``Independent'' is a separately generated response. For LLaDA models, only positions before the first EOS token can be remasked; Dream applies repair across all positions, so cross-model magnitudes are descriptive. Mean generation compute is lower for repair than for a fresh independent response. IFEval measures instruction compliance, while Arena measures pairwise preference; both complement the answer-coverage diagnostics under their own evaluation criteria.

For Arena, GPT-5.5 judges each pair in both answer orders with method identities hidden, assessing instruction following, relevance, clarity, concision, and creativity. We use high reasoning effort and a maximum completion length of 2,048 tokens. Disagreement between the two orderings is counted as a tie. We retain only prompts with two valid verdicts, leaving 246--248 of the 250 prompts per model, and compute percentile confidence intervals by resampling prompts 100,000 times (seed 20260724). Counting every prompt without two valid verdicts as an independent-sampling win gives preference scores of $57.6\%$, $57.0\%$, $49.6\%$, and $46.0\%$ over all 250 prompts for LLaDA-8B, LLaDA-1.5, LLaDA-MoE, and Dream, respectively. These point estimates give the lower bound obtained by assigning all missing comparisons to independent sampling.

\begin{table}[!htbp]
\centering\small
\setlength{\tabcolsep}{6pt}
\caption{IFEval strict-metric accuracy (\%) under official deterministic evaluation. Changes from the initial response are small and mixed, and neither repair nor independent sampling uniformly dominates across all evaluated models and instruction-following metrics.}
\label{tab:ifeval}
\begin{tabular}{llccc}
\toprule
Model & Metric & Initial & Repair & Independent \\
\midrule
\multirow{2}{*}{LLaDA-8B} & Strict prompt & 53.05 & \textbf{53.23} & 50.28 \\
                          & Strict instr. & 62.95 & \textbf{64.15} & 61.51 \\
\midrule
\multirow{2}{*}{LLaDA-1.5} & Strict prompt & 58.41 & \textbf{59.70} & 56.93 \\
                           & Strict instr. & 67.63 & \textbf{68.94} & 67.27 \\
\midrule
\multirow{2}{*}{LLaDA-MoE} & Strict prompt & 57.12 & 57.30 & \textbf{59.15} \\
                           & Strict instr. & 67.99 & 68.59 & \textbf{69.54} \\
\midrule
\multirow{2}{*}{Dream-7B} & Strict prompt & \textbf{46.77} & 44.92 & 44.92 \\
                          & Strict instr. & 56.95 & 56.47 & \textbf{57.31} \\
\bottomrule
\end{tabular}
\end{table}

\begin{table}[!htbp]
\centering\small
\setlength{\tabcolsep}{6pt}
\caption{Arena-Hard v2.0 creative-writing prompts ($250$), judged blindly in both orders. Reported score is $(\text{wins}+0.5\,\text{ties})/n$ for Repair versus Independent, with $95\%$ bootstrap CIs; only LLaDA-8B and LLaDA-1.5 exclude $50\%$, while LLaDA-MoE and Dream show no detectable preference.}
\label{tab:arena}
\begin{tabular}{lccccc}
\toprule
Model & Both orders & Repair wins & Ties & Ind.\ wins & Score (95\% CI) \\
\midrule
LLaDA-8B  & 246 & 121 & 46 & 79  & \textbf{58.5} [53.0, 64.0] \\
LLaDA-1.5 & 247 & 117 & 51 & 79  & \textbf{57.7} [52.2, 63.2] \\
LLaDA-MoE & 248 & 81  & 86 & 81  & 50.0 [45.0, 55.0] \\
Dream-7B  & 247 & 86  & 58 & 103 & 46.6 [41.1, 52.0] \\
\bottomrule
\end{tabular}
\end{table}

\newpage
Tables~\ref{tab:ifeval} and~\ref{tab:arena} show task-dependent effects of local refinement. LLaDA-8B and LLaDA-1.5 repair responses are preferred to fresh samples on Arena creative writing, while IFEval changes from the initial completion are small and mixed. The unequal generation costs leave the compute-matched ranking unresolved. These evaluations measure instruction compliance and response preference, complementing the verifiable-task analysis and providing evidence on local refinement beyond the three tasks evaluated through final-answer correctness.

\clearpage
\section{Case Studies}
\label{sec:app_case_studies}

\begin{figure}[!htbp]
\centering
\includegraphics[width=\linewidth]{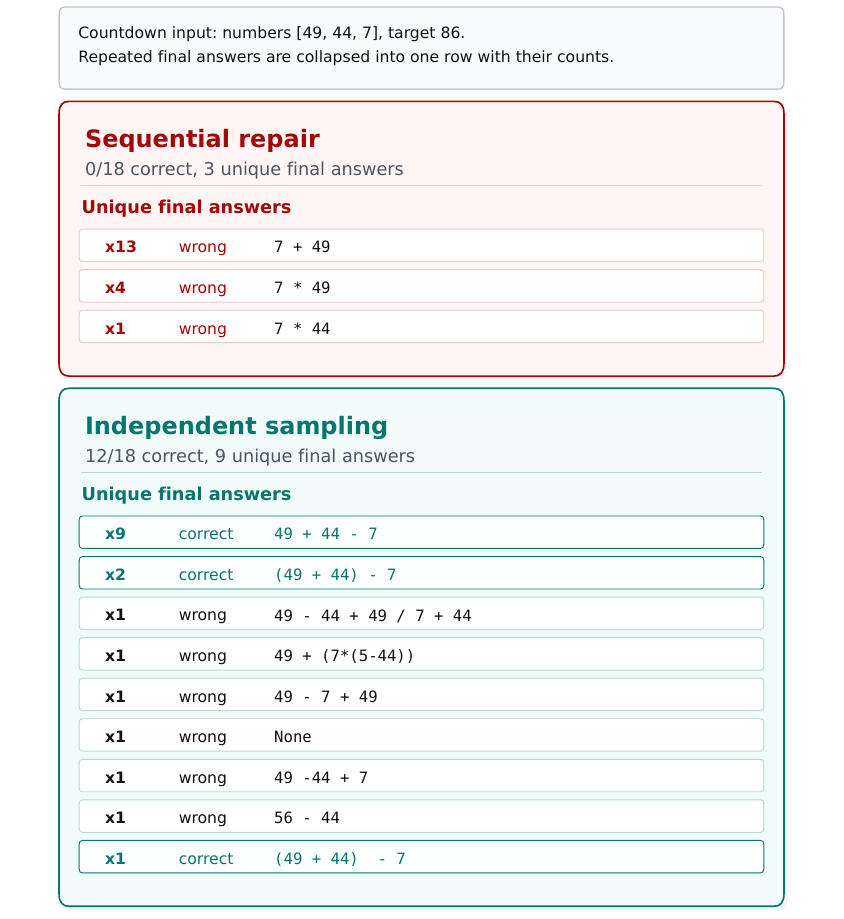}
\caption{Answer distributions for a representative Countdown problem (numbers $[49,44,7]$, target $86$) over 18 candidates. Sequential repair yields no correct answer and only 3 distinct expressions, 13 of the 18 candidates repeating the same one; independent sampling produces 9 distinct answers and is correct in 12 of the 18 generated candidate responses.}
\label{fig:case_study_countdown}
\end{figure}

\begin{figure}[!htbp]
\centering
\includegraphics[width=\linewidth]{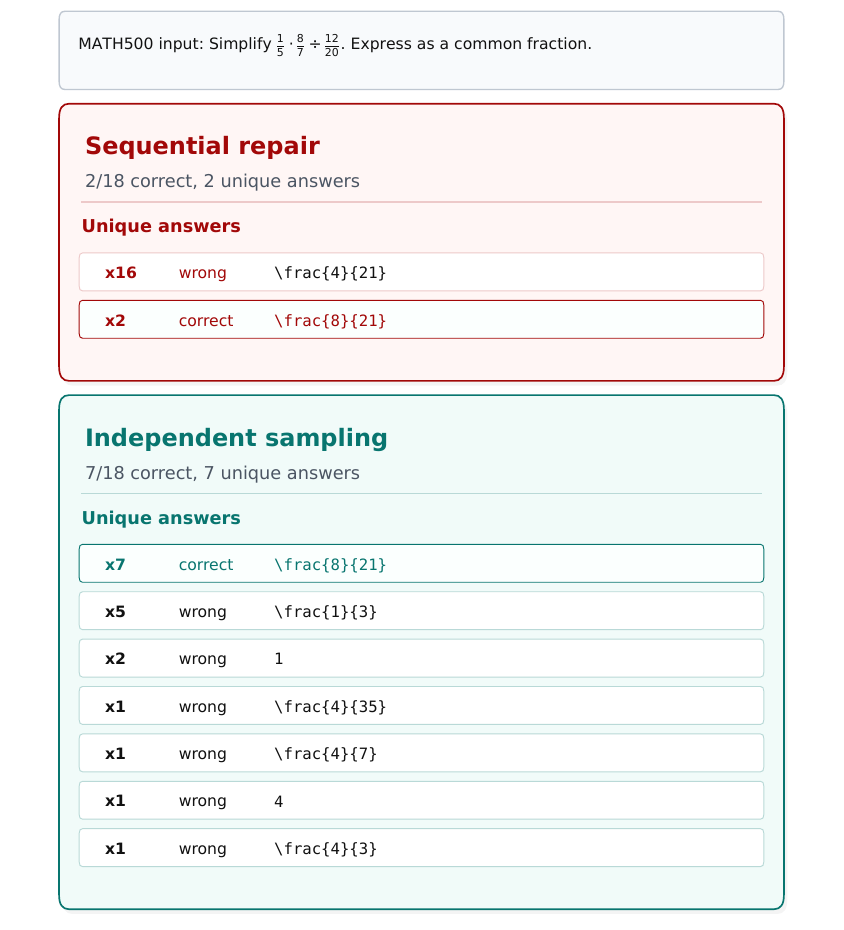}
\caption{Answer distributions for a representative MATH500 fraction-simplification problem over 18 candidates. Sequential repair produces the wrong answer $\frac{4}{21}$ in 16 of 18 candidates and reaches the correct answer $\frac{8}{21}$ only twice; independent sampling reaches the correct answer 7 times while also exploring several other answers.}
\label{fig:case_study_math500}
\end{figure}

\begin{figure}[!htbp]
\centering
\includegraphics[width=\linewidth]{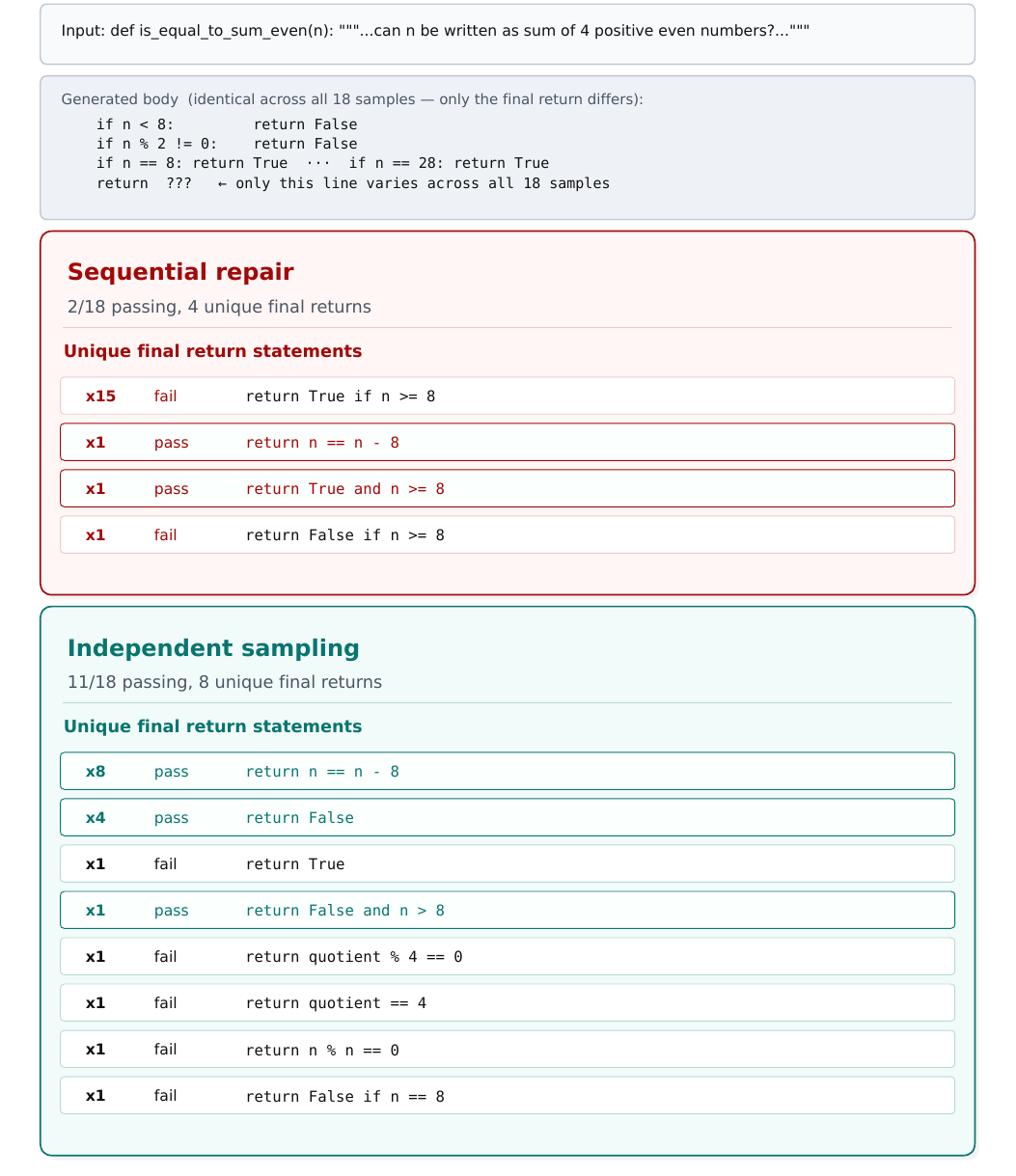}
\caption{Final-return distributions for a representative HumanEval problem over 18 candidates. The displayed prefix is model-generated and identical across all samples; only the final return statement differs. Sequential repair concentrates on the failing \texttt{return True if n >= 8} variant, whereas independent sampling produces more passing final-return variants.}
\label{fig:case_study_humaneval}
\end{figure}

The following examples are drawn from the controlled $N{=}18$, $t{=}0.4$ runs. They are intended to illustrate the answer-state patterns measured by unique-answer count, one per task: Figure~\ref{fig:case_study_countdown} for Countdown, Figure~\ref{fig:case_study_math500} for MATH500, and Figure~\ref{fig:case_study_humaneval} for HumanEval.

\begin{figure}[!htbp]
\centering
\includegraphics[width=\linewidth]{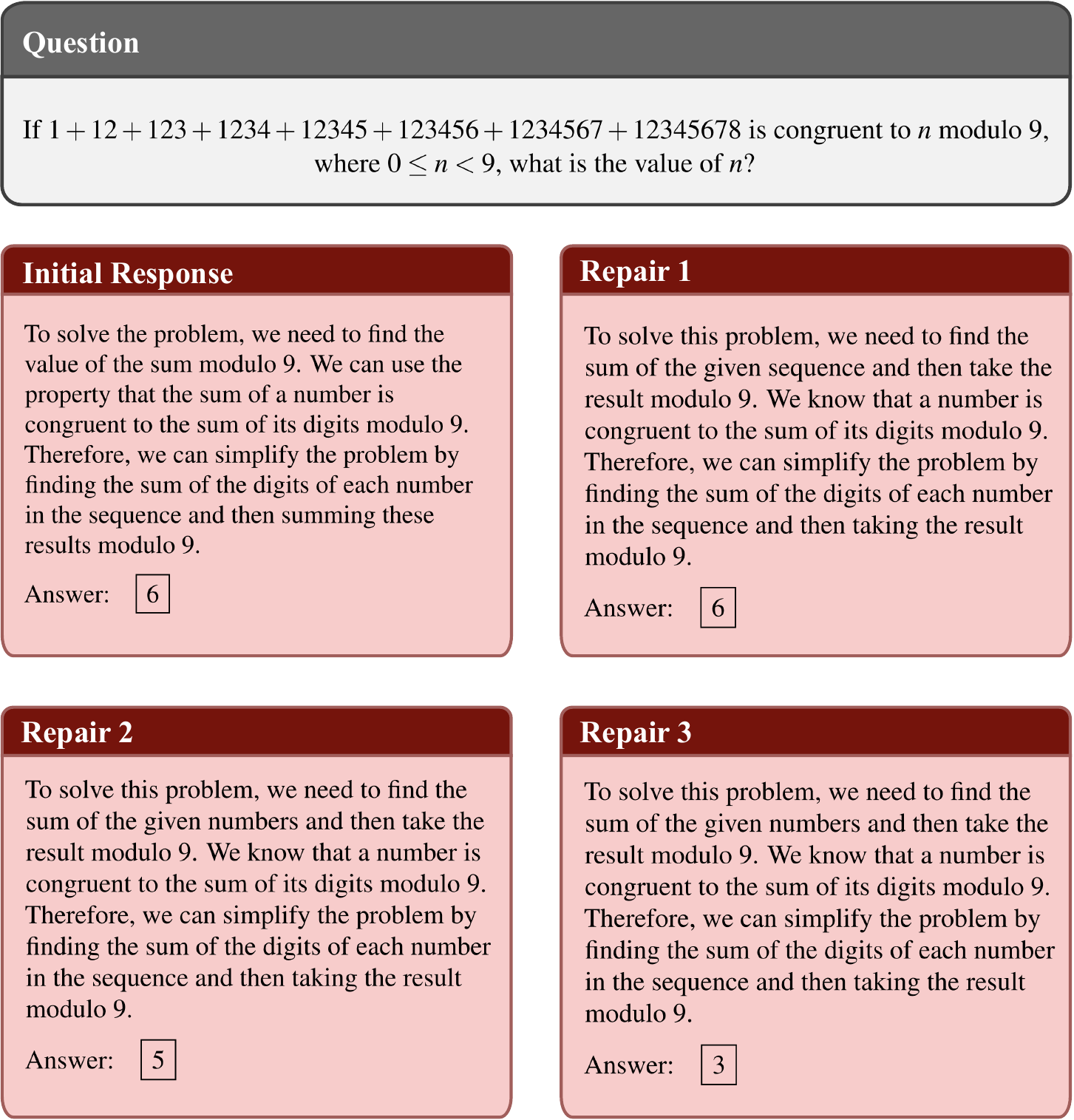}
\caption{A representative four-stage repair trajectory: one initialization stage followed by three repair rounds. The MATH500 prompt asks for the value of $n$ modulo 9, with correct answer $n{=}3$. Each stage shows the tokens that are remasked before regeneration and the resulting decoded answer. The example is selected to show a nontrivial repair path, where the answer changes across rounds rather than remaining frozen at the answer chosen by the initial generation.}
\label{fig:repair_process_case}
\end{figure}

To make the repair mechanism itself more concrete, Figure~\ref{fig:repair_process_case} shows one complete repair trajectory. The figure includes the initialization stage followed by three repair rounds, and highlights which token positions are remasked before regeneration together with the resulting answer token sequence. The example illustrates that the trajectory is not a fixed-point repeat: later rounds can change the answer state even when most surrounding tokens remain stable.

\clearpage
\section{Additional Controls}
\label{sec:app_controls}

Unless stated otherwise, intervals are 95\% paired problem-bootstrap intervals, conditional on the observed decoding seeds and without multiplicity correction. An interval that includes zero is not evidence of equivalence.

\subsection{Blockwise Partial Repair with a Matched Kernel (LLaDA-8B)}
\label{sec:app_kernel_matched}

Repair reuses the independent sampler's 32-token block schedule; retained tokens stay visible and fixed. Each repair round runs the same number of denoising steps as one independent generation, so total forwards are nearly equal ($1{,}039$ versus $1{,}024$ on Countdown, $2{,}063$ versus $2{,}048$ on MATH500/HumanEval; the extra forwards are one confidence-scoring pass per round). We use $N{=}16$, $t{=}0.4$, three decoding seeds, and the same $200$ Countdown/MATH500 problems and all $164$ HumanEval problems. $\alpha$ is the remasked fraction.

\begin{table}[!htbp]
\centering\small
\caption{Blockwise partial repair versus independent sampling at matched kernel and denoising budget (three-seed means). $\Delta$ is repair minus independent pass@16 in percentage points; intervals resample problems jointly across the three seeds.}
\label{tab:kernel_main}
\resizebox{\linewidth}{!}{%
\begin{tabular}{lrrrr}
\toprule
Task & Indep.\ pass@16 & $\Delta$, $\alpha{=}0.2$ & $\Delta$, $\alpha{=}0.5$ & $\Delta$, $\alpha{=}1.0$ \\
\midrule
Countdown & 82.67 & $-53.50$ [$-58.00,-48.83$] & $-51.67$ [$-56.17,-47.17$] & $-0.33$ [$-2.83,+2.17$] \\
MATH500   & 64.00 & $-26.00$ [$-30.67,-21.33$] & $-25.67$ [$-30.50,-21.00$] & $+0.17$ [$-2.67,+3.00$] \\
HumanEval & 53.05 & $-17.28$ [$-22.56,-12.20$] & $-14.43$ [$-19.72,-9.15$] & $-0.61$ [$-3.05,+1.83$] \\
\bottomrule
\end{tabular}}
\end{table}

A second Countdown control compares joint and blockwise repair at the same regeneration budget (identical initial answers, $25$ positions remasked per round). Mean pass@16 is $29.3\%$ versus $29.8\%$, a difference of $+0.5$~pp [$0.0,+1.3$], so the generation schedule has little effect when most of the chain is retained. Chosen positions can diverge once the chains differ.

\subsection{Within-Chain versus Across-Chain Pools (LLaDA-8B)}
\label{sec:app_chain_matched}

For each problem ($200$ Countdown, $200$ MATH500, $164$ HumanEval) we run eight independently initialized joint-repair chains of eight states ($\alpha{=}0.2$), plus a separately sampled pool of eight independent candidates. Within-chain pools use the states of one chain; across-chain pools take the round-7 state of each chain. Candidate counts are matched, generation budgets are not. Intervals condition on a single decoding run.

\begin{table}[!htbp]
\centering\small
\caption{Eight-state pools. Pass@8 in \%; $\hat\rho$ is pairwise answer agreement.}
\label{tab:chain_matched}
\begin{tabular}{llrrr}
\toprule
Task & Pool & Pass@8 & Unique/8 & $\hat\rho$ \\
\midrule
Countdown & within-chain & 25.4 & 1.31 & 0.891 \\
          & across-chain, round 7 & 75.0 & 6.51 & 0.072 \\
          & independent & 71.5 & 6.53 & 0.079 \\
MATH500   & within-chain & 35.4 & 1.25 & 0.933 \\
          & across-chain, round 7 & 60.0 & 4.09 & 0.378 \\
          & independent & 60.5 & 4.10 & 0.373 \\
HumanEval & within-chain & 33.4 & 2.08 & 0.735 \\
          & across-chain, round 7 & 51.8 & 4.87 & 0.328 \\
          & independent & 48.8 & 5.10 & 0.295 \\
\bottomrule
\end{tabular}
\end{table}

Within-chain pools lose $18$--$50$~pp of pass@8 relative to across-chain pools (intervals exclude zero), while across-chain pools show no detectable coverage difference from independent sampling (intervals include zero; on HumanEval their agreement is slightly higher, $0.328$ versus $0.295$). A chain also stays below an independent pool of roughly equal generation cost, and using all of its states rather than the first adds little. These comparisons do not decompose retained context, schedule, or mask selection.

\subsection{Compute and Latency}
\label{sec:app_compute_latency}

Every forward pass in both procedures processes the full prompt and response without KV caching, so forward counts are proportional to dense FLOPs; an analytic dense-matmul count agrees with a profiled forward to within $0.02\%$. Repair-16 uses $44\%$ of the forwards of independent-16. Compared with $7$ independent samples at slightly lower cost, however, independent sampling still has higher pass@k in all nine task$\times$seed conditions, with every interval excluding zero.

\begin{table}[!htbp]
\centering\small
\caption{Median single-request latency in seconds over 30 requests per task after warm-up. We used one dedicated GPU with BF16 precision and no KV caching. Independent-16 batches its candidates, while repair generates states sequentially. ``FLOPs-matched'' repair uses the independent sampler's block kernel and per-round step count ($1{,}039/2{,}063$ forwards).}
\label{tab:latency}
\begin{tabular}{lrrr}
\toprule
Task & Independent-16 (batched) & Repair, Table~\ref{tab:controlled} setting & FLOPs-matched repair \\
\midrule
Countdown & 10.20 & 7.49 & 17.02 \\
MATH500   & 27.75 & 16.53 & 37.12 \\
HumanEval & 27.82 & 16.50 & 37.16 \\
\bottomrule
\end{tabular}
\end{table}

Repair at the lower budget is faster, but at matched FLOPs it is $1.3$--$1.7\times$ slower than batched independent sampling because its rounds cannot be parallelized; multi-request throughput shows the same ordering. The $r{=}38$ setting of Table~\ref{tab:main_results} was not timed separately, and caching could lower the per-forward cost of either method.

\subsection{Other Selectors and Released Decoders}
\label{sec:app_native}

\paragraph{Selectors on the same initial answers.} Four post-completion selectors regenerate with the same joint operator ($\alpha{=}0.2$, $16$ states) from identical initial answers. pass@1 is the mean single-state accuracy; Unique/16 counts distinct answers. CORE-inspired and WINO-inspired are adaptations of the selection ideas, not reproductions of the full algorithms, and selection compute differs across arms.

\begin{table}[!htbp]
\centering\small\setlength{\tabcolsep}{4pt}
\caption{Selectors versus the independent reference on the same problems and seed.}
\label{tab:selectors}
\begin{tabular}{llrrrr}
\toprule
Task & Selector & pass@1 & pass@16 & $\hat\rho$ & Unique/16 \\
\midrule
Countdown & Independent & 22.75 & 81.50 & 0.071 & 11.60 \\
 & Low-confidence & 26.53 & 29.50 & 0.903 & 1.33 \\
 & Random & 23.16 & 28.00 & 0.843 & 1.41 \\
 & CORE-inspired & 25.25 & 27.50 & 0.928 & 1.26 \\
 & WINO-inspired & 28.81 & 32.00 & 0.808 & 1.76 \\
\midrule
MATH500 & Independent & 33.47 & 63.50 & 0.356 & 6.53 \\
 & Low-confidence & 39.16 & 41.00 & 0.943 & 1.36 \\
 & Random & 37.25 & 38.50 & 0.941 & 1.31 \\
 & CORE-inspired & 39.47 & 40.00 & 0.964 & 1.26 \\
 & WINO-inspired & 38.84 & 43.50 & 0.909 & 1.58 \\
\midrule
HumanEval & Independent & 28.85 & 51.83 & 0.291 & 8.88 \\
 & Low-confidence & 33.12 & 34.15 & 0.801 & 2.32 \\
 & Random & 32.32 & 34.15 & 0.664 & 2.66 \\
 & CORE-inspired & 31.55 & 34.15 & 0.787 & 2.40 \\
 & WINO-inspired & 35.94 & 37.20 & 0.722 & 2.74 \\
\bottomrule
\end{tabular}
\end{table}

All selector chains keep agreement high ($\hat\rho\ge0.66$) with few unique answers, whereas independent sampling does not; their pass@1 is higher than independent sampling's, so the pass@16 gap reflects answer concentration rather than weaker individual candidates. WINO-inspired gains over low-confidence are small and mostly within noise (single seed).

\paragraph{Released decoders as independent pools.} We also ran released native decoders (CORE, WINO, Saber, RCR, COVER), their author-default controls, and the project's independent sampler on the same problems (LLaDA-8B-Instruct, B32, $t{=}0.4$, $N{=}16$). Schedules and cache or shadow mechanisms remain method-specific, so costs differ. These pools consist of independent complete trajectories, not successive repair states.

\begin{table}[!htbp]
\centering\small
\setlength{\tabcolsep}{7pt}
\renewcommand{\arraystretch}{1.05}
\caption{Native decoder pools. The last column reports the mean number of forward passes per candidate.}
\label{tab:native}
\begin{tabular}{llrrrrr}
\toprule
Task & Method / control & pass@1 & pass@16 & $\hat\rho$ & Unique/16 & Forwards \\
\midrule
Countdown & Project independent & 22.75 & 81.50 & 0.071 & 11.60 & 64.00 \\
 & CORE & 23.09 & 81.50 & 0.074 & 11.70 & 67.97 \\
 & CORE, unmask & 23.22 & 82.50 & 0.072 & 11.65 & 64.00 \\
 & WINO & 21.19 & 80.00 & 0.114 & 10.02 & 66.16 \\
 & WINO, default & 22.59 & 84.50 & 0.070 & 11.72 & 64.00 \\
 & Saber & 22.41 & 81.00 & 0.102 & 10.28 & 84.19 \\
 & Saber, default & 22.91 & 83.50 & 0.072 & 11.66 & 64.00 \\
 & RCR & 25.56 & 85.50 & 0.081 & 11.03 & 64.00 \\
 & RCR, unmask & 24.94 & 84.50 & 0.090 & 10.94 & 64.00 \\
 & COVER & 21.50 & 78.50 & 0.079 & 11.13 & 61.71 \\
\midrule
MATH500 & Project independent & 33.47 & 63.50 & 0.356 & 6.53 & 128.00 \\
 & CORE & 33.62 & 68.50 & 0.361 & 6.71 & 135.96 \\
 & CORE, unmask & 33.84 & 64.00 & 0.369 & 6.50 & 128.00 \\
 & WINO & 34.47 & 60.50 & 0.451 & 5.33 & 76.50 \\
 & WINO, default & 35.06 & 67.50 & 0.385 & 6.35 & 128.00 \\
 & Saber & 35.16 & 62.00 & 0.439 & 5.30 & 138.63 \\
 & Saber, default & 34.09 & 64.50 & 0.373 & 6.45 & 128.00 \\
 & RCR & 35.84 & 62.00 & 0.446 & 5.51 & 128.00 \\
 & RCR, unmask & 34.09 & 62.00 & 0.401 & 5.97 & 128.00 \\
 & COVER & 33.12 & 65.00 & 0.373 & 6.43 & 70.99 \\
\midrule
HumanEval & Project independent & 28.85 & 51.83 & 0.291 & 8.88 & 128.00 \\
 & CORE & 17.45 & 39.02 & 0.290 & 8.72 & 135.98 \\
 & CORE, unmask & 28.47 & 53.66 & 0.291 & 8.79 & 128.00 \\
 & WINO & 35.67 & 45.12 & 0.478 & 5.18 & 40.50 \\
 & WINO, default & 28.47 & 53.05 & 0.295 & 8.79 & 128.00 \\
 & Saber & 39.21 & 53.05 & 0.383 & 6.65 & 83.30 \\
 & Saber, default & 27.78 & 53.05 & 0.287 & 8.82 & 128.00 \\
 & RCR & 35.44 & 56.71 & 0.303 & 8.27 & 128.00 \\
 & RCR, unmask & 31.78 & 50.00 & 0.376 & 7.21 & 128.00 \\
 & COVER & 30.60 & 54.27 & 0.292 & 8.51 & 34.01 \\
\bottomrule
\end{tabular}
\end{table}

These are single-seed descriptive comparisons, and NFE is not FLOPs when input shapes or caching differ. The native pools stay close to the independent reference in agreement, whereas every selector chain concentrates. Together with the kernel and chain controls, this places the coverage loss, in the settings tested, in sequentially re-editing one retained chain rather than in remasking within a single trajectory.

\subsection{Search with Local Edits (Prism)}
\label{sec:app_prism}

We evaluate the official Prism implementation (unmodified) under the matched B32, $t{=}0.4$, $N{=}16$ setting. Prism expands $N{=}16\to K{=}4$ with self-verification, so its final pool has about $4$ candidates; the independent reference is the unbiased pass@4 from the same 16-sample pool. S$^3$ and RFG have no released code and are not reproduced.

\begin{table}[!htbp]
\centering\small\setlength{\tabcolsep}{4pt}
\caption{Prism versus independent@4. sel.\ acc: accuracy of the selected candidate; cov.: pool coverage (\%); sw-fwd: sample-weighted forwards.}
\label{tab:prism}
\begin{tabular}{llrrrrr}
\toprule
Task & Method & sel.\ acc & cov. & $\hat\rho$ & Unique/$k$ & sw-fwd \\
\midrule
Countdown & Prism & 16.50 & 55.00 & 0.036 & 3.81 & 346 \\
 & Independent@4 & 22.75 & 56.01 & 0.071 & 3.62 & 256 \\
MATH500 & Prism & 34.00 & 53.00 & 0.343 & 2.70 & 504 \\
 & Independent@4 & 33.47 & 50.33 & 0.357 & 2.64 & 512 \\
HumanEval & Prism & 14.63 & 26.83 & 0.089 & 3.61 & 375 \\
 & Independent@4 & 28.85 & 41.43 & 0.291 & 2.95 & 520 \\
\bottomrule
\end{tabular}
\end{table}

Prism's coverage shows no detectable difference from independent sampling on Countdown and MATH500 (intervals include zero) and is lower on HumanEval; under the author-default configuration it is lower on both Countdown and HumanEval. Its final pools stay close to independent diversity, unlike post-completion repair chains.

\subsection{Verified Error Localization}
\label{sec:app_oracle_localization}

Of $200$ fixed initial Countdown responses, $42$ are incorrect and contain an arithmetic assertion that a verifier can prove false. We remask the suffix beginning at the first such assertion and regenerate it without supplying a corrected expression. This is a verified error location, not necessarily the earliest error. We compare with confidence repair on the same responses, prompts and regeneration kernels over three repair-noise seeds; success is the fraction of problems with at least one correct state.

\begin{table}[!htbp]
\centering\small
\caption{Verified-step repair versus confidence repair on the 42 verified-step errors.}
\label{tab:oracle_loc}
\begin{tabular}{lrrr}
\toprule
Regeneration & Confidence repair & Verified-step repair & $\Delta$ (pp) [95\% CI] \\
\midrule
Joint     & 2.38\% & 12.70\% & $+10.32$ [$0.00,+21.43$] \\
Blockwise & 2.38\% & 7.94\%  & $+5.56$ [$-0.79,+12.70$] \\
\bottomrule
\end{tabular}
\end{table}

Verified-step repair improves over confidence repair, but the blockwise interval includes zero, and the comparison also changes edit scope and stopping rules, so it is not an equal-compute comparison. Even with a verified location, roughly $87$--$92\%$ of these problems remain unsolved after $15$ rounds, so inaccurate token selection is not the main reason for the limited improvement; the comparison does not quantify how much of the remaining failure is due to regeneration itself.

\clearpage
\section{Limitations}
\label{sec:app_limitations}

This paper characterizes retained-state repair through answer-level coverage and dependence diagnostics. The evidence covers confidence-based repair and local variants (random, forced answer-span, and PRM-guided remasking) on LLaDA and Dream models; effect sizes vary with model, task, and remasking schedule. At $\alpha{=}1$, the operator becomes a restart, and the blockwise control recovers coverage close to independent sampling. The task-verifier diagnostic uses Countdown-specific feedback and a heuristic edit rule; broader verifier-guided search remains outside the evaluation, and among search methods only Prism is compared (S$^3$ and RFG have no released code); and most direct diagnostics use tasks with extractable answers; open-ended results are therefore descriptive. The controls added in Appendix~\ref{sec:app_controls} do not separate retained context, chain construction and bidirectional attention; most use LLaDA-8B and a single decoding seed; and the CORE- and WINO-inspired selectors adapt the selection ideas rather than reproduce the full algorithms. The aggregate agreement statistic $\hat{\rho}$ should be paired with semantic clustering and task-specific equivalence checks, as illustrated in Appendix~\ref{sec:app_semantic}. The autoregressive reference in Appendix~\ref{sec:app_ar_reference} provides capability context rather than a cross-architecture budget comparison.

\section{Broader Impacts}
\label{sec:app_broader_impacts}

This work is primarily an empirical and mechanistic study of test-time inference behavior in open-source dLLMs. A positive impact of the work is that it helps practitioners avoid spending inference compute on strategies that produce little effective search. In particular, the results suggest that some forms of sequential revision can consume substantial additional compute without producing proportional gains, which has implications for both research efficiency and energy use.

The work also has potential negative implications. Better understanding of inference-time scaling may help improve the efficiency or effectiveness of generative models, including systems that could be misused for deceptive or harmful generation. However, this paper does not introduce a new high-capability base model, does not release new training data, and does not propose a new generation system that materially expands misuse capabilities beyond currently available open models.

The broader scientific value of the work is to sharpen how the community reasons about extra inference compute. Rather than treating all additional test-time compute as equally useful, the paper argues that the quality of that compute depends on whether it creates effectively independent candidates or merely produces correlated local revisions. We expect this perspective to be useful in designing safer and more efficient future inference procedures.


\begin{thebibliography}{51}
\providecommand{\natexlab}[1]{#1}
\providecommand{\url}[1]{\texttt{#1}}
\expandafter\ifx\csname urlstyle\endcsname\relax
  \providecommand{\doi}[1]{doi: #1}\else
  \providecommand{\doi}{doi: \begingroup \urlstyle{rm}\Url}\fi

\bibitem[Austin et~al.(2021{\natexlab{a}})Austin, Johnson, Ho, Tarlow, and Van Den~Berg]{austin2021structured}
Jacob Austin, Daniel~D Johnson, Jonathan Ho, Daniel Tarlow, and Rianne Van Den~Berg.
\newblock Structured denoising diffusion models in discrete state-spaces.
\newblock \emph{Advances in neural information processing systems}, 34:\penalty0 17981--17993, 2021{\natexlab{a}}.

\bibitem[Austin et~al.(2021{\natexlab{b}})Austin, Odena, Nye, Bosma, Michalewski, Dohan, Jiang, Cai, Terry, Le, et~al.]{austin2021mbpp}
Jacob Austin, Augustus Odena, Maxwell Nye, Maarten Bosma, Henryk Michalewski, David Dohan, Ellen Jiang, Carrie Cai, Michael Terry, Quoc Le, et~al.
\newblock Program synthesis with large language models.
\newblock \emph{arXiv preprint arXiv:2108.07732}, 2021{\natexlab{b}}.

\bibitem[Bai et~al.(2026)Bai, Li, Zhu, Xin, Shi, Feng, Liu, Tao, Xue, Li, et~al.]{bai2026prism}
Jinbin Bai, Yixuan Li, Yuchen Zhu, Yi~Xin, Qingyu Shi, Aosong Feng, Xiaohong Liu, Molei Tao, Jianru Xue, Xiangtai Li, et~al.
\newblock Prism: Efficient test-time scaling via hierarchical search and self-verification for discrete diffusion language models.
\newblock \emph{arXiv preprint arXiv:2602.01842}, 2026.

\bibitem[Ben-Hamu et~al.(2025)Ben-Hamu, Gat, Severo, Nolte, and Karrer]{benhamu2025ebsampler}
Heli Ben-Hamu, Itai Gat, Daniel Severo, Niklas~S Nolte, and Brian Karrer.
\newblock Accelerated sampling from masked diffusion models via entropy bounded unmasking.
\newblock In D.~Belgrave, C.~Zhang, H.~Lin, R.~Pascanu, P.~Koniusz, M.~Ghassemi, and N.~Chen (eds.), \emph{Advances in Neural Information Processing Systems}, volume~38, pp.\  55981--56007. Curran Associates, Inc., 2025.
\newblock URL \url{https://proceedings.neurips.cc/paper_files/paper/2025/file/510e22f4a2da5212a64f1591736e2eaf-Paper-Conference.pdf}.

\bibitem[Bilal et~al.(2026)Bilal, Mohsin, Umer, Aali, Khanzada, Rafique, He, Fox, and Hougen]{bilal2026s3}
Ahsan Bilal, Muhammad~Ahmed Mohsin, Muhammad Umer, Asad Aali, Muhammad~Usman Khanzada, Muhammad~Usman Rafique, Zihao He, Emily Fox, and Dean~F. Hougen.
\newblock $s^3$: Stratified scaling search for test-time in diffusion language models, 2026.
\newblock URL \url{https://arxiv.org/abs/2604.06260}.

\bibitem[Chen et~al.(2021)Chen, Tworek, Jun, Yuan, Pinto, Kaplan, Edwards, Burda, Joseph, Brockman, et~al.]{chen2021evaluating}
Mark Chen, Jerry Tworek, Heewoo Jun, Qiming Yuan, Henrique Ponde De~Oliveira Pinto, Jared Kaplan, Harri Edwards, Yuri Burda, Nicholas Joseph, Greg Brockman, et~al.
\newblock Evaluating large language models trained on code.
\newblock \emph{arXiv preprint arXiv:2107.03374}, 2021.

\bibitem[Chen et~al.(2025{\natexlab{a}})Chen, Chen, and Wang]{chen2025reasoning}
Ranfei Chen, Ming Chen, and Kaifei Wang.
\newblock Reasoning in diffusion large language models is concentrated in dynamic confusion zones, 2025{\natexlab{a}}.
\newblock URL \url{https://arxiv.org/abs/2511.15208}.

\bibitem[Chen et~al.(2025{\natexlab{b}})Chen, Xu, Leskovec, and Ermon]{chen2025rfg}
Tianlang Chen, Minkai Xu, Jure Leskovec, and Stefano Ermon.
\newblock Rfg: Test-time scaling for diffusion large language model reasoning with reward-free guidance.
\newblock \emph{arXiv preprint arXiv:2509.25604}, 2025{\natexlab{b}}.

\bibitem[Chen et~al.(2024)Chen, Lin, Sch{\"a}rli, and Zhou]{chen2023selfdebug}
Xinyun Chen, Maxwell Lin, Nathanael Sch{\"a}rli, and Denny Zhou.
\newblock Teaching large language models to self-debug.
\newblock In \emph{The Twelfth International Conference on Learning Representations}, 2024.

\bibitem[Clark et~al.(2018)Clark, Cowhey, Etzioni, Khot, Sabharwal, Schoenick, and Tafjord]{clark2018arc}
Peter Clark, Isaac Cowhey, Oren Etzioni, Tushar Khot, Ashish Sabharwal, Carissa Schoenick, and Oyvind Tafjord.
\newblock Think you have solved question answering? try arc, the ai2 reasoning challenge.
\newblock \emph{arXiv preprint arXiv:1803.05457}, 2018.

\bibitem[Cobbe et~al.(2021)Cobbe, Kosaraju, Bavarian, Chen, Jun, Kaiser, Plappert, Tworek, Hilton, Nakano, et~al.]{cobbe2021verifiers}
Karl Cobbe, Vineet Kosaraju, Mohammad Bavarian, Mark Chen, Heewoo Jun, Lukasz Kaiser, Matthias Plappert, Jerry Tworek, Jacob Hilton, Reiichiro Nakano, et~al.
\newblock Training verifiers to solve math word problems.
\newblock \emph{arXiv preprint arXiv:2110.14168}, 2021.

\bibitem[Dai et~al.(2026)Dai, Huang, Liu, Wang, Yan, Xiao, Gu, Yu, and Sun]{dai2026attentionfloating}
Xin Dai, Pengcheng Huang, Zhenghao Liu, Shuo Wang, Yukun Yan, Chaojun Xiao, Yu~Gu, Ge~Yu, and Maosong Sun.
\newblock Revealing the attention floating mechanism in masked diffusion models.
\newblock \emph{arXiv preprint arXiv:2601.07894}, 2026.

\bibitem[Dong et~al.(2025)Dong, Ma, Jiang, Fan, Qian, Li, Xiao, Jin, Cao, Li, Huang, Li, and Li]{dong2025saber}
Yihong Dong, Zhaoyu Ma, Xue Jiang, Zhiyuan Fan, Jiaru Qian, Yongmin Li, Jianha Xiao, Zhi Jin, Rongyu Cao, Binhua Li, Fei Huang, Yongbin Li, and Ge~Li.
\newblock Saber: An efficient sampling with adaptive acceleration and backtracking enhanced remasking for diffusion language model.
\newblock \emph{arXiv preprint arXiv:2510.18165}, 2025.

\bibitem[Frkovi{\'c} et~al.(2026)Frkovi{\'c}, Jazbec, Zhang, Naesseth, Bogunovi{\'c}, and Nalisnick]{frkovic2026reevaluating}
Stipe Frkovi{\'c}, Metod Jazbec, Dan Zhang, Christian~A. Naesseth, Ilija Bogunovi{\'c}, and Eric Nalisnick.
\newblock Re-evaluating confidence remasking in masked diffusion language models.
\newblock \emph{arXiv preprint arXiv:2606.12232}, 2026.
\newblock NeurIPS 2026.

\bibitem[Guo \& Tan(2026)Guo and Tan]{guo2026lost}
Zhengnan Guo and Fei Tan.
\newblock Lost in diffusion: Uncovering hallucination patterns and failure modes in diffusion large language models.
\newblock In \emph{Findings of the Association for Computational Linguistics: ACL 2026}, 2026.

\bibitem[Hendrycks et~al.(2021)Hendrycks, Burns, Kadavath, Arora, Basart, Tang, Song, and Steinhardt]{hendrycks2021math}
Dan Hendrycks, Collin Burns, Saurav Kadavath, Akul Arora, Steven Basart, Eric Tang, Dawn Song, and Jacob Steinhardt.
\newblock Measuring mathematical problem solving with the math dataset.
\newblock \emph{arXiv preprint arXiv:2103.03874}, 2021.

\bibitem[Hong et~al.(2025)Hong, Yu, Ye, Huang, Zheng, Zhang, Wang, and Yao]{hong2025wino}
Feng Hong, Geng Yu, Yushi Ye, Haicheng Huang, Huangjie Zheng, Ya~Zhang, Yanfeng Wang, and Jiangchao Yao.
\newblock Wide-in, narrow-out: Revokable decoding for efficient and effective dllms.
\newblock \emph{arXiv preprint arXiv:2507.18578}, 2025.

\bibitem[Huang et~al.(2024)Huang, Chen, Mishra, Zheng, Yu, Song, and Zhou]{huang2023cannotselfcorrect}
Jie Huang, Xinyun Chen, Swaroop Mishra, Huaixiu~Steven Zheng, Adams~Wei Yu, Xinying Song, and Denny Zhou.
\newblock Large language models cannot self-correct reasoning yet.
\newblock In \emph{The Twelfth International Conference on Learning Representations}, 2024.

\bibitem[Huang et~al.(2025)Huang, Wang, Chen, and Qi]{huang2025remedi}
Zemin Huang, Yuhang Wang, Zhiyang Chen, and Guo-Jun Qi.
\newblock Don't settle too early: Self-reflective remasking for diffusion language models.
\newblock \emph{arXiv preprint arXiv:2509.23653}, 2025.

\bibitem[Huang et~al.(2026)Huang, Ramnath, Chen, Feng, Woo, Srinivasan, Xu, Zhou, Wang, Ding, et~al.]{huang2025medal}
Zheng Huang, Kiran Ramnath, Yueyan Chen, Aosong Feng, Sangmin Woo, Balasubramaniam Srinivasan, Zhichao Xu, Kang Zhou, Shuai Wang, Haibo Ding, et~al.
\newblock Diffusion language model inference with monte carlo tree search.
\newblock In \emph{Findings of the Association for Computational Linguistics: EACL 2026}, pp.\  3493--3512, 2026.

\bibitem[{inclusionAI}(2025)]{inclusionai2025lladamoe}
{inclusionAI}.
\newblock {LLaDA-MoE-7B-A1B-Instruct}.
\newblock Hugging Face model card, 2025.
\newblock URL \url{https://huggingface.co/inclusionAI/LLaDA-MoE-7B-A1B-Instruct}.

\bibitem[Jazbec et~al.(2026)Jazbec, Olausson, Béthune, Ablin, Kirchhof, Monteiro, Turrisi, Ramapuram, and Cuturi]{jazbec2025unmasking}
Metod Jazbec, Theo~X. Olausson, Louis Béthune, Pierre Ablin, Michael Kirchhof, João Monteiro, Victor Turrisi, Jason Ramapuram, and Marco Cuturi.
\newblock Learning unmasking policies for diffusion language models, 2026.
\newblock URL \url{https://arxiv.org/abs/2512.09106}.

\bibitem[Katz et~al.(2025)Katz, Kokel, and Sreedharan]{katz2025countdown}
Michael Katz, Harsha Kokel, and Sarath Sreedharan.
\newblock Seemingly simple planning problems are computationally challenging: The countdown game.
\newblock \emph{arXiv preprint arXiv:2508.02900}, 2025.

\bibitem[Kim et~al.(2026)Kim, Choi, Jo, Lee, and Seo]{kim2026early}
Jiyeon Kim, Sungik Choi, Yongrae Jo, Moontae Lee, and Minjoon Seo.
\newblock Early decisions matter: Proximity bias and initial trajectory shaping in non-autoregressive diffusion language models, 2026.
\newblock URL \url{https://arxiv.org/abs/2604.10567}.

\bibitem[Lamont et~al.(2026)Lamont, Walder, Montague, Dezfouli, and Norrish]{lamont2026freelunch}
Sean Lamont, Christian Walder, Paul Montague, Amir Dezfouli, and Michael Norrish.
\newblock Free lunch for pass@ $ k $? low cost diverse sampling for diffusion language models.
\newblock \emph{arXiv preprint arXiv:2603.04893}, 2026.

\bibitem[Lee et~al.(2025)Lee, Moon, Zhai, Chithanar, Sahu, Kar, Lee, Chakraborty, and Bedi]{lee2025hex}
Jihoon Lee, Hoyeon Moon, Kevin Zhai, Arun~Kumar Chithanar, Anit~Kumar Sahu, Soummya Kar, Chul Lee, Souradip Chakraborty, and Amrit~Singh Bedi.
\newblock Test-time scaling in diffusion llms via hidden semi-autoregressive experts.
\newblock \emph{arXiv preprint arXiv:2510.05040}, 2025.

\bibitem[Li et~al.(2025)Li, Zhou, Muhtar, Yin, Yan, Shen, Vosoughi, and Liu]{li2025prophet}
Pengxiang Li, Yefan Zhou, Dilxat Muhtar, Lu~Yin, Shilin Yan, Li~Shen, Soroush Vosoughi, and Shiwei Liu.
\newblock Diffusion language models know the answer before decoding.
\newblock \emph{arXiv preprint arXiv:2508.19982}, 2025.

\bibitem[Li et~al.(2024)Li, Chiang, Frick, Dunlap, Wu, Zhu, Gonzalez, and Stoica]{li2024arenahard}
Tianle Li, Wei-Lin Chiang, Evan Frick, Lisa Dunlap, Tianhao Wu, Banghua Zhu, Joseph~E Gonzalez, and Ion Stoica.
\newblock From crowdsourced data to high-quality benchmarks: Arena-hard and benchbuilder pipeline.
\newblock \emph{arXiv preprint arXiv:2406.11939}, 2024.

\bibitem[Lightman et~al.(2024)Lightman, Kosaraju, Burda, Edwards, Baker, Lee, Leike, Schulman, Sutskever, and Cobbe]{lightman2023verify}
Hunter Lightman, Vineet Kosaraju, Yuri Burda, Harrison Edwards, Bowen Baker, Teddy Lee, Jan Leike, John Schulman, Ilya Sutskever, and Karl Cobbe.
\newblock Let's verify step by step.
\newblock In \emph{The twelfth international conference on learning representations}, 2024.

\bibitem[Madaan et~al.(2023)Madaan, Tandon, Gupta, Hallinan, Gao, Wiegreffe, Alon, Dziri, Prabhumoye, Yang, et~al.]{madaan2023selfrefine}
Aman Madaan, Niket Tandon, Prakhar Gupta, Skyler Hallinan, Luyu Gao, Sarah Wiegreffe, Uri Alon, Nouha Dziri, Shrimai Prabhumoye, Yiming Yang, et~al.
\newblock Self-refine: Iterative refinement with self-feedback.
\newblock \emph{Advances in neural information processing systems}, 36:\penalty0 46534--46594, 2023.

\bibitem[Mihaylov et~al.(2018)Mihaylov, Clark, Khot, and Sabharwal]{mihaylov2018openbookqa}
Todor Mihaylov, Peter Clark, Tushar Khot, and Ashish Sabharwal.
\newblock Can a suit of armor conduct electricity? a new dataset for open book question answering.
\newblock In \emph{Proceedings of the 2018 conference on empirical methods in natural language processing}, pp.\  2381--2391, 2018.

\bibitem[Miles et~al.(2026)Miles, Toker, Oncescu, Xu, Deng, and Elezi]{miles2026stitching}
Roy Miles, Aysim Toker, Andreea-Maria Oncescu, Songcen Xu, Jiankang Deng, and Ismail Elezi.
\newblock Test-time scaling with diffusion language models via reward-guided stitching.
\newblock \emph{arXiv preprint arXiv:2602.22871}, 2026.

\bibitem[Muennighoff et~al.(2025)Muennighoff, Yang, Shi, Li, Fei-Fei, Hajishirzi, Zettlemoyer, Liang, Cand{\`e}s, and Hashimoto]{muennighoff2025s1}
Niklas Muennighoff, Zitong Yang, Weijia Shi, Xiang~Lisa Li, Li~Fei-Fei, Hannaneh Hajishirzi, Luke Zettlemoyer, Percy Liang, Emmanuel Cand{\`e}s, and Tatsunori~B Hashimoto.
\newblock s1: Simple test-time scaling.
\newblock In \emph{Proceedings of the 2025 Conference on Empirical Methods in Natural Language Processing}, pp.\  20286--20332, 2025.

\bibitem[Nie et~al.(2025)Nie, Zhu, You, Zhang, Ou, Hu, Zhou, Lin, Wen, and Li]{nie2025llada}
Shen Nie, Fengqi Zhu, Zebin You, Xiaolu Zhang, Jingyang Ou, Jun Hu, Jun Zhou, Yankai Lin, Ji-Rong Wen, and Chongxuan Li.
\newblock Large language diffusion models.
\newblock In \emph{The Thirty-ninth Annual Conference on Neural Information Processing Systems}, 2025.

\bibitem[Rulli et~al.(2025)Rulli, Petruzzi, Michielon, Silvestri, Scardapane, and Devoto]{rulli2025attention}
Maximo~Eduardo Rulli, Simone Petruzzi, Edoardo Michielon, Fabrizio Silvestri, Simone Scardapane, and Alessio Devoto.
\newblock Attention sinks in diffusion language models.
\newblock \emph{arXiv preprint arXiv:2510.15731}, 2025.

\bibitem[Shah et~al.(2026)Shah, Chakraborty, Devulapally, Lokhande, and Gupta]{shah2026oscar}
Yash Shah, Abhijit Chakraborty, Naresh~Kumar Devulapally, Vishnu Lokhande, and Vivek Gupta.
\newblock Oscar: Orchestrated self-verification and cross-path refinement.
\newblock \emph{arXiv preprint arXiv:2604.01624}, 2026.

\bibitem[Shinn et~al.(2023)Shinn, Cassano, Gopinath, Narasimhan, and Yao]{shinn2023reflexion}
Noah Shinn, Federico Cassano, Ashwin Gopinath, Karthik Narasimhan, and Shunyu Yao.
\newblock Reflexion: language agents with verbal reinforcement learning.
\newblock In \emph{Proceedings of the 37th International Conference on Neural Information Processing Systems}, pp.\  8634--8652, 2023.

\bibitem[Snell et~al.(2024)Snell, Lee, Xu, and Kumar]{snell2024scaling}
Charlie Snell, Jaehoon Lee, Kelvin Xu, and Aviral Kumar.
\newblock Scaling llm test-time compute optimally can be more effective than scaling model parameters.
\newblock \emph{arXiv preprint arXiv:2408.03314}, 2024.

\bibitem[Talmor et~al.(2019)Talmor, Herzig, Lourie, and Berant]{talmor2019commonsenseqa}
Alon Talmor, Jonathan Herzig, Nicholas Lourie, and Jonathan Berant.
\newblock Commonsenseqa: A question answering challenge targeting commonsense knowledge.
\newblock In \emph{Proceedings of the 2019 Conference of the North American Chapter of the Association for Computational Linguistics: Human Language Technologies, Volume 1 (Long and Short Papers)}, pp.\  4149--4158, 2019.

\bibitem[Wang et~al.(2025)Wang, Schiff, Sahoo, and Kuleshov]{wang2025remdm}
Guanghan Wang, Yair Schiff, Subham~Sekhar Sahoo, and Volodymyr Kuleshov.
\newblock Remasking discrete diffusion models with inference-time scaling.
\newblock \emph{arXiv preprint arXiv:2503.00307}, 2025.

\bibitem[Wang et~al.(2026)Wang, Zhang, Cui, Chen, Jiang, Kuang, and Lin]{wang2026reversible}
Xinyun Wang, Min Zhang, Sen Cui, Zhikang Chen, Bo~Jiang, Kun Kuang, and Mingbao Lin.
\newblock Reversible diffusion decoding for diffusion language models, 2026.
\newblock URL \url{https://arxiv.org/abs/2602.00150}.

\bibitem[Wang et~al.(2023)Wang, Wei, Schuurmans, Le, Chi, Narang, Chowdhery, and Zhou]{wang2022selfconsistency}
Xuezhi Wang, Jason Wei, Dale Schuurmans, Quoc~V Le, Ed~H Chi, Sharan Narang, Aakanksha Chowdhery, and Denny Zhou.
\newblock Self-consistency improves chain of thought reasoning in language models.
\newblock In \emph{The Eleventh International Conference on Learning Representations}, 2023.

\bibitem[Xiang et~al.(2026)Xiang, Wei, Yao, Zhu, Yan, Jin, Teare, Zhang, Gui, Saseendran, and He]{xiang2026cover}
Yanzheng Xiang, Lan Wei, Yizhen Yao, Qinglin Zhu, Hanqi Yan, Chen Jin, Philip~Alexander Teare, Dandan Zhang, Lin Gui, Amrutha Saseendran, and Yulan He.
\newblock Stop the flip-flop: Context-preserving verification for fast revocable diffusion decoding.
\newblock \emph{arXiv preprint arXiv:2602.06161}, 2026.

\bibitem[Yang et~al.(2025)Yang, Li, Yang, Zhang, Hui, Zheng, Yu, Gao, Huang, Lv, et~al.]{yang2025qwen3}
An~Yang, Anfeng Li, Baosong Yang, Beichen Zhang, Binyuan Hui, Bo~Zheng, Bowen Yu, Chang Gao, Chengen Huang, Chenxu Lv, et~al.
\newblock Qwen3 technical report.
\newblock \emph{arXiv preprint arXiv:2505.09388}, 2025.

\bibitem[Yao(2026)]{yao2026remask}
Lin Yao.
\newblock Remask, don't replace: Token-to-mask refinement in diffusion language models.
\newblock \emph{arXiv preprint arXiv:2604.18738}, 2026.

\bibitem[Yao et~al.(2023)Yao, Yu, Zhao, Shafran, Griffiths, Cao, and Narasimhan]{yao2023tree}
Shunyu Yao, Dian Yu, Jeffrey Zhao, Izhak Shafran, Thomas~L Griffiths, Yuan Cao, and Karthik Narasimhan.
\newblock Tree of thoughts: deliberate problem solving with large language models.
\newblock In \emph{Proceedings of the 37th International Conference on Neural Information Processing Systems}, pp.\  11809--11822, 2023.

\bibitem[Ye et~al.(2025)Ye, Xie, Zheng, Gao, Wu, Jiang, Li, and Kong]{ye2025dream}
Jiacheng Ye, Zhihui Xie, Lin Zheng, Jiahui Gao, Zirui Wu, Xin Jiang, Zhenguo Li, and Lingpeng Kong.
\newblock Dream 7b: Diffusion large language models.
\newblock \emph{arXiv preprint arXiv:2508.15487}, 2025.

\bibitem[Zhai et~al.(2026)Zhai, Mollah, Wang, and Shah]{zhai2026core}
Kevin Zhai, Sabbir Mollah, Zhenyi Wang, and Mubarak Shah.
\newblock Core: Context-robust remasking for diffusion language models.
\newblock \emph{arXiv preprint arXiv:2602.04096}, 2026.

\bibitem[Zhang et~al.(2025)Zhang, Lin, Ye, Zou, Ma, Liang, and Du]{zhang2025classicalsearch}
Xiangcheng Zhang, Haowei Lin, Haotian Ye, James Zou, Jianzhu Ma, Yitao Liang, and Yilun Du.
\newblock Inference-time scaling of diffusion models through classical search.
\newblock \emph{arXiv preprint arXiv:2505.23614}, 2025.

\bibitem[Zhou et~al.(2023)Zhou, Lu, Mishra, Brahma, Basu, Luan, Zhou, and Hou]{zhou2023ifeval}
Jeffrey Zhou, Tianjian Lu, Swaroop Mishra, Siddhartha Brahma, Sujoy Basu, Yi~Luan, Denny Zhou, and Le~Hou.
\newblock Instruction-following evaluation for large language models.
\newblock \emph{arXiv preprint arXiv:2311.07911}, 2023.

\bibitem[Zhu et~al.(2025)Zhu, Wang, Nie, Zhang, Wu, Hu, Zhou, Chen, Lin, Wen, et~al.]{zhu2025llada15}
Fengqi Zhu, Rongzhen Wang, Shen Nie, Xiaolu Zhang, Chunwei Wu, Jun Hu, Jun Zhou, Jianfei Chen, Yankai Lin, Ji-Rong Wen, et~al.
\newblock Llada 1.5: Variance-reduced preference optimization for large language diffusion models.
\newblock \emph{arXiv preprint arXiv:2505.19223}, 2025.

\end{thebibliography}
\end{document}